\pdfoutput=1
\PassOptionsToPackage{table}{xcolor} %
\documentclass{villanova}

\usepackage{xspace}     %
\usepackage{multirow}
\usepackage{amssymb}
\usepackage{subcaption}
\usepackage{tikz}
\usepackage{pgfplots}
\pgfplotsset{compat=1.18}
\usepgfplotslibrary{groupplots}
\usepackage{xcolor}      %

\graphicspath{{media/}} %

\title{Villanova2: Building Competitive Open LLMs for Five European Languages}
\shorttitle{Villanova2 - Technical Report}
\author{Villanova.ai}
\doctype{Technical Report}

\newcommand{\VillaFamily}{Villanova2\xspace}
\newcommand{\VillanovaTokenizer}{Villanova2-Tokenizer\xspace}
\newcommand{\VillaDense}{Villanova2-2B\xspace}
\newcommand{\VillaMoE}{Villanova2-15B-A3B\xspace}
\newcommand{\VillaDenseBase}{Villanova2-2B-Base\xspace}
\newcommand{\VillaMoEBase}{Villanova2-15B-A3B-Base\xspace}

\newcommand{\VillaDenseFinal}{\VillaDense}
\newcommand{\VillaMoEFinal}{\VillaMoE}
\newcommand{\placeholder}[1]{\textcolor{red}{\if\relax\detokenize{#1}\relax TBD\else[#1]\fi}}

\usepackage{longtable}
\newcommand{\VillaDenseSFT}{Villanova2-2B-SFT\xspace}
\newcommand{\VillaMoESFT}{Villanova2-15B-A3B-SFT\xspace}

\newcommand{\VillaDenseDPO}{Villanova2-2B-DPO\xspace}
\newcommand{\VillaMoEDPO}{Villanova2-15B-A3B-DPO\xspace}

\definecolor{villapurple}{HTML}{6E2B87}
\colorlet{villapurplelight}{villapurple!15}

\newcolumntype{R}{>{\global\let\currentrowstyle\relax}}
\newcolumntype{S}{>{\currentrowstyle}}

\newcommand{\rowstyle}[1]{%
    \gdef\currentrowstyle{#1}#1\ignorespaces
}

\newcommand{\highlightrow}{%
    \rowcolor{villapurplelight}%
    \rowstyle{\bfseries}%
}

\logofile{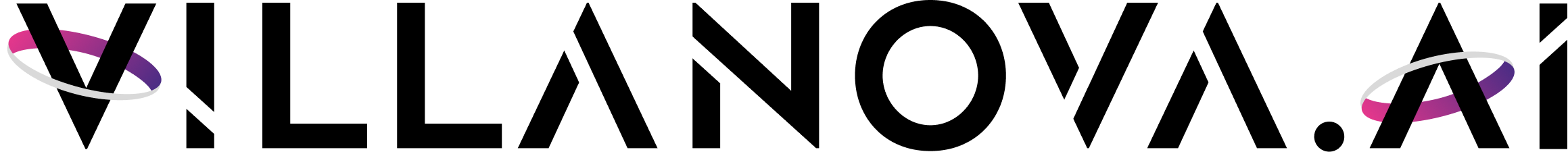}
\begin{document}

\newcommand{\hflogo}{\raisebox{-0.25em}{\includegraphics[height=1.2em]{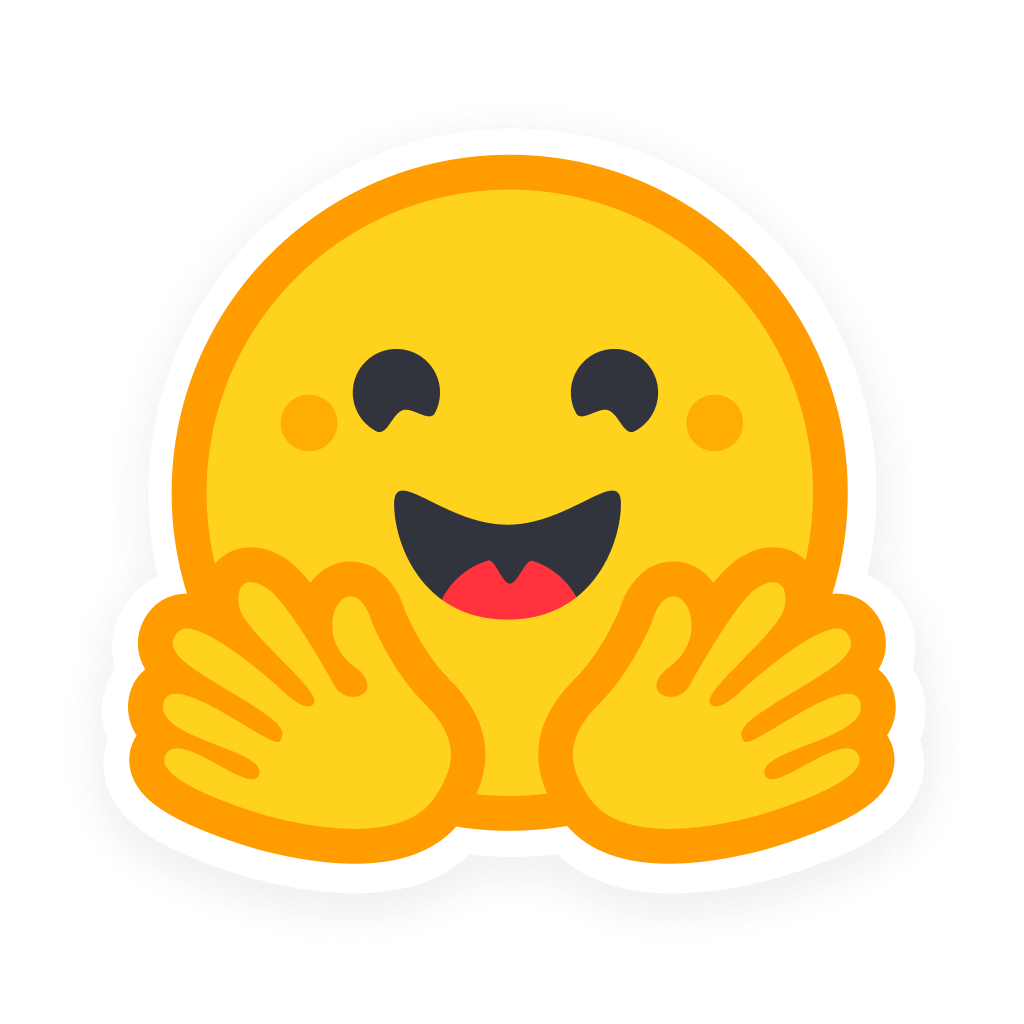}}}
\newcommand{\hfmodel}[1]{\hflogo~\href{https://huggingface.co/VillanovaAI/#1}{#1}}

\huggingface{%
  \begin{tabular}{@{}lll@{}}
    \hfmodel{Villanova2-15B-A3B} & \hfmodel{Villanova2-15B-A3B-VL} & \hfmodel{Villanova2-15B-A3B-Base} \\[3pt]
    \hfmodel{Villanova2-2B}      & \hfmodel{Villanova2-2B-VL}      & \hfmodel{Villanova2-2B-Base}
  \end{tabular}}

\maketitle

\begin{abstract}
We present \VillaFamily, a fully open-source family of language models for English, French, German, Italian and Spanish. The family has two models, both trained from scratch: \VillaDenseFinal, a dense Transformer with 2.4B parameters, and \VillaMoEFinal, a hybrid Mixture-of-Experts model with 15.5B total parameters, of which 3.9B are active per token. They share a new tokenizer, built for the five target languages, and the same 4.7T-token pre-training pipeline, which extends the training context up to 128k tokens. Post-training combines supervised fine-tuning, preference optimization and reinforcement learning with verifiable rewards. Across 37 base-model benchmarks, both models achieve competitive scores among models with comparable numbers of active parameters, trailing significantly only models with 2–3× more active parameters. Across 85 benchmarks for instruction-tuned models, \VillaDenseFinal is the best-performing EU model in its size class, outperforming strong competitors such as Qwen3.5-2B. \VillaMoEFinal is likewise the best EU model in its size class, competing with Kolibri-1 (78.1B-A3.5B) and Apertus-v1.5-70B despite requiring 4–5× less memory. Outside English, \VillaMoEFinal has the highest average of all the European models we compare. We also extend both base models to vision, with a focus on documents: the resulting vision-language models rank first in their size classes on MDU, our multilingual document-understanding benchmark.
\end{abstract}

\newpage 
\tableofcontents
\newpage

\chapter{Introduction}

Interest in sovereign and local AI is growing in Europe: organizations want models that they can inspect and adapt, and that they can run on their own hardware without sending data to a third party. Few models offer both openness and strong performance in European languages other than English.

\begin{figure}
    \centering
    \includegraphics[width=1.0\linewidth]{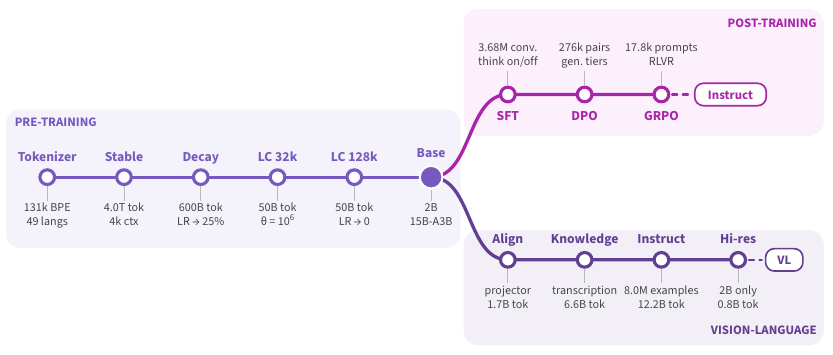}
    \caption{Training pipeline overview.}
    \label{fig:sketch}
\end{figure}

This report presents \VillaFamily, a fully open-source family of language models for five European languages: English, French, German, Italian and Spanish.
The family is built on two models trained from scratch, at two sizes suited to local use:
\begin{itemize}
    \item \textbf{\VillaDense} is a dense Transformer with 2.4B parameters, the smaller and simpler of the two (Section~\ref{sec:arch_2b}).
    \item \textbf{\VillaMoE} is a sparse Mixture-of-Experts (MoE) model with 15.5B total parameters, of which 3.9B are active per token (3.3B excluding embeddings). It interleaves Gated DeltaNet~\cite{yang2025gateddeltanetworksimproving} linear-attention layers with full-attention layers in a 3:1 ratio, and sends each token to 8 of 64 routed experts and to one shared expert (Section~\ref{sec:arch_moe}).
\end{itemize}
The two models share the tokenizer, the pre-training data and the post-training stages, and both are trained on contexts of up to 128k tokens.

\paragraph{Released checkpoints.} For each size we release three checkpoints. The \emph{base} checkpoint is the model at the end of pre-training, after the long-context extension, and is meant as a starting point for fine-tuning. The \emph{instruction-tuned} checkpoint, which carries the name of the model without a suffix, is the result of the full post-training pipeline and is the one to use for chat, instruction following and tool calling. The \emph{vision-language} checkpoint (VL) starts from the base model, adds a pre-trained open vision encoder, and is trained mainly to read and process documents. We also provide quantized GGUF versions of the instruction-tuned and vision-language checkpoints, for inference on local hardware with llama.cpp. All checkpoints are available on Hugging Face\footnote{\url{https://huggingface.co/collections/VillanovaAI/villanova2}}, with an Apache 2.0 license.

\paragraph{Training overview.} Figure~\ref{fig:sketch} shows the training pipeline, which is the same for both models. Pre-training covers 4.7T tokens: 4.0T at a stable learning rate, 600B of decay on a higher-quality mixture, and 100B that extend the context first to 32k and then to 128k tokens. It took about 20,300 B200 GPU-hours for \VillaDenseBase and 88,000 for \VillaMoEBase (Table~\ref{tab:hyperparameters}). Post-training has three stages: supervised fine-tuning (SFT) on 3.68M conversations with and without reasoning traces, Direct Preference Optimization (DPO)~\cite{rafailov2023dpo} on about 275,000 preference pairs, and reinforcement learning with verifiable rewards, using GRPO~\cite{deepseekmath_grpo}, on mathematics, code and instruction following. The last two stages train only the non-thinking mode, which is the mode we evaluate and recommend.

Chapter~\ref{cha:arch} describes the tokenizer and the two architectures. Chapter~\ref{cha:pretrain} covers pre-training and the evaluation of the base models, Chapter~\ref{cha:posttrain} post-training and the evaluation of the instruction-tuned models, and Chapter~\ref{sec:vlm} the vision-language models. The appendices give the tokenizer details and the scores on every benchmark.

\paragraph{Evaluation overview.} We evaluate the base models on 37 benchmarks across English, French, German, Italian and Spanish, using 0-shot and 5-shot settings, and assess long-context performance with RULER at context lengths up to 128k tokens. The instruction-tuned models are evaluated on 85 benchmarks spanning ten categories: reasoning, mathematics, question answering, safety, instruction following, coding, tool calling, named-entity recognition, machine translation and reading comprehension. The vision-language models are assessed on general and multilingual vision benchmarks, as well as MDU, our multilingual document-understanding benchmark. Across the base-model benchmarks, both models achieve competitive results among models with comparable active parameter counts, with larger gaps emerging primarily against models with substantially more active parameters. On the instruction-tuned benchmarks, \VillaDenseFinal is the best-performing European model in its size class, outperforming Qwen3.5-2B, while \VillaMoEFinal is likewise the best European model in its size class, competing with substantially larger European models such as Kolibri-1 and Apertus-v1.5-70B. It also achieves the highest non-English average among the European models compared. Finally, both vision-language models rank first in their respective size classes on MDU, demonstrating particularly strong performance in multilingual document understanding.

\chapter{Architecture}
\label{cha:arch}
In this chapter, we present the architecture of the \VillaFamily models. We first introduce \VillanovaTokenizer (Section~\ref{sec:tokenizer}), trained from scratch to maximize token compression across our five target European languages, followed by the specifications of our dense Transformer \VillaDenseFinal (Section~\ref{sec:arch_2b}) and our hybrid sparse Mixture-of-Experts model \VillaMoEFinal (Section~\ref{sec:arch_moe}). Design choices, from vocabulary construction and embedding sharing to grouped-query attention, hybrid linear recurrence, and sparse routing aim to achieve strong capabilities and efficient models.

\section{Tokenizer}
\label{sec:tokenizer}
 
Established tokenizers are mainly English-centric (GPT-2, Llama, GPT-OSS). This can affect their efficiency in underrepresented languages~\cite{petrov2023language,gee2022fast}. 
\VillanovaTokenizer is a byte-level BPE tokenizer~\cite{sennrich2016neural} having a vocabulary size of 130,816 subwords. 
In order to maximize efficiency for the five target languages of the project, while also keeping fair performance on European languages and code as well, we train it from scratch. 
We collected a $\sim$127\,GB corpus of text sampled from 49 languages (including 14 programming languages), with specific focus on English, French, German, Italian and Spanish. Details on design, data mixture and training are given in Appendix~\ref{app:tokenizer}.
We measure performance in terms of fertility (tokens per word) on a collection of 27 corpora. \VillanovaTokenizer achieves the lowest fertility in the five languages on average. In particular, it ranks first in French and Spanish, and second in Italian and German surpassed only by 
language-oriented models such as MinervaE~\cite{MinervaE-20B-A3B2026} (multilingual with strong focus on Italian) and Kolibri-1 (English-German). Results are reported in Table~\ref{tab:tokenizer_fertility}.

\begin{table}%
\centering
\small
\caption{Tokenizer fertility (tokens/word, $\downarrow$). EN is the mean over Wikitext-103 and FineWeb-Edu; IT, ES, DE and FR are FineWeb-2 subsets; \emph{Latin} and \emph{Non-Latin} average 12 and 5 further FineWeb-2 languages. Best in \textbf{bold}, second best \underline{underlined}.}
\label{tab:tokenizer_fertility}
\begin{tabular}{lccccccc}
\toprule
\textbf{Tokenizer} & \textbf{EN} & \textbf{IT} & \textbf{ES} & \textbf{DE} & \textbf{FR} & \textbf{Latin} & \textbf{Non-Latin} \\
\midrule
\rowcolor{villapurplelight}
\textbf{\VillanovaTokenizer }& 1.09 & \underline{1.16} & \textbf{1.15} & \underline{1.25} & \textbf{1.10} & 1.66 & 2.87 \\
\midrule
Salamandra~\cite{salamandra} & 1.19 & 1.26 & 1.21 & 1.36 & 1.24 & 1.66 & 7.46 \\
EuroLLM~\cite{eurollm} & 1.18 & 1.31 & 1.25 & 1.41 & 1.26 & 1.69 & 2.61 \\
MinervaE~\cite{MinervaE-20B-A3B2026} & 1.10 & \textbf{1.09} & 1.32 & 1.54 & 1.28 & 1.73 & 4.13 \\
Kolibri-1~\cite{kolibri} & 1.08 & 1.72 & 1.63 & \textbf{1.18} & 1.52 & 2.22 & 3.87 \\
\midrule
GPT-OSS~\cite{gpt_oss} & \textbf{1.06} & 1.35 & \underline{1.17} & 1.32 & \underline{1.13} & \textbf{1.60} & \underline{2.52} \\
Gemma-4~\cite{gemma4} & 1.08 & 1.32 & 1.20 & 1.39 & 1.20 & \underline{1.64} & \textbf{2.33} \\
Qwen3~\cite{qwen3technicalreport} & 1.09 & 1.52 & 1.38 & 1.60 & 1.32 & 1.91 & 3.00 \\
DeepSeek-R1~\cite{deepseekr1} & \underline{1.07} & 1.46 & 1.35 & 1.55 & 1.30 & 1.91 & \underline{2.52} \\
Mistral-Nemo~\cite{mistral_nemo} & 1.11 & 1.38 & 1.25 & 1.43 & 1.18 & 1.74 & 2.77 \\
\midrule
Llama-3.2~\cite{grattafiori2024llama} & 1.08 & 1.51 & 1.38 & 1.59 & 1.32 & 1.83 & 2.66 \\
OLMo-2~\cite{olmo2} & \underline{1.07} & 1.51 & 1.38 & 1.59 & 1.32 & 2.00 & 4.35 \\
GPT-2~\cite{gpt2} & 1.08 & 1.86 & 1.79 & 2.12 & 1.66 & 2.57 & 6.65 \\
Codestral~\cite{codestral} & 1.21 & 1.70 & 1.61 & 1.84 & 1.52 & 2.28 & 4.60 \\
\bottomrule
\end{tabular}
\end{table}

\section{\VillaDenseFinal}
\label{sec:arch_2b}
 \VillaDenseFinal is a dense autoregressive Transformer following the Qwen3~\cite{qwen3technicalreport} architecture. The model comprises 22 decoder layers with a hidden dimension of $d_{\text{model}} = 2560$. Each feed-forward block employs a gated SwiGLU~\cite{shazeer2020gluvariantsimprovetransformer} activation with an intermediate dimension of $d_{\text{ffn}} = 10240$, corresponding to a standard $4\times$ expansion factor. Contextual interactions are modeled through Grouped-Query Attention (GQA)~\cite{ainslie-etal-2023-gqa}, configured with 20 query heads and 4 key-value groups, yielding a 5:1 query-to-key-value head ratio, with a head dimension of $d_{\text{head}} = 128$. Positional information is encoded using Rotary Position Embeddings (RoPE)~\cite{su2023roformerenhancedtransformerrotary}.
To improve parameter efficiency, \VillaDenseFinal ties the input and output embedding matrices. The resulting model comprises 2.411B parameters, of which 2.076B are non-embedding parameters. All details are summarized in Table~\ref{tab:model_architectures}.

\begin{table}%
\centering
\small
\caption{Architectural specifications and exact parameter profiles of the \VillaFamily models.}
\label{tab:model_architectures}
\begin{tabular}{lcc}
\toprule
\textbf{Architectural Feature} & \textbf{\VillaDenseFinal} & \textbf{\VillaMoEFinal} \\
\midrule
Model Type & Dense Transformer & Sparse MoE + Hybrid Linear \\
Architecture Design & Qwen3 & Qwen3-Next \\
Layers & 22 & 28 \\
Hidden Dimension ($d_{\text{model}}$) & 2560 & 2560 \\
Attention Heads ($n_{\text{q}}$ / $n_{\text{kv}}$) & 20 / 4 & 20 / 4 \\
Head Dimension ($d_{\text{head}}$) & 128 & 256 (full) / 128 (linear) \\
Hybrid Recurrence & None & Gated DeltaNet (Freq: 4, $k_{\text{conv}}=4$) \\
\midrule
FFN Activation & SwiGLU & SwiGLU \\
Dense Intermediate Dim ($d_{\text{ffn}}$) & 10240 & n/a (fully MoE) \\
Routed Experts ($N_{\text{exp}}$ / $k$) & -- & 64 / 8 \\
Expert Intermediate Dim ($d_{\text{moe\_ffn}}$) & -- & 960 \\
Shared Expert Intermediate Dim & -- & 1920 \\
\midrule
Vocabulary Size ($V$) & 130\,816 & 130\,816 \\
Tied Embeddings & Yes & No \\
\midrule
\textbf{Total Parameters} & \textbf{2.411B} ($2\,411\,190\,272$) & \textbf{15.496B} ($15\,496\,409\,024$) \\
\textbf{Active Parameters (per token)} & \textbf{2.411B} ($2\,411\,190\,272$) & \textbf{3.936B} ($3\,935\,858\,624$) \\
Total Non-Embedding Parameters & 2.076B & 14.827B \\
Active Non-Embedding Parameters & 2.076B & 3.266B \\
\bottomrule
\end{tabular}
\end{table}

\newpage
\section{\VillaMoEFinal}
\label{sec:arch_moe}
\VillaMoEFinal is a sparse Mixture-of-Experts (MoE) based on Qwen3-Next~\cite{qwen3technicalreport} hybrid Gated DeltaNet and gated-attention topology.
The model has 28 layers with a shared expert and 64 routed experts (8 active). %
We interleave Gated DeltaNet~\cite{yang2025gateddeltanetworksimproving} with full-attention layers, with a 3:1 ratio. The hidden dimension is set to $d_{\text{model}} = 2560$. 
Each linear attention block has 16 key and 32 value heads ($d_{\text{linear}} = 128$) coupled with a short 1D convolution of kernel width $k_{\text{conv}} = 4$ prior to the recurrent state update. Full attention layers retain 20 query heads and 4 key-value groups with a head dimension of $256$, while the linear-attention layers use a head dimension of $128$. Partial RoPE is applied to the first 25\% of the head dimension, preserving position invariance across the remaining channels.
Unlike \VillaDenseFinal, input and output embeddings are untied in \VillaMoEFinal. %
In total, there are 15.496B parameters, with only 3.936B of them active per token. The 64 routed experts contribute 13.212B parameters to the total footprint while consuming only 1.652B active parameters per token. See Table~\ref{tab:model_architectures} for all details.

\chapter{Pre-Training}
\label{cha:pretrain}
\VillaMoEBase and \VillaDenseBase were pretrained with the Warmup-Stable-Decay~\cite{hu2024minicpm} (WSD) learning rate scheduler, following the stages sketched in Figure~\ref{fig:sketch}. 
This chapter discusses the four pre-training stages as follows. The warmup and stable phase accounting for 4.0T tokens is presented in Section~\ref{sec:WarmupStable}. Section~\ref{sec:Decay} details the first 600B tokens of decay, while long context extension is treated in Section~\ref{sec:LongContextExtension}. %

\paragraph{Training hyperparameters.} All stages use the AdamW~\cite{loshchilov2019decoupledweightdecayregularization} optimizer ($\beta_1 = 0.9$, $\beta_2 = 0.95$, weight decay of $0.1$) with gradient clipping at a threshold of $1.0$. The sequence length is $4\,096$ tokens from warmup to the end of the decay phase, and it is increased to $32,768$ and $131,072$ tokens only during the long context extension. Both models are trained with Megatron Bridge~\cite{megatronbridge} (version 0.5.1), a library built on Megatron Core, on NVIDIA B200 GPUs. The two architectures are described in Sections~\ref{sec:arch_2b} and~\ref{sec:arch_moe}, and Table~\ref{tab:hyperparameters} collects all the training hyperparameters. In this chapter we detail each phase individually.
Table~\ref{tab:hyperparameters} lists the training hyperparameters of both models in a single place. Values that are shared by the two models span both columns.

\paragraph{Validation.} In every stage the validation loss is computed on two held-out sets of documents never seen during training: a sample of FineWeb-2~\cite{fineweb2_2025} in the four non-English project languages and a sample of Common Pile~\cite{commonpile2025}.

\paragraph{Hardware.} \VillaFamily models were trained on an NVIDIA B200 cluster composed of 10 compute nodes, for a total of 80 GPUs, with 48 GPUs (6 nodes) allocated to \VillaDenseBase and 64 GPUs (8 nodes) to \VillaMoEBase (Table~\ref{tab:hyperparameters}). Each node hosts 8 NVIDIA B200 SXM GPUs (Blackwell GB100, compute capability 10.0, 148 SMs), each equipped with 192\,GB of HBM3e and interconnected through an 18-link fifth-generation NVLink fabric providing 1.8\,TB/s of all-to-all bandwidth per GPU, in addition to PCIe Gen5~$\times$16 connectivity to the host. The host side is a dual-socket Intel Xeon 6952P (Granite Rapids) platform with 96 cores per socket (192 physical cores, 384 threads, AMX and AVX-512 support) and 2.27\,TB of DDR5 memory, which makes each node a balanced CPU--GPU unit for data loading and evaluation. Inter-node communication relies on 8$\times$400\,Gb/s RoCE NICs per node.

\begin{table*}[htbp]
\centering
\footnotesize
\setlength{\tabcolsep}{6pt}
\renewcommand{\arraystretch}{1.15}
\caption{Training hyperparameters of \VillaDenseBase and \VillaMoEBase. DP, TP, PP, CP, EP and SP stand for data, tensor, pipeline, context, expert and sequence parallelism. LR is the learning rate.}
\label{tab:hyperparameters}

\begin{tabularx}{\textwidth}{
    >{\raggedright\arraybackslash}p{0.36\textwidth}
    >{\centering\arraybackslash}X
    >{\centering\arraybackslash}X
}
\toprule
\textbf{Hyperparameter} & \textbf{\VillaDenseBase} & \textbf{\VillaMoEBase} \\
\midrule

\rowcolor{villapurplelight}
\multicolumn{3}{l}{\textbf{General}} \\
Framework & \multicolumn{2}{c}{Megatron Bridge 0.5.1} \\
Hardware & 48 B200 GPUs (6 nodes) & 64 B200 GPUs (8 nodes) \\
Compute (B200 GPU-hours) & $\sim$20\,300 & $\sim$88\,000 \\
Total tokens & \multicolumn{2}{c}{4.7T} \\

\midrule
\rowcolor{villapurplelight}
\multicolumn{3}{l}{\textbf{Optimization}} \\
Optimizer & \multicolumn{2}{c}{AdamW} \\
$\beta_1$, $\beta_2$ & \multicolumn{2}{c}{0.9, 0.95} \\
Weight decay & \multicolumn{2}{c}{0.1} \\
Gradient clipping threshold & \multicolumn{2}{c}{1.0} \\
Scheduler & \multicolumn{2}{c}{WSD, decay split in three stages} \\
Warmup steps & \multicolumn{2}{c}{2\,000} \\
Warmup tokens & 25.17B & 8.39B \\
Peak LR (0--4.0T) & $5.0 \times 10^{-4}$ & $3.0 \times 10^{-4}$ \\
LR at 4.6T (end of decay) & $1.25 \times 10^{-4}$ & $0.75 \times 10^{-4}$ \\
LR at 4.65T (end of 32k tier) & $6.25 \times 10^{-5}$ & $3.75 \times 10^{-5}$ \\
LR at 4.7T (end of 128k tier) & $0$ & $0$ \\
Decay steps (4.0T--4.6T) & 47\,683 & 71\,525 \\

\midrule
\rowcolor{villapurplelight}
\multicolumn{3}{l}{\textbf{Batch and sequence length}} \\
Sequence length (0--4.6T) & \multicolumn{2}{c}{4\,096} \\
Sequence length (32k tier) & \multicolumn{2}{c}{32\,768} \\
Sequence length (128k tier) & \multicolumn{2}{c}{131\,072} \\
Global batch size (stable) & 3\,072 & 1\,024 until 2.5T, 2\,048 after \\
Global batch size (decay) & 3\,072 & 2\,048 \\
Global batch size (32k tier) & 384 & 256 \\
Global batch size (128k tier) & 96 & 64 \\
Tokens per step & $\sim$12.58M & $\sim$4.19M until 2.5T, $\sim$8.39M after \\
Micro-batch size (stable) & 8 & 4 \\
Micro-batch size (32k and 128k tiers) & 1 & 1 \\

\midrule
\rowcolor{villapurplelight}
\multicolumn{3}{l}{\textbf{Position embeddings}} \\
RoPE type & Full & Partial (25\% of head dimension) \\
$\theta_{\text{RoPE}}$ (4k) & \multicolumn{2}{c}{$100\,000$} \\
$\theta_{\text{RoPE}}$ (32k tier) & \multicolumn{2}{c}{$1\,000\,000$} \\
$\theta_{\text{RoPE}}$ (128k tier) & \multicolumn{2}{c}{$10\,000\,000$} \\

\midrule
\rowcolor{villapurplelight}
\multicolumn{3}{l}{\textbf{Precision and parallelism}} \\
Precision & MXFP8 & BF16 with FP8 scaling \\
Parallelism (4k and 32k) & $TP=1$, $PP=1$, CP off & $TP=1$, $EP=8$, CP off \\
Parallelism (128k) & $TP=4$, SP, CP off & $TP=2$, $EP=4$, SP, CP off \\
Activation recomputation & Core attention & Selective expert MLP \\
Token dispatcher & -- & Flex, HybridEP backend \\

\midrule
\rowcolor{villapurplelight}
\multicolumn{3}{l}{\textbf{MoE regularization}} \\
Load-balancing loss weight $\alpha_{\text{aux}}$ & -- & $1 \times 10^{-2}$ \\
Router $z$-loss coefficient $\alpha_z$ & -- & $1 \times 10^{-3}$ \\

\bottomrule
\end{tabularx}
\end{table*}

\section{Warmup and stable learning rate}
\label{sec:WarmupStable}
\VillaMoEBase and \VillaDenseBase share most of the training pipeline, unless otherwise specified. %

\paragraph{Data mixture.} During the stable 4T-token phase the corpus mixes general and educational web contents, PDF documents, encyclopedic and scientific text, mathematics, code and synthetic data. The main sources are listed in Table~\ref{tab:mixture_pretrain}. English educational web and the four major non-English languages make up most of the mixture, while mathematics, code and synthetic data are smaller, complementary blocks (Table~\ref{tab:pretrain_stable_mixture}). Each of Italian, Spanish, German and French draws on three complementary sources (FineWeb-2, FineWeb2-HQ and FinePDFs), which gives the four languages a stable share of the corpus throughout the phase. Sources are converted to plain text and filtered for quality before being mixed: boilerplate removal, repetition and length heuristics, classifier-based quality scores where the source provides one, near and exact deduplication, and tokenization with \VillanovaTokenizer (Section~\ref{sec:tokenizer}). The same cleaning pipeline is applied to every dataset presented in this chapter.

\begin{table}[htbp]
\centering
\footnotesize
\setlength{\tabcolsep}{4pt}
\caption{Sources of the stable pre-training mixture.}
\label{tab:mixture_pretrain}
\begin{tabular}{p{0.28\textwidth}p{0.66\textwidth}}
\toprule
\textbf{Source} & \textbf{Content} \\
\midrule
FineWeb-Edu~\cite{fineweb2024} & English educational web, Common Crawl snapshots from 2013 to 2025 \\
DCLM-Edu~\cite{dclm2024} & High-quality educational English web \\
FinePDFs~\cite{finepdfs} & English PDF documents of growing length, plus German, French, Italian and Spanish PDFs \\
FineWeb-2~\cite{fineweb2_2025} & Multilingual web text for German, French, Italian and Spanish \\
FineWeb2-HQ~\cite{fineweb2hq} & Model-filtered high-quality subset of FineWeb-2, including the four project languages and the other European and non-Latin scripts \\
FineMath~\cite{smollm2} & Mathematical web text \\
Nemotron-CC-Math~\cite{nemotronccmath2025} & Mathematical web text extracted from Common Crawl \\
Stack-Edu~\cite{smollm2} & Educational code across 15 programming languages \\
Common Pile~\cite{commonpile2025} & Openly licensed scientific articles (arXiv, PubMed) \\
FineWiki~\cite{finewiki2025} & Multilingual Wikipedia \\
Nemotron-CC~\cite{nemotroncc2024} & Synthetic question-answering data, including its translations into the project languages \\
Nemotron-Pretraining~\cite{nemotron3nano} & Synthetic code and specialized reasoning corpora \\
Parallel FineWeb-Edu & In-house synthetic dataset built from translations of FineWeb-Edu into the four project languages \\
\bottomrule
\end{tabular}
\end{table}

\begin{table*}[htbp]
\centering
\small
\setlength{\tabcolsep}{5pt}
\caption{Composition of the pre-training data mixture. The percentage is computed with respect to the total dataset.}
\label{tab:pretrain_stable_mixture}
\begin{tabular}{lrrrrrrrrr}
\toprule
\multicolumn{10}{c}{\textbf{Language distribution}} \\
\midrule
 & English & Italian & French & German & Spanish & Code & Math & Other & Sum \\
\midrule
Share & 44\% & 10\% & 9\% & 11\% & 10\% & 11\% & 3\% & 2\% & 100\% \\
\bottomrule
\end{tabular}
\end{table*}

\paragraph{\VillaDenseBase.} The dense 2B model was trained with a constant learning rate of $5.0 \times 10^{-4}$ after a warmup of $2\,000$ steps ($25.17$B tokens), and with a constant global batch size of 3\,072 sequences, which is about 12.58M tokens per optimization step. In every pre-training stage the model is trained with microscaling FP8 (MXFP8) through NVIDIA Transformer Engine, a format in which small blocks of values share a scaling factor. The micro-batch size (MBS) is $8$ in the stable phase. The model uses no Tensor Parallelism (TP), Pipeline Parallelism (PP) or Context Parallelism (CP) and relies on Data Parallelism (DP) across all ranks. \VillaDenseBase was trained on 6 computational nodes (48 B200 GPUs).

\paragraph{\VillaMoEBase.} The sparse model was trained with a base learning rate of $3.0 \times 10^{-4}$ after a warmup of $2\,000$ steps ($8.39$B tokens). The global batch size follows a two-stage schedule. Training starts with 1\,024 sequences ($\sim$4.19M tokens per step) to promote gradient stability and moves to 2\,048 sequences ($\sim$8.39M tokens per step) at 2.5T tokens, a size kept for the rest of the 4T token budget. The learning rate does not change at the switch. The peak learning rates of the two models differ because their batch sizes and total parameters differ, and both were chosen heuristically.

\VillaMoEBase does not use MXFP8 because of software compatibility issues. In all stages it is trained instead with the BF16 with FP8 scaling mixed-precision recipe of Megatron Bridge, which combines BF16 with FP8 matrix multiplications executed through Transformer Engine. The MBS is $4$. The model uses 8-way Expert Parallelism (EP), which places the 64 routed experts on the 8 GPUs of a node so that expert communication stays on NVLink. Token dispatch and combine in the MoE layers use the flex token dispatcher with the HybridEP backend. HybridEP, available in the Hybrid-EP branch of DeepEP~\cite{deepep2025}, is an expert parallel communication library that combines NVLink within a node and Remote Direct Memory Access (RDMA) across nodes, and needs few streaming multiprocessors, which leaves more of them available for computation. Expert load is balanced with an auxiliary load-balancing loss~\cite{fedus2022switch} with weight $\alpha_{\text{aux}} = 1\times 10^{-2}$, and a router $z$-loss~\cite{zoph2022st} with coefficient $\alpha_z = 1\times 10^{-3}$ limits the magnitude of the router logits. \VillaMoEBase was trained on 8 computational nodes (64 B200 GPUs).

\section{Decay}
\label{sec:Decay}
\begin{figure}%
    \centering
    \begin{subfigure}[b]{0.49\textwidth}
        \centering
        \includegraphics[width=\linewidth]{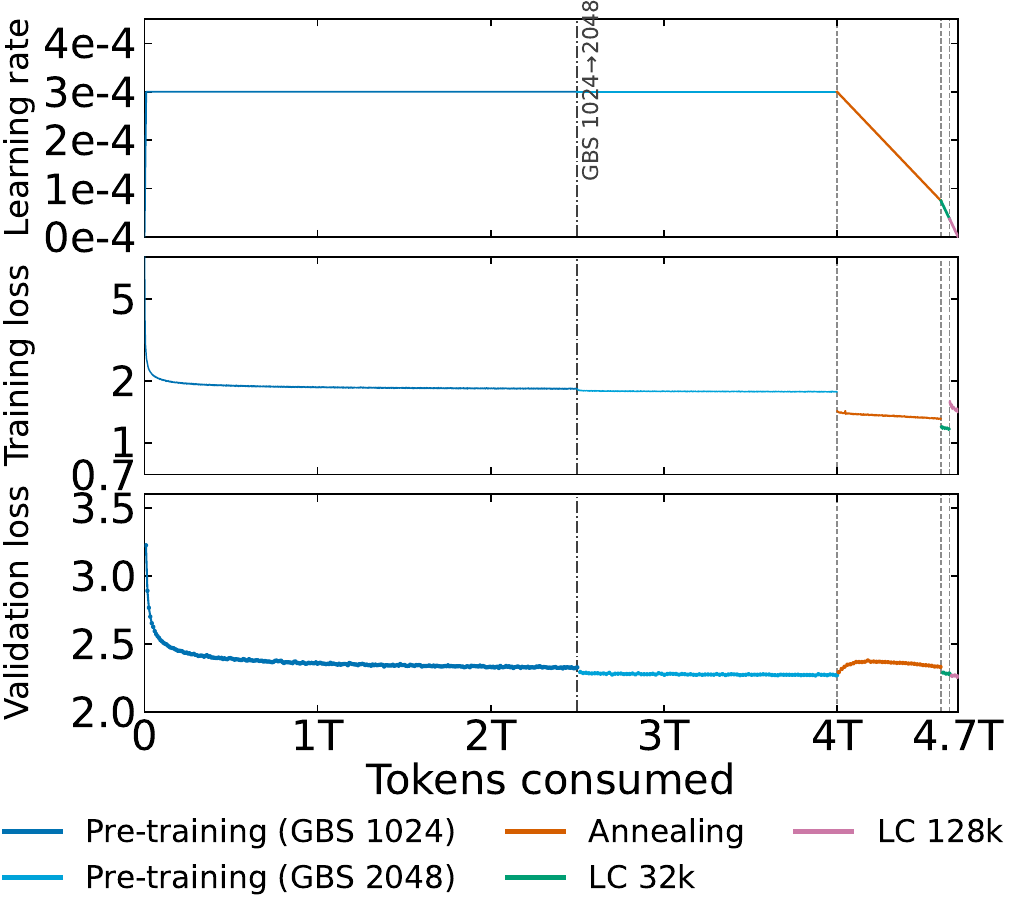}
        \caption{\VillaMoEBase}
        \label{fig:moe_training_curves}
    \end{subfigure}\hfill
    \begin{subfigure}[b]{0.49\textwidth}
        \centering
        \includegraphics[width=\linewidth]{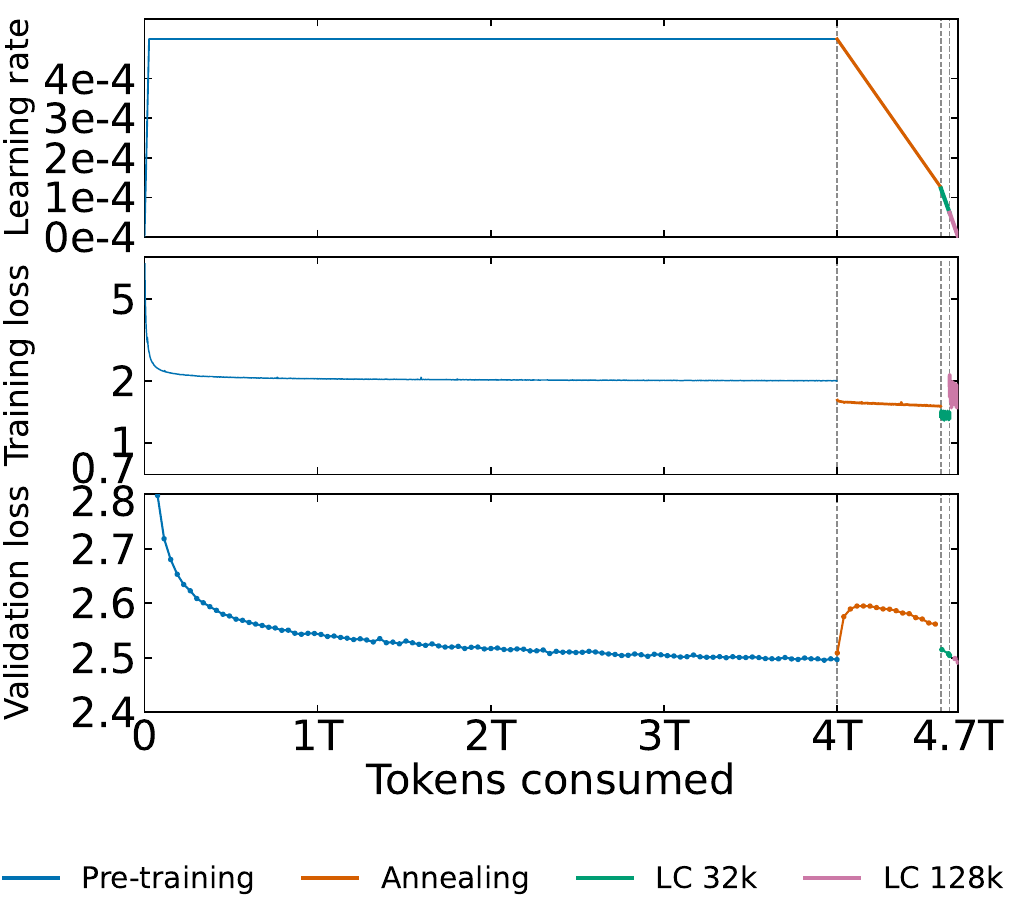}
        \caption{\VillaDenseBase}
        \label{fig:dense_pretraining_curves}
    \end{subfigure}
    \caption{Learning rate schedule (top), training loss (middle) and validation loss (bottom) of \VillaMoEBase and \VillaDenseBase along their four training stages, against consumed tokens. The validation loss is computed on the held-out sets described at the beginning of this chapter.}
    \label{fig:training_curves}
\end{figure}

The decay (or \textit{annealing}) phase trains the models on an additional 600B tokens while the learning rate decreases linearly. The learning rate is not brought to zero: it is reduced by $75\%$ and stops at $25\%$ of its peak value. This avoids a new warmup for the long context extension and allows the optimizer state to be reused across the decay phase and the two long context stages. Figure~\ref{fig:training_curves} shows the training curves.

\paragraph{Data mixture.}
The 600B-token annealing phase replaces most of the average quality web data with a curated, higher-quality corpus. Relative to pre-training, the mixture shifts towards the highest-quality educational web (monolingual and multilingual), educational PDFs, encyclopedic text, mathematics and code, and synthetic data, and it introduces several sources that are absent from pre-training. Table~\ref{tab:mixture_annealing} lists them and summarizes how their role changes. Table~\ref{tab:decay_mixture} gives the distribution over our target languages: with respect to the stable phase, English drops from 44\% to 30\% of the mixture, while mathematics rises from 3\% to 12\% and code from 11\% to 14\%. The four non-English languages keep a similar share (40\% in the stable phase, 41\% in the decay phase).

\begin{table}%
\centering
\footnotesize
\setlength{\tabcolsep}{4pt}
\caption{Sources of the annealing mixture and their role with respect to pre-training.}
\label{tab:mixture_annealing}
\begin{tabular}{p{0.32\textwidth}p{0.62\textwidth}}
\toprule
\textbf{Source} & \textbf{Role in the annealing mixture} \\
\midrule
FineWeb-Edu~\cite{fineweb2024} & Up-weighted, restricted to the most recent and highest-quality snapshots \\
DCLM-Edu~\cite{dclm2024} & Up-weighted, restricted to its highest-quality split \\
FinePDFs~\cite{finepdfs} & Up-weighted long-form English PDFs \\
FinePDFs-Edu~\cite{finepdfs} & Educational PDFs in German, French, Italian and Spanish \\
FineWeb2-HQ~\cite{fineweb2hq} & Strongly up-weighted: the main non-English web source \\
FineWiki~\cite{finewiki2025} & Strongly up-weighted: encyclopedic text in the project and other European languages \\
FineMath~\cite{smollm2} & Up-weighted, restricted to the highest-quality mathematical tier (FineMath-4+ and InfiWebMath-4+) \\
Nemotron-CC-Math~\cite{nemotronccmath2025} & Strongly up-weighted \\
Dolma3~\cite{olmo3} & Code and mathematical corpora from the Dolma~3 pool \\
Dolmino-Mix~\cite{olmo3} & Instruction-formatted data (FLAN) \\
Stack-Edu~\cite{smollm2} & Code, concentrated on Python \\
Common Pile~\cite{commonpile2025} & Scientific literature and technical question answering (arXiv, PubMed, Stack Exchange) \\
Nemotron-CC~\cite{nemotroncc2024} & Up-weighted synthetic question answering and high-quality web text \\
Nemotron-Pretraining~\cite{nemotron3nano} & Up-weighted synthetic code and reasoning corpora \\
Issues and Kaggle notebooks~\cite{lozhkov2024starcoder} & GitHub issue threads and Kaggle notebooks, i.e.\ code-adjacent natural language \\
Parallel FineWeb-Edu & In-house synthetic dataset built from translations of FineWeb-Edu into the four project languages \\
\bottomrule
\end{tabular}
\end{table}

\begin{table*}%
\centering
\small
\setlength{\tabcolsep}{5pt}
\caption{Composition of the decay data mixture. The percentage is computed with respect to the total dataset.}
\label{tab:decay_mixture}
\begin{tabular}{lrrrrrrrrr}
\toprule
\multicolumn{10}{c}{\textbf{Language distribution}} \\
\midrule
 & English & Italian & French & German & Spanish & Code & Math & Other & Sum \\
\midrule
Share & 30\% & 11\% & 10\% & 10\% & 10\% & 14\% & 12\% & 3\% & 100\% \\
\bottomrule
\end{tabular}
\end{table*}

\paragraph{\VillaDenseBase.} The dense model keeps the hyperparameters of the stable phase, except for the learning rate, which decreases linearly over $47\,683$ steps from $5.0\times10^{-4}$ to a terminal value of $1.25\times10^{-4}$.

\paragraph{\VillaMoEBase.} Similarly, the sparse model keeps the hyperparameters of the stable phase, with a global batch size of 2\,048 sequences, except for the learning rate, which decreases linearly over $71\,525$ steps from $3.0\times10^{-4}$ to a terminal value of $0.75 \times 10^{-4}$.

\section{Long context extension}
\label{sec:LongContextExtension}

The long context extension phase processes the final 100B tokens (from 4.6T to 4.7T) and is split into two progressive tiers of 50B tokens each: an intermediate stage at a sequence length of $32\,768$ tokens (32k) followed by a final stage at $131\,072$ tokens (128k). Training continues directly from the checkpoint and optimizer state of the decay phase (Section~\ref{sec:Decay}), so no auxiliary warmup is needed. The learning rate decreases linearly from its value at the end of the decay phase to zero at 4.7T tokens. Since the two tiers have the same token budget, it reaches half of its initial value at the boundary between the 32k and the 128k tier. In both stages the number of tokens per optimization step is kept constant by scaling down the global batch size proportionally to the sequence length.

To support longer contexts, we increase the base frequency ($\theta_{\text{RoPE}}$) of the Rotary Position Embeddings~\cite{su2023roformerenhancedtransformerrotary} from the $100\,000$ used during 4k training to $\theta_{\text{RoPE}} = 1\,000\,000$ in the 32k tier and $\theta_{\text{RoPE}} = 10\,000\,000$ in the 128k tier for both models. Table~\ref{tab:hyperparameters} summarizes the four-stage training configuration of both models.

\paragraph{Data mixture.}
Both long context tiers use the decay mixture as a backbone and combine short and long documents instead of replacing the short-context sources (Table~\ref{tab:mixture_lc}). Short documents preserve the knowledge and short-context capabilities acquired in earlier stages and keep the validation loss on the held-out sets stable across context transitions (Figure~\ref{fig:training_curves}), while long documents ensure that the training samples actually span tens of thousands of tokens. In the 32k tier, the long-document signal comes mainly from the length-filtered split of DCLM-Edu ($16\text{k}$--$128\text{k}$ tokens) and from long aligned translated segments ($12\text{k}+$ tokens) of Parallel FineWeb-Edu. In the 128k tier, DCLM-Edu shifts to its longest split ($128\text{k}+$ tokens) and is complemented by pre-1929 books from Common Pile and long scientific PDFs from Dolma~3. Parallel FineWeb-Edu receives a lower weight, since most of its documents do not fill the 128k window.

\begin{table}%
\centering
\footnotesize
\setlength{\tabcolsep}{4pt}
\caption{Composition of the long context mixtures. The 128k tier extends the 32k tier (the top block lists the added or re-weighted long-document sources).}
\label{tab:mixture_lc}
\begin{tabular}{
    >{\raggedright\arraybackslash}p{0.20\textwidth}
    >{\raggedright\arraybackslash}p{0.42\textwidth}
    >{\raggedright\arraybackslash}p{0.12\textwidth}
    >{\raggedright\arraybackslash}p{0.14\textwidth}
}
\toprule
\textbf{Source} & \textbf{Content} & \textbf{32k tier} & \textbf{128k tier} \\
\midrule
DCLM-Edu~\cite{dclm2024} & Document-length-filtered long split & long & very long\\
Parallel FineWeb-Edu & Long aligned translated segments (12k+ tokens) for the four project languages & long & short-to-long \\
Common Pile~\cite{commonpile2025} & Pre-1929 books (added at 128k) & -- & very long \\
Dolma3~\cite{olmo3} & Long scientific PDFs (added at 128k) & -- & very long \\
\midrule
FineWeb-Edu~\cite{fineweb2024}, DCLM-Edu~\cite{dclm2024} & Educational English web & short & short \\
FinePDFs~\cite{finepdfs}, FinePDFs-Edu~\cite{finepdfs} & English and project-language PDFs & medium & medium \\
FineWeb2-HQ~\cite{fineweb2hq}, FineWiki~\cite{finewiki2025} & Multilingual web and encyclopedic text & short & short \\
FineMath~\cite{smollm2}, Nemotron-CC-Math~\cite{nemotronccmath2025} & Mathematical text & short/medium & short/medium \\
Dolma3~\cite{olmo3}, Stack-Edu~\cite{smollm2} & Code and mathematical corpora & short/medium & short/medium \\
Dolmino-Mix~\cite{olmo3}, Nemotron-Pretrain~\cite{nemotron3nano} & Instruction-formatted, synthetic code and reasoning & short & short \\
Common Pile~\cite{commonpile2025}, Nemotron-CC~\cite{nemotroncc2024} & Scientific articles, technical and synthetic QA & short/medium & short/medium \\
Parallel FineWeb-Edu, Issues and Kaggle notebooks & Multilingual educational and programming-related discussions & short & short \\
\bottomrule
\end{tabular}
\end{table}

\paragraph{\VillaDenseBase.} The dense model keeps its $\sim$12.58M tokens per step by reducing the global batch size from $3\,072$ sequences (at 4k) to $384$ in the 32k tier and $96$ in the 128k tier, with a MBS of $1$ in both stages. The learning rate decreases linearly from $1.25 \times 10^{-4}$ to $6.25 \times 10^{-5}$ across the 32k tier and reaches $0$ at the end of the 128k tier. \VillaDenseBase keeps full RoPE, MXFP8 precision and core attention activation recomputation. To fit the longer sequences in memory, the 32k tier keeps the previous pure DP layout ($TP=1$, $PP=1$, $CP$ disabled), whereas the 128k tier enables $TP=4$ with sequence parallelism (keeping $CP$ disabled) and disables CUDA graph capture.

\paragraph{\VillaMoEBase.} Similarly, the sparse model keeps its $\sim$8.39M tokens per step by lowering the global batch size from $2\,048$ sequences (at 4k) to $256$ in the 32k tier and $64$ in the 128k tier, with a MBS of $1$ in both stages. The learning rate decreases linearly from $0.75 \times 10^{-4}$ to $3.75 \times 10^{-5}$ across the 32k tier and reaches $0$ at the end of the 128k tier. When $\theta_{\text{RoPE}}$ is increased, \VillaMoEBase keeps its partial RoPE configuration applied to $25\%$ of the head dimension, as well as BF16 precision with FP8 scaling and selective expert MLP recomputation. For parallelization, the 32k tier keeps the previous configuration ($TP=1$, $EP=8$, $CP$ disabled), while the 128k tier sets $TP=2$ and lowers Expert Parallelism to $EP=4$, with sequence parallelism enabled and $CP$ disabled.

\section{Evaluation}
\label{sec:evaluation}

We evaluate the final long-context checkpoints of \VillaMoEBase and \VillaDenseBase on a suite of 37 benchmarks under \textbf{0-shot} and \textbf{5-shot} in-context learning settings. All overall scores are unweighted averages across the 37 tasks, using normalized accuracy where available.

\subsection{Benchmark Suite}
\label{sec:eval_benchmarks}

The evaluation covers five European languages:
\begin{itemize}
    \item \textbf{English (12 benchmarks)}: ARC-Challenge~\cite{clark2018thinksolvedquestionanswering}, ARC-Easy~\cite{clark2018thinksolvedquestionanswering}, Belebele~\cite{Bandarkar_2024} (\texttt{eng}), CommonsenseQA~\cite{talmor2019commonsenseqaquestionansweringchallenge}, Global MMLU~\cite{singh-etal-2025-global} (\texttt{en}), Global PIQA~\cite{chang2026globalpiqaevaluatingcommonsense} (\texttt{en}), GSM8K~\cite{cobbe2021trainingverifierssolvemath}, HellaSwag~\cite{zellers-etal-2019-hellaswag}, OpenBookQA~\cite{mihaylov2018suitarmorconductelectricity}, SciQ~\cite{welbl-etal-2017-crowdsourcing}, WinoGrande~\cite{10.1145/3474381}, and XNLI~\cite{conneau-etal-2018-xnli} (\texttt{en}).
    \item \textbf{Italian (7 benchmarks)}: ARC-IT, Belebele (\texttt{ita}), EVALITA MP-MC~\cite{magnini2025evalitallmbenchmarkinglargelanguage}, Global MMLU (\texttt{it}), Global PIQA (\texttt{it}), HellaSwag-IT, and XCOPA-IT~\cite{ponti-etal-2020-xcopa}.
    \item \textbf{German (6 benchmarks)}: ARC-DE, Belebele (\texttt{deu}), Global MMLU (\texttt{de}), Global PIQA (\texttt{de}), HellaSwag-DE, and XNLI (\texttt{de}).
    \item \textbf{Spanish (6 benchmarks)}: ARC-ES, Belebele (\texttt{spa}), Global MMLU (\texttt{es}), Global PIQA (\texttt{es}), HellaSwag-ES, and XNLI (\texttt{es}).
    \item \textbf{French (6 benchmarks)}: ARC-FR, Belebele (\texttt{fra}), Global MMLU (\texttt{fr}), Global PIQA (\texttt{fr}), HellaSwag-FR, and XNLI (\texttt{fr}).
\end{itemize}

The benchmarks are further grouped into six task categories:
\begin{itemize}
    \item \textbf{Commonsense \& Physical Reasoning (13 tasks)}: Standard and localized versions of HellaSwag and Global PIQA, CommonsenseQA, WinoGrande, and XCOPA-IT.
    \item \textbf{Scientific \& Fact-Based QA (8 tasks)}: ARC (Challenge, Easy, and localized splits in DE, ES, FR, IT), OpenBookQA, and SciQ.
    \item \textbf{World Knowledge \& Multitask QA (6 tasks)}: Global MMLU (DE, EN, ES, FR, IT) and EVALITA MP-MC.
    \item \textbf{Reading Comprehension (5 tasks)}: Parallel Belebele evaluations across the five target European languages.
    \item \textbf{Natural Language Inference (4 tasks)}: Cross-lingual sentence-pair inference via XNLI (EN, DE, ES, FR).
    \item \textbf{Mathematical Problem Solving (1 task)}: Multi-step numerical problem solving via GSM8K.
\end{itemize}

While the overall 0-shot and 5-shot columns aggregate all 37 benchmarks, the per-language 5-shot columns in Table~\ref{tab:models_by_scale} report unweighted means over 12 tasks for English (including GSM8K, which has no counterpart in the other languages) and over 7, 6, 6, and 6 tasks for Italian, German, Spanish, and French, respectively. Table~\ref{tab:aggregate_by_task_type} reports the corresponding 5-shot averages across the six task categories.

\begin{table*}[htbp]
\centering
\small
\setlength{\tabcolsep}{4pt}
\caption{Aggregate 0-shot and 5-shot scores (\%) across 37 benchmarks, alongside the 5-shot per-language breakdown. Models are grouped by active parameter count and sorted in descending order by 5-shot overall score within each group; \VillaMoEBase and \VillaDenseBase are repeated across groups for reference.}
\label{tab:models_by_scale}
\resizebox{\textwidth}{!}{
\begin{tabular}{llclrrrrrrr}
\toprule
\textbf{Model} & \textbf{Origin} & \textbf{Data} &
\textbf{Parameters} &
\textbf{0-Shot} & \textbf{5-Shot} &
\textbf{EN} & \textbf{IT} & \textbf{DE} &
\textbf{ES} & \textbf{FR} \\
\midrule

\multicolumn{11}{l}{\textit{Models with up to 4B active parameters}} \\
\midrule

\highlightrow
\textbf{\VillaMoEBase} & EU & \checkmark & \textbf{15.5B / 3.9A} & 68.64 & 73.08 & 75.35 & 74.13 & 70.36 & 72.16 & 70.98 \\

Ministral-3-3B-Base & EU &  & 3.8B & 64.06 & 68.95 & 73.44 & 68.61 & 65.94 & 67.37 & 64.95 \\

Domyn-Edge-Base~\cite{domynedge} & EU & \checkmark & 3.9B & 60.34 & 65.71 & 71.92 & 64.69 & 61.69 & 63.55 & 60.65 \\

Lara-4-Mini-Base~\cite{lara4} & EU & \checkmark & 7.2B / 0.6A & 60.62 & 65.61 & 69.32 & 65.47 & 62.68 & 65.32 & 61.55 \\

Moonlight-16B-A3B~\cite{moonlight} & non-EU &  & 16.0B / 2.9A & 58.73 & 64.77 & 74.37 & 60.14 & 57.25 & 62.80 & 60.48 \\

SmolLM3-3B-Base & non-EU & \checkmark & 3.1B & 57.72 & 64.68 & 69.80 & 63.49 & 60.31 & 64.26 & 60.60 \\

LFM2.5-2.6B-Base & non-EU &  & 2.6B & 57.10 & 63.44 & 69.59 & 61.38 & 59.25 & 61.35 & 59.85 \\

MinervaE-20B-A3B-Base~\cite{MinervaE-20B-A3B2026} & EU & \checkmark & 20.5B / 3.4A & 57.80 & 63.39 & 68.61 & 67.14 & 56.06 & 60.00 & 59.30 \\

Qwen3.5-2B-Base~\cite{qwen35} & non-EU &  & 2.3B & 57.05 & 61.66 & 67.60 & 59.10 & 58.40 & 59.83 & 57.81 \\

Qwen1.5-MoE-A2.7B~\cite{qwen15moe} & non-EU &  & 14.3B / 2.7A & 57.27 & 61.45 & 70.20 & 58.91 & 55.98 & 57.89 & 55.94 \\

\highlightrow
\textbf{\VillaDenseBase} & EU & \checkmark & \textbf{2.4B} & 56.21 & 61.35 & 63.65 & 61.47 & 59.42 & 61.15 & 58.73 \\

DeepSeek-V2-Lite~\cite{deepseekv2} & non-EU &  & 16B / 2.4A & 54.81 & 61.29 & 67.93 & 59.52 & 56.41 & 59.59 & 56.66 \\

Villanova-2B-Base-2603 & EU & \checkmark & 2.4B & 46.88 & 52.07 & 54.92 & 52.43 & 50.47 & 51.24 & 48.38 \\

EuroMoE-2.6B-A0.6B-2512~\cite{euromoe} & EU &  & 2.6B / 0.6A & 44.36 & 46.06 & 48.36 & 47.48 & 43.67 & 45.11 & 43.13 \\

EuroLLM-1.7B~\cite{eurollm} & EU &  & 1.7B & 43.29 & 44.40 & 46.47 & 44.49 & 44.19 & 43.54 & 41.23 \\

salamandra-2b~\cite{salamandra} & EU & \checkmark & 2.3B & 42.47 & 43.52 & 47.20 & 42.66 & 42.22 & 41.70 & 40.30 \\

\midrule

\multicolumn{11}{l}{\textit{Models with more than 4B and up to 8B active parameters}} \\
\midrule

Ministral-3-8B-Base~\cite{ministral3} & EU &  & 8.4B & 68.69 & 74.06 & 77.06 & 74.79 & 71.70 & 73.37 & 70.24 \\

\highlightrow
\textbf{\VillaMoEBase} & EU & \checkmark & \textbf{15.5B / 3.9A} & 68.64 & 73.08 & 75.35 & 74.13 & 70.36 & 72.16 & 70.98 \\

Qwen3.5-4B-Base~\cite{qwen35} & non-EU &  & 4.7B & 65.34 & 70.85 & 75.69 & 70.57 & 67.32 & 69.37 & 66.52 \\

Apertus-v1.5-8B-Base~\cite{apertus15} & CH & \checkmark & 8.0B & 63.60 & 69.48 & 72.87 & 69.67 & 66.63 & 68.70 & 66.10 \\

Llama-3.1-8B~\cite{grattafiori2024llama} & non-EU &  & 8.0B & 62.17 & 66.89 & 71.70 & 67.19 & 62.57 & 65.30 & 62.82 \\

Mistral-7B-v0.3~\cite{mistral7b} & EU &  & 7.2B & 57.88 & 64.64 & 70.17 & 63.01 & 60.99 & 62.90 & 60.85 \\

gemma-4-E2B~\cite{gemma4} & non-EU &  & 5.1B (eff. 2.0B) & 56.41 & 61.86 & 64.74 & 61.66 & 59.24 & 61.89 & 58.91 \\

\highlightrow
\textbf{\VillaDenseBase} & EU & \checkmark & \textbf{2.4B} & 56.21 & 61.35 & 63.65 & 61.47 & 59.42 & 61.15 & 58.73 \\

Olmo-3-1025-7B~\cite{olmo3} & non-EU & \checkmark & 7.3B & 53.78 & 60.22 & 70.71 & 53.87 & 54.40 & 56.97 & 55.74 \\

OLMo-2-1124-7B~\cite{olmo2} & non-EU & \checkmark & 7.3B & 53.23 & 59.59 & 73.31 & 52.64 & 52.00 & 53.71 & 53.73 \\

Salamandra-7b~\cite{salamandra} & EU & \checkmark & 7.7B & 52.68 & 57.89 & 59.33 & 58.84 & 56.07 & 58.22 & 55.40 \\

Minerva-7B-base~\cite{minerva} & EU & \checkmark & 7.4B & 46.80 & 49.62 & 59.03 & 55.99 & 37.18 & 43.09 & 42.32 \\

\midrule

\multicolumn{11}{l}{\textit{Models with more than 8B active parameters}} \\
\midrule

Mistral-Small-3.1-24B-Base-2503~\cite{mistral_small_31} & EU &  & 24.0B & 72.29 & 77.40 & 79.64 & 79.30 & 75.28 & 76.05 & 74.13 \\

Qwen3.5-9B-Base~\cite{qwen35} & non-EU &  & 9.7B & 69.38 & 74.70 & 78.90 & 75.29 & 71.19 & 73.09 & 70.74 \\

Apertus-v1.5-70B-Base~\cite{apertus15} & CH & \checkmark & 70.0B & 67.10 & 73.34 & 76.48 & 74.34 & 70.02 & 71.99 & 70.57 \\

gemma-4-12B~\cite{gemma4} & non-EU &  & 12.0B & 67.27 & 73.14 & 75.69 & 74.01 & 71.78 & 72.44 & 69.09 \\

\highlightrow
\textbf{\VillaMoEBase} & EU & \checkmark & \textbf{15.5B / 3.9A} & 68.64 & 73.08 & 75.35 & 74.13 & 70.36 & 72.16 & 70.98 \\

gemma-2-9b~\cite{gemma2} & non-EU &  & 9.2B & 66.55 & 72.58 & 76.16 & 72.81 & 69.64 & 71.45 & 69.21 \\

Qwen3-8B-Base~\cite{qwen3technicalreport} & non-EU &  & 8.2B & 66.05 & 72.40 & 78.01 & 73.43 & 66.23 & 70.38 & 68.13 \\

prelude-base~\cite{prelude} & EU & \checkmark & 9.0B & 64.88 & 71.75 & 75.47 & 72.35 & 68.29 & 70.43 & 68.39 \\

Olmo-3-1125-32B & non-EU & \checkmark & 32.2B & 64.54 & 71.17 & 78.54 & 67.95 & 66.07 & 68.49 & 67.99 \\

ALIA-40b~\cite{alia40b} & EU &  & 40.4B & 61.74 & 71.16 & 73.92 & 72.21 & 68.34 & 70.50 & 67.90 \\

Nemotron-Nano-9B-v2-Base~\cite{nemotron_nano2} & non-EU &  & 8.9B & 66.32 & 70.50 & 75.92 & 69.83 & 66.41 & 68.28 & 66.77 \\

EuroLLM-22B-2512~\cite{eurollm} & EU &  & 22.6B & 64.39 & 70.45 & 73.40 & 71.54 & 68.43 & 69.06 & 66.68 \\

granite-4.1-8b-base~\cite{granite41} & non-EU &  & 8.4B & 59.47 & 69.67 & 75.46 & 68.41 & 65.54 & 67.44 & 65.92 \\

\highlightrow
\textbf{\VillaDenseBase} & EU & \checkmark & \textbf{2.4B} & 56.21 & 61.35 & 63.65 & 61.47 & 59.42 & 61.15 & 58.73 \\

\bottomrule
\end{tabular}%
}
\end{table*}

\begin{table}[p]
\centering
\caption{5-shot scores (\%) aggregated by task type. Each column is the flat mean over the benchmarks of that type; \textbf{Avg.} is the flat mean over all 37 benchmarks.}
\label{tab:aggregate_by_task_type}
\scriptsize\resizebox{\ifdim\width>\textwidth\textwidth\else\width\fi}{!}{%
\begin{tabular}{@{}llclrrrrrr|r@{}}
\toprule
\textbf{Model} & \textbf{Origin} & \textbf{Data} & \textbf{Parameters} & \textbf{Commonsense} & \textbf{Scientific} & \textbf{World Knowl.} & \textbf{Reading} & \textbf{NLI} & \textbf{Math} & \textbf{Avg.} \\
\midrule

\multicolumn{11}{l}{\textit{Models with up to 4B active parameters}} \\
\midrule

\highlightrow
\textbf{\VillaMoEBase} & EU & \checkmark & 15.5B / 3.9A & 79.69 & 69.21 & 65.94 & 89.31 & 50.76 & 69.14 & 73.08 \\

Ministral-3-3B-Base & EU &  & 3.8B & 72.15 & 65.10 & 65.13 & 86.78 & 48.98 & 71.87 & 68.95 \\

Domyn-Edge-Base & EU & \checkmark & 3.9B & 69.81 & 58.66 & 56.95 & 87.13 & 50.99 & 73.16 & 65.71 \\

Lara-4-Mini-Base & EU & \checkmark & 7.2B / 0.6A & 72.35 & 62.05 & 58.06 & 77.84 & 46.55 & 66.72 & 65.61 \\

Moonlight-16B-A3B & non-EU &  & 16.0B / 2.9A & 68.44 & 59.07 & 57.30 & 85.22 & 47.58 & 74.07 & 64.77 \\

SmolLM3-3B-Base & non-EU & \checkmark & 3.1B & 71.86 & 60.58 & 55.17 & 77.29 & 47.13 & 68.23 & 64.68 \\

LFM2.5-2.6B-Base & non-EU &  & 2.6B & 67.73 & 60.50 & 57.20 & 76.80 & 45.75 & 72.63 & 63.44 \\

MinervaE-20B-A3B-Base~\cite{MinervaE-20B-A3B2026} & EU & \checkmark & 20.5B / 3.4A & 72.02 & 60.72 & 52.57 & 71.98 & 48.37 & 54.66 & 63.39 \\

Qwen3.5-2B-Base & non-EU &  & 2.3B & 64.09 & 56.48 & 54.83 & 82.58 & 48.64 & 59.74 & 61.66 \\

Qwen1.5-MoE-A2.7B & non-EU &  & 14.3B / 2.7A & 68.13 & 55.03 & 53.40 & 76.16 & 46.72 & 59.67 & 61.45 \\

\highlightrow
\textbf{\VillaDenseBase} & EU & \checkmark & 2.4B & 69.70 & 59.73 & 49.84 & 70.82 & 48.62 & 38.29 & 61.35 \\

DeepSeek-V2-Lite & non-EU &  & 16B / 2.4A & 70.45 & 57.92 & 49.97 & 71.93 & 47.91 & 37.38 & 61.29 \\

Villanova-2B-Base-2603 & EU & \checkmark & 2.4B & 66.12 & 55.72 & 33.76 & 41.98 & 48.21 & 16.00 & 52.07 \\

EuroMoE-2.6B-A0.6B-2512 & EU &  & 2.6B / 0.6A & 62.33 & 52.91 & 26.63 & 23.44 & 46.31 & 8.34 & 46.06 \\

EuroLLM-1.7B & EU &  & 1.7B & 59.63 & 47.99 & 27.57 & 25.38 & 46.57 & 5.00 & 44.40 \\

salamandra-2b & EU & \checkmark & 2.3B & 58.97 & 48.20 & 26.01 & 23.89 & 45.36 & 1.21 & 43.52 \\
\midrule

\multicolumn{11}{l}{\textit{Models with more than 4B and up to 8B active parameters}} \\
\midrule

Ministral-3-8B-Base & EU &  & 8.4B & 77.84 & 69.28 & 71.27 & 91.04 & 52.98 & 79.23 & 74.06 \\

\highlightrow
\textbf{\VillaMoEBase} & EU & \checkmark & 15.5B / 3.9A & 79.69 & 69.21 & 65.94 & 89.31 & 50.76 & 69.14 & 73.08 \\

Qwen3.5-4B-Base & non-EU &  & 4.7B & 72.72 & 65.79 & 68.68 & 90.76 & 50.74 & 81.12 & 70.85 \\

Apertus-v1.5-8B-Base & CH & \checkmark & 8.0B & 76.59 & 66.04 & 61.14 & 83.49 & 49.08 & 66.19 & 69.48 \\

Llama-3.1-8B & non-EU &  & 8.0B & 74.69 & 60.83 & 57.81 & 83.73 & 50.50 & 49.81 & 66.89 \\

Mistral-7B-v0.3 & EU &  & 7.2B & 73.56 & 59.79 & 54.53 & 78.62 & 50.07 & 36.39 & 64.64 \\

gemma-4-E2B & non-EU &  & 5.1B (eff. 2.0B) & 70.68 & 60.12 & 50.13 & 74.00 & 48.64 & 23.50 & 61.86 \\

\highlightrow
\textbf{\VillaDenseBase} & EU & \checkmark & 2.4B & 69.70 & 59.73 & 49.84 & 70.82 & 48.62 & 38.29 & 61.35 \\

Olmo-3-1025-7B & non-EU & \checkmark & 7.3B & 61.91 & 57.04 & 51.90 & 80.71 & 48.87 & 56.79 & 60.22 \\

OLMo-2-1124-7B & non-EU & \checkmark & 7.3B & 65.37 & 56.15 & 48.11 & 73.33 & 45.52 & 68.31 & 59.59 \\

Salamandra-7b & EU & \checkmark & 7.7B & 72.66 & 60.98 & 42.68 & 52.22 & 47.63 & 1.90 & 57.89 \\

Minerva-7B-base & EU & \checkmark & 7.4B & 61.00 & 50.07 & 37.90 & 44.89 & 46.09 & 6.07 & 49.62 \\
\midrule

\multicolumn{11}{l}{\textit{Models with more than 8B active parameters}} \\
\midrule

Mistral-Small-3.1-24B-Base-2503 & EU &  & 24.0B & 83.15 & 70.77 & 75.48 & 93.31 & 54.18 & 80.36 & 77.40 \\

Qwen3.5-9B-Base & non-EU &  & 9.7B & 78.02 & 69.58 & 72.40 & 92.16 & 52.92 & 86.20 & 74.70 \\

Apertus-v1.5-70B-Base & CH & \checkmark & 70.0B & 81.66 & 68.74 & 64.90 & 88.60 & 50.03 & 69.75 & 73.34 \\

gemma-4-12B & non-EU &  & 12.0B & 79.33 & 67.52 & 67.70 & 90.87 & 52.66 & 63.68 & 73.14 \\

\highlightrow
\textbf{\VillaMoEBase} & EU & \checkmark & 15.5B / 3.9A & 79.69 & 69.21 & 65.94 & 89.31 & 50.76 & 69.14 & 73.08 \\

gemma-2-9b & non-EU &  & 9.2B & 79.18 & 68.25 & 64.79 & 89.07 & 52.22 & 67.17 & 72.58 \\

Qwen3-8B-Base & non-EU &  & 8.2B & 75.23 & 66.87 & 70.18 & 90.73 & 51.50 & 84.99 & 72.40 \\

prelude-base & EU & \checkmark & 9.0B & 78.22 & 65.62 & 64.67 & 86.89 & 53.21 & 77.63 & 71.75 \\

Olmo-3-1125-32B & non-EU & \checkmark & 32.2B & 74.29 & 66.41 & 64.66 & 91.13 & 54.64 & 74.07 & 71.17 \\

ALIA-40b & EU &  & 40.4B & 81.71 & 66.28 & 60.82 & 79.87 & 53.55 & 61.87 & 71.16 \\

Nemotron-Nano-9B-v2-Base & non-EU &  & 8.9B & 73.42 & 65.38 & 67.25 & 90.22 & 48.61 & 82.03 & 70.50 \\

EuroLLM-22B-2512 & EU &  & 22.6B & 78.56 & 66.40 & 61.84 & 84.80 & 50.92 & 55.34 & 70.45 \\

granite-4.1-8b-base & non-EU &  & 8.4B & 73.43 & 63.56 & 64.31 & 88.58 & 52.85 & 74.60 & 69.67 \\

\highlightrow
\textbf{\VillaDenseBase} & EU & \checkmark & 2.4B & 69.70 & 59.73 & 49.84 & 70.82 & 48.62 & 38.29 & 61.35 \\

\bottomrule
\end{tabular}%
}
\end{table}

\subsection{Results}
\label{sec:eval_results}

Table~\ref{tab:models_by_scale} compares \VillaMoEBase and \VillaDenseBase against selected European and international open-weight base models, grouped by active parameter count and ordered by 5-shot overall score. Table~\ref{tab:aggregate_by_task_type} further breaks down 5-shot performance by task category, providing a complementary view of model strengths and weaknesses.

\paragraph{\VillaMoEBase.}
\VillaMoEBase achieves \textbf{73.08\%} in 5-shot evaluation, improving by $+4.44$ points over its 0-shot score (68.64\%). Within the group of models with up to 4B active parameters, it ranks first overall and across all five target languages, outperforming Ministral-3-3B-Base (68.95\%) by more than four points. Its task-level performance is particularly strong in Commonsense \& Physical Reasoning (79.69\%) and Reading Comprehension (89.31\%), where it leads the evaluated models in its parameter group. It also achieves the highest score in Scientific \& Fact-Based QA (69.21\%) and World Knowledge \& Multitask QA (65.94\%), while showing comparatively weaker results in Mathematical Problem Solving and Natural Language Inference.

Compared with larger models, \VillaMoEBase remains competitive despite its limited active parameter count. It ranks second in the 4B--8B tier, behind Ministral-3-8B-Base (74.06\%), and remains competitive with several models in the $>$8B tier, including Apertus-v1.5-70B-Base (73.34\%) and gemma-4-12B (73.14\%). Among models with comparable sparse architectures, it substantially outperforms Moonlight-16B-A3B (64.77\%), Qwen1.5-MoE-A2.7B (61.45\%), and DeepSeek-V2-Lite (61.29\%). Its per-language results are also relatively balanced, with scores ranging from 70.36\% to 75.35\%, confirming consistent performance across the five target languages.

\paragraph{\VillaDenseBase.}
\VillaDenseBase advances from 56.21\% (0-shot) to \textbf{61.35\%} (5-shot, $+5.14$ points). Within the $\leq$4B active-parameter tier, it achieves results comparable to Qwen3.5-2B-Base (61.66\%) and DeepSeek-V2-Lite (61.29\%), while remaining below the strongest models in the group. Among European models in the sub-3B class, it outperforms Villanova-2B-Base-2603 (52.07\%), EuroMoE-2.6B-A0.6B-2512 (46.06\%), EuroLLM-1.7B (44.40\%), and salamandra-2b (43.52\%).

The task-level breakdown reveals a relatively balanced profile, with its strongest results in Reading Comprehension (70.82\%) and Commonsense \& Physical Reasoning (69.70\%), followed by Scientific \& Fact-Based QA (59.73\%). Performance is comparatively weaker in World Knowledge \& Multitask QA (49.84\%) and Natural Language Inference (48.62\%), while Mathematical Problem Solving remains a challenging category (38.29\%). Across languages, \VillaDenseBase shows relatively small differences between English (63.65\%) and the other four languages, with scores ranging from 58.73\% to 61.47\%, indicating consistent multilingual performance despite its smaller scale.

\subsection{Long-Context Evaluation (RULER)}
\label{sec:eval_ruler}

The 37-benchmark suite probes capabilities at short context. To measure whether the long-context extension actually yields usable long-range behaviour, we evaluate the final 128k checkpoint of each model with RULER~\cite{hsieh2024ruler}, over thirteen synthetic and realistic tasks: eight needle-in-a-haystack variants (single, multi-key and multi-value retrieval), and five further tasks: variable tracking, common-word and frequent-word extraction (synthetic) and question answering (SQuAD, HotpotQA), at context lengths of 4k, 8k, 16k, 32k, 64k and 128k tokens. The reported RULER score is the unweighted mean over the thirteen tasks at a given length, and the \emph{effective context length} (ECL) is the largest length at which the mean score remains at least as high as a fixed threshold of 85.6\%.

\begin{table}[htbp]
\centering
\small
\caption{RULER scores (\%, mean over 13 tasks) at increasing context lengths, and effective context length (ECL, tokens) defined as the longest length with a score at least equal to the RULER reference threshold of 85.6\%. Baselines are sorted in descending order by their 4k-token score; the \VillaFamily models are set apart by horizontal rules.}
\label{tab:ruler}
\begin{tabular}{lccccccc}
\toprule
\textbf{Model} & \textbf{4k} & \textbf{8k} & \textbf{16k} & \textbf{32k} & \textbf{64k} & \textbf{128k} & \textbf{ECL} \\
\midrule
Llama-3.1-8B~\cite{grattafiori2024llama} & 93.1 & 91.2 & 90.3 & 84.7 & 80.9 & 66.4 & 16\,384 \\
Qwen3-8B-Base~\cite{qwen3technicalreport} & 93.0 & 92.7 & 91.2 & 86.7 & -- & -- & 32\,768 \\
Qwen3-4B-Base~\cite{qwen3technicalreport} & 92.5 & 91.7 & 86.4 & 81.3 & -- & -- & 16\,384 \\
Mistral-7B-v0.3~\cite{mistral7b} & 92.1 & 87.8 & -- & -- & -- & -- & 8\,192 \\
OLMo-3-7B~\cite{olmo3} & 91.6 & 85.2 & 77.6 & 70.7 & -- & -- & 4\,096 \\
EuroLLM-22B~\cite{eurollm} & 91.0 & 85.2 & 80.7 & 73.2 & -- & -- & 4\,096 \\
Qwen3.5-9B-Base~\cite{qwen35} & 89.9 & 87.7 & 86.9 & 87.6 & -- & -- & 32\,768 \\
Qwen3.5-4B-Base~\cite{qwen35} & 87.2 & 86.9 & 85.9 & 87.0 & -- & -- & 32\,768 \\
\midrule
\highlightrow
\textbf{\VillaMoEBase} & 92.1 & 90.1 & 86.6 & 79.6 & 71.0 & 58.5 & 16\,384 \\
\highlightrow
\textbf{\VillaDenseBase} & 83.0 & 76.5 & 70.0 & 60.1 & 53.4 & 37.3 & $<$4k \\
\midrule
Villanova-2B-Base-2603~\cite{simonazzi2026villanova2b} & 73.3 & 63.6 & 52.8 & 47.0 & -- & -- & -- \\
\bottomrule
\end{tabular}%
\end{table}

\VillaMoEBase sustains a high RULER score over the whole 128k range: it is one point below the strongest baseline at 4k (92.1\% vs.\ 93.1\%) and decays with length: it stays above the 85.6\% threshold up to 16k (86.6\%), reaches 79.6\% at 32k and 58.5\% at 128k, i.e.\ about 64\% of its 4k score. Among the baselines, only Llama-3.1-8B is evaluated over the full 128k range, where it drops to 66.4\%; the other baselines are reported only up to 32k (Qwen3, Qwen3.5), 16k (Mistral-7B-v0.3 only up to 8k) or the lengths available. The per-length profile suggests that the 32k and 128k tiers of \VillaFamily do provide useful long-range retrieval: at 128k the single-needle tasks score between 85.8\% and 99.6\%, while the loss is concentrated in multi-key retrieval (65.8\%, 64.0\% and 17.4\% for the three variants) and in common-word extraction (1.1\%), i.e.\ in the hardest tasks, which are the most sensitive to interference between distractors.

\VillaDenseBase shows a weaker but consistent long-context behaviour: its RULER score is lower at every length than that of the 8B-class baselines (83.0\% at 4k, 70.0\% at 16k), and it falls to 37.3\% at 128k; the short-context regime is nonetheless functional (the three single-needle tasks score 98--100\% at 4k) and the decay with length is monotone and smooth. Its scores at 4k, 8k and 16k are nevertheless above those of the inaugural Villanova-2B-Base-2603 model (73.3\%, 63.6\% and 52.8\%), which was trained with a 4k context and degrades quickly beyond it. The gap with the dense 8B baselines is concentrated in the multi-key variants of needle retrieval (93.8\% at 4k and 0.2\% at 128k) and in the extraction tasks (CWE: 35.3\% at 4k, 0.3\% at 128k), while single-needle retrieval is solved at 4k--8k and degrades smoothly, which points to capacity and interference rather than to a failure of the context extension itself.

\paragraph{Training-stage evolution.} For \VillaDenseBase, the complete training trajectory has also been evaluated with the 0-shot protocol. During the stable phase, the plateau in validation loss is mirrored by a slowly but steadily increasing aggregate score; the annealing phase then produces a markedly steeper improvement per token --- the aggregate score of the last annealing checkpoints exceeds that of the end of pre-training by several points, consistent with the validation-loss trajectory of Figure~\ref{fig:dense_pretraining_curves}. The long-context tiers do not introduce a persistent drop in the short-context scores, which stay within the noise of the individual checkpoints ($\pm 1$--$2$ points on the aggregate). The final 128k checkpoint is the one retained as \VillaDenseBase.

\chapter{Post-Training}
\label{cha:posttrain}

This chapter describes in detail the post-training recipes of \VillaDenseFinal and \VillaMoEFinal. Post-training follows a three-stage pipeline, as sketched in Figure~\ref{fig:sketch}. Supervised Fine-Tuning (SFT), in Section~\ref{sec:sft}, teaches the model to follow instructions and to align with a chat format. Preference tuning with DPO and Reinforcement Learning with Verifiable Rewards (RLVR), described respectively in Sections~\ref{sec:dpo} and~\ref{sec:rl}, further enhance models' alignment and their capabilities. The evaluation framework and benchmarks are described in Section~\ref{sec:eval_posttrain}, where we also report the performance of \VillaDenseFinal and \VillaMoEFinal, including their intermediate stages.

\section{Supervised fine-tuning}
\label{sec:sft}

Supervised fine-tuning (SFT) starts from the base model checkpoints: \VillaDenseBase and \VillaMoEBase. Both are trained in a single stage on the same mixture. Like Qwen3~\cite{qwen3technicalreport} and Nemotron Nano~2~\cite{nemotron_nano2}, they support both \emph{thinking} and \emph{non-thinking} modes.

\paragraph{Chat Template.}
The chat template follows Qwen3~\cite{qwen3technicalreport} format. Every assistant turn is rendered with an explicit thinking block, see Figure~\ref{lst:sft_format}. At inference time the prompt ends with \texttt{<think>\textbackslash n} when thinking is on and with an empty block \texttt{<think>\textbackslash n\textbackslash n</think>\textbackslash n\textbackslash n} when it is off. 
During SFT, the loss is computed from \texttt{</think>\textbackslash n\textbackslash n} on examples without reasoning traces.

\paragraph{System Prompt.} Conversations without a system prompt receive the default \emph{``You are Villanova, a helpful AI assistant built by Villanova.AI.''}; about 12\% of them instead receive a neutral or reworded system prompt in the language of the conversation, so that the model does not depend on one fixed sentence. Tools are listed in the system turn and called in an XML-like format (\texttt{<tool\_call><function=name><parameter=\dots>}), with tool results returned in a user turn.

\begin{figure}[htbp]
\centering
\begin{minipage}{0.47\textwidth}
\begin{lstlisting}[frame=single,basicstyle=\ttfamily\scriptsize]
<|im_start|>system
You are Villanova, a helpful AI
assistant built by Villanova.AI.<|im_end|>
<|im_start|>user
Quanto fa 17 x 24?<|im_end|>
<|im_start|>assistant
<think>
17 x 24 = 17 x 20 + 17 x 4
= 340 + 68 = 408.
</think>

17 x 24 = 408.<|im_end|>
\end{lstlisting}
\centering\small (a) Thinking on (default)
\end{minipage}\hfill
\begin{minipage}{0.48\textwidth}
\begin{lstlisting}[frame=single,basicstyle=\ttfamily\scriptsize]
<|im_start|>system
You are Villanova, a helpful AI
assistant built by Villanova.AI.<|im_end|>
<|im_start|>user
Quanto fa 17 x 24?<|im_end|>
<|im_start|>assistant
<think>

</think>

17 x 24 = 408.<|im_end|>
\end{lstlisting}
\centering\small (b) Thinking off
\end{minipage}
\caption{Example of chat template with (a) and without (b) reasoning traces.}
\label{lst:sft_format}
\end{figure}

\subsection{Data}
\label{sec:sft_data}
\label{sec:sft_sources}
Both \VillaMoEBase and \VillaDenseBase are trained on the same data mixture that combines examples with and without reasoning traces. The collection has about 3.68M conversations in English, Italian, German, Spanish and French, consisting of \textasciitilde10.87B tokens. The full list of Table~\ref{tab:sft_sources} gives the mixture by domain, with the sources of each.

Most reasoning traces come from NVIDIA's open post-training collections (OpenMath\-Reasoning~\cite{openmathreasoning}, OpenCode\-Reasoning-2~\cite{opencodereasoning2}, the Llama-Nemotron post-training data~\cite{llamanemotron} and the Nemotron-SFT datasets), from the Dolci SFT data of OLMo~3~\cite{olmo3}, and from SmolTalk2~\cite{smollm3}. Direct answers come from the same collections with the reasoning removed and from tool-use datasets.

The multilingual data builds on our earlier work. Thirteen datasets come from Multi-SFT~\cite{baiamonte2026multisft}, our permissively licensed collection of instruction data in English, Italian, German, Spanish and French, built by translating or regenerating public datasets. Our translations of code and chat data (Python Alpaca, SelfCodeAlign, OpenAssistant~2) were already part of the SFT data of Villanova-2B~\cite{simonazzi2026villanova2b}, and for \VillaFamily we added translations of mathematics, tool-calling, WildChat and Nemotron instruction-following data. Table~\ref{tab:sft_languages} gives the mixture by language. English makes up 77\% of the conversations and each of the other four languages about 6\%. The answer is always in the language of the prompt, while the reasoning is almost always in English.

When a source has both a reasoning trace and a final answer for a prompt, the prompt goes to only one of the two sets, so the Think and Instruct sets share no prompts. We left out datasets that do not record which model generated each row, or whose generators or licences we could not confirm.

\begin{table}[htbp]
\centering
\scriptsize
\setlength{\tabcolsep}{3pt}
\caption{Composition of the SFT mixture by domain: conversations (rows) and tokens (billions) in the Think and Instruct sets after all filters, share of all conversations (\%), and the sources of each domain. Datasets in typewriter font are Villanova datasets, on Hugging Face under \texttt{VillanovaAI/}; those cited to Multi-SFT~\cite{baiamonte2026multisft} belong to that collection. Nemotron datasets are NVIDIA's (\texttt{nvidia/\dots}).}
\label{tab:sft_sources}
\begin{tabular}{@{}>{\raggedright\arraybackslash}p{2.2cm}rrrrr>{\raggedright\arraybackslash}p{7.3cm}@{}}
\toprule
 & \multicolumn{2}{c}{\textbf{Think}} & \multicolumn{2}{c}{\textbf{Instruct}} & & \\
\cmidrule(lr){2-3}\cmidrule(lr){4-5}
\textbf{Domain} & \textbf{Rows} & \textbf{Tok.} & \textbf{Rows} & \textbf{Tok.} & \textbf{Share} & \textbf{Sources} \\
\midrule
Mathematics & 415,855 & 4.19 & 384,513 & 0.27 & 21.7 & OpenMathReasoning~\cite{openmathreasoning}, Nemotron-Post-Training-v1~\cite{llamanemotron}, Nemotron-SFT-Math-v4, Nemotron-Math-Proofs-v2, Mixture-of-Thoughts~\cite{openr1}, SYNTHETIC-2~\cite{synthetic2}, GSM8K~\cite{cobbe2021trainingverifierssolvemath}; \texttt{multi-math} \\
\addlinespace
Instruction following & 489,504 & 1.19 & 378,859 & 0.36 & 23.6 & Dolci-Think-SFT~\cite{olmo3}, Nemotron-SFT-IF-Chat v2 and v3; \texttt{Multi-Persona-IF}~\cite{baiamonte2026multisft}, \texttt{Multi-Nemotron-SFT-Instruction-Following} \\
\addlinespace
Code & 151,344 & 0.99 & 358,077 & 1.16 & 13.8 & OpenCodeReasoning-2~\cite{opencodereasoning2}, Nemotron-SFT-Competitive-Programming-v2, Nemotron-SFT-OpenCode-v1; \texttt{multi-glaive-code-assistant-v3}, \texttt{multi-python-alpaca}, \texttt{Multi-SelfCodeAlign}~\cite{selfcodealign} \\
\addlinespace
Science and reasoning & 180,415 & 0.37 & 172,349 & 0.12 & 9.6 & Nemotron-SFT-Science-v2; \texttt{Multi-SciRIFF}, \texttt{Multi-FLAN-CoT}, \texttt{Multi-FLAN-Flan2021}, \texttt{Multi-FLAN-NIv2}, \texttt{Multi-FLAN-P3}, \texttt{Multi-TableGPT}~\cite{baiamonte2026multisft}, \texttt{Multi-TableGPT\_think} \\
\addlinespace
Multilingual chat and tasks & 153,831 & 0.38 & 515,451 & 0.23 & 18.2 & SmolTalk2~\cite{smollm3}, Nemotron-SFT-Multilingual-v1, Nemotron-Post-Training-v1 chat, Aya Collection~\cite{aya}, Europarl~\cite{europarl}; \texttt{multi\_smoltalk\_summarize\_no\_think}, \texttt{multi-smol\_rewrite}, \texttt{multi-dialogues}, \texttt{Multi-RAG-Multilingual}, \texttt{multi-dolly-15k}, \texttt{multi-mentorES}~\cite{baiamonte2026multisft}, \texttt{Multi-WildChat}, \texttt{multi-oasst2}, \texttt{Multi-UNER-LLM-inst}, \texttt{aya-masakhanews-en-fr} \\
\addlinespace
Tools and agents & 119,517 & 0.44 & 241,397 & 0.70 & 9.8 & Nemotron-SFT-Agentic-v4, Nemotron-Post-Training-v1 tool calling, Toucan~\cite{toucan}, When2Call~\cite{when2call}, Nemotron-Terminal-Corpus; \texttt{multi-xlam-function-calling-60k}~\cite{apigen}, \texttt{multi-smolagents-toolcalling-traces} \\
\addlinespace
Domains, safety and identity & 96,173 & 0.33 & 27,403 & 0.13 & 3.4 & Nemotron finance, long-context transduction, safety and BBQ sets; \texttt{multi-aya\_redteaming}, \texttt{Multi-Safety-Dataset}, \texttt{Multi-AdvBench}~\cite{baiamonte2026multisft}, identity: \texttt{Villanova-hard-coded} and the generated conversations of Section~\ref{sec:sft_identity} \\
\midrule
\textbf{Total} & 1,606,639 & 7.89 & 2,078,049 & 2.98 & 100 & \\
\bottomrule
\end{tabular}
\end{table}

\begin{table}[htbp]
\centering
\small
\setlength{\tabcolsep}{5pt}
\caption{Languages of the SFT mixture: conversations (rows) and tokens (billions) in the Think and Instruct sets, and share of all conversations (\%). The language is that of the conversation, checked with fastText.}
\label{tab:sft_languages}
\begin{tabular}{@{}lrrrrr@{}}
\toprule
 & \multicolumn{2}{c}{\textbf{Think}} & \multicolumn{2}{c}{\textbf{Instruct}} & \\
\cmidrule(lr){2-3}\cmidrule(lr){4-5}
\textbf{Language} & \textbf{Rows} & \textbf{Tok.} & \textbf{Rows} & \textbf{Tok.} & \textbf{Share} \\
\midrule
English & 1,362,075 & 7.38 & 1,480,695 & 2.67 & 77.2 \\
Italian & 58,381 & 0.12 & 151,805 & 0.08 & 5.7 \\
German & 61,977 & 0.13 & 150,565 & 0.08 & 5.8 \\
Spanish & 63,395 & 0.13 & 142,504 & 0.07 & 5.6 \\
French & 60,811 & 0.13 & 152,480 & 0.08 & 5.8 \\
\midrule
\textbf{Total} & 1,606,639 & 7.89 & 2,078,049 & 2.98 & 100 \\
\bottomrule
\end{tabular}
\end{table}

\paragraph{Curation.}
\label{sec:sft_curation}
All sources go through the same pipeline. Rows are converted to one message format, and the rows of the NVIDIA collections are joined back to their raw records, which give their generator and prompt source. Quality filters remove answers that switch to Chinese, Japanese or Korean, loops, truncated answers, broken tool calls, broken characters, chat-template tokens of other models, and answers in which the assistant claims to be another model. Prompts are deduplicated exactly and with MinHash, the language is checked with fastText, and rows longer than 32,768 tokens are removed rather than truncated, because a truncated trace teaches the model not to stop. Table~\ref{tab:sft_filters} gives the filter counts.

\begin{table}[htbp]
\centering
\small
\caption{Rows removed by the quality checks of the final build (both sets).}
\label{tab:sft_filters}
\begin{tabular}{lr}
\toprule
\textbf{Reason} & \textbf{Rows removed} \\
\midrule
Answer switches to Chinese, Japanese or Korean & 34,200 \\
Repeated text (loops) in the answer & 15,099 \\
Truncated answers & 9,972 \\
Duplicate tool names & 4,448 \\
Broken characters (U+FFFD) & 1,546 \\
Repeated text in the reasoning & 1,526 \\
Rows damaged by a repair step (caught by the tool-call decoder) & 1,279 \\
Chat-template tokens of other models in the text & 278 \\
Assistant claims to be another model or lab & 188 \\
Rows outside the five languages & 73 \\
\bottomrule
\end{tabular}
\end{table}

\paragraph{Tool calling.}
\label{sec:sft_tools}

Tool data comes in two forms. In the \emph{native} form the tools are passed to the chat template; in the \emph{prompt} form the tools and the output format are written into the user prompt, as in the Berkeley Function Calling Leaderboard (BFCL)~\cite{bfcl}. We turned native rows into prompt-form rows, masking some function names and adding unrelated functions as distractors, and built abstention rows in which no available function fits the request. The official BFCL decoder reads every prompt-form answer of the mixture.

\paragraph{Identity.}
\label{sec:sft_identity}
To teach the models who they are, we wrote a fact sheet with the name of the model, its developer and partners, its open release and its languages, and with what it must not claim: technical details that are not public, abilities it does not have, and any other identity. From this sheet DeepSeek-V4.1-Flash generated about 4,000 conversations in the five languages and in both modes, from direct questions (``Who are you?'') to attempts to make the model claim another identity. An LLM judge (Qwen3.5-122B) scored every row, and a sample was reviewed by hand.

\subsection{Training}
\label{sec:sft_training}

Models are fine-tuned with Megatron-Bridge~\cite{megatronbridge}. The settings are listed in Table~\ref{tab:sft_config}.

\begin{table}[htbp]
\centering
\footnotesize
\setlength{\tabcolsep}{7pt}
\caption{SFT configuration of \VillaDenseSFT and \VillaMoESFT.}
\label{tab:sft_config}
\begin{tabular}{@{}lll@{}}
\toprule
\textbf{Setting} & \textbf{\VillaDenseSFT} & \textbf{\VillaMoESFT} \\
\midrule
\multicolumn{3}{@{}l}{\emph{Shared by both models}} \\
Data & \multicolumn{2}{l@{}}{3.68M conversations, 10.87B tokens (Section~\ref{sec:sft_data})} \\
Sequence & \multicolumn{2}{l@{}}{Packed, 32,768 tokens, no attention or state across documents} \\
Batch & \multicolumn{2}{l@{}}{128 packed sequences ($\sim$4.2M tokens) per step, micro-batch 1} \\
Epochs & \multicolumn{2}{l@{}}{2} \\
Loss & \multicolumn{2}{l@{}}{Cross-entropy averaged over all loss tokens of the global batch} \\
Optimiser & \multicolumn{2}{l@{}}{AdamW ($\beta_1=0.9$, $\beta_2=0.98$, $\epsilon=10^{-8}$), no weight decay, clipping 1.0} \\
Learning rate & \multicolumn{2}{l@{}}{$5 \times 10^{-5}$, 3\% linear warm-up, linear decay to 0} \\
Precision & \multicolumn{2}{l@{}}{BF16, FP32 gradients and optimiser states (distributed optimiser)} \\
Hardware & \multicolumn{2}{l@{}}{4 nodes $\times$ 8 NVIDIA B200} \\
\midrule
\multicolumn{3}{@{}l}{\emph{Per model}} \\
Initialised from & \VillaDenseBase (128k) & \VillaMoEBase (128k) \\
Parameters (total / active) & 2.411B / 2.411B & 15.496B / 3.936B \\
Parallelism & DP=32 & TP=2 with SP, EP=4, DP=16 \\
Activation recomputation & None & Selective (normalisation, MoE) \\
Router & -- & Global-batch balancing $10^{-4}$, $z$-loss $10^{-3}$ \\
Optimiser steps & 4,848 & 5,176 \\
\bottomrule
\end{tabular}
\end{table}

\paragraph{Packing and loss.} The conversations are tokenised with their loss mask and packed first-fit, in shuffled order, into sequences of 32,768 tokens; no conversation is split across two packs. The document boundaries are passed to the attention kernels, so no token attends across documents and positions restart at every document~\cite{packing}; in \VillaMoEBase they also reset the short convolution and the recurrent state of the Gated DeltaNet layers~\cite{yang2025gateddeltanetworksimproving}. The loss is the per-token cross-entropy averaged over all loss tokens of the global batch: a long reasoning trace and a short answer count in proportion to their trained tokens, not as one sample each. We hold out 0.2\% of the conversations as a validation set.
\paragraph{Router.} For SFT the load of the MoE experts is balanced over the whole global batch rather than per micro-batch.

\begin{figure}[htbp]
    \centering
    \begin{subfigure}[b]{0.49\textwidth}
        \centering
        \includegraphics[width=\linewidth]{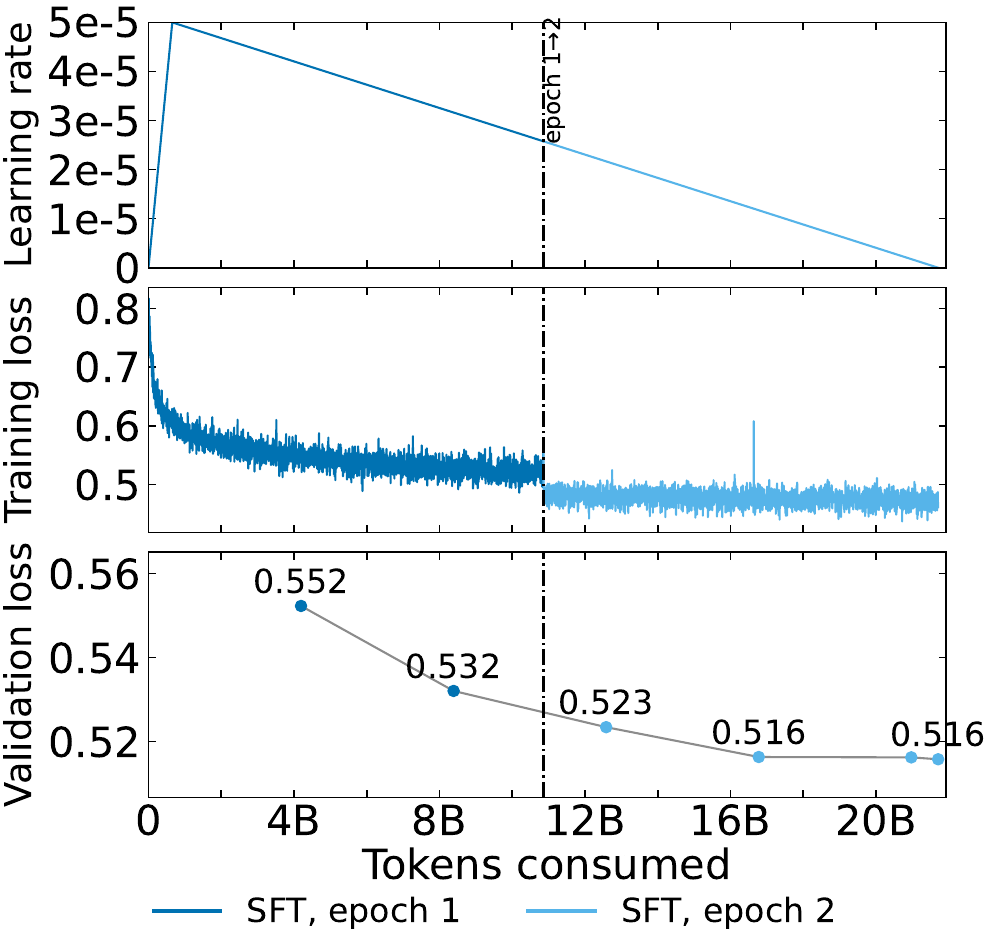}
        \caption{\VillaMoESFT}
        \label{fig:sft_moe_curves}
    \end{subfigure}\hfill
    \begin{subfigure}[b]{0.49\textwidth}
        \centering
        \includegraphics[width=\linewidth]{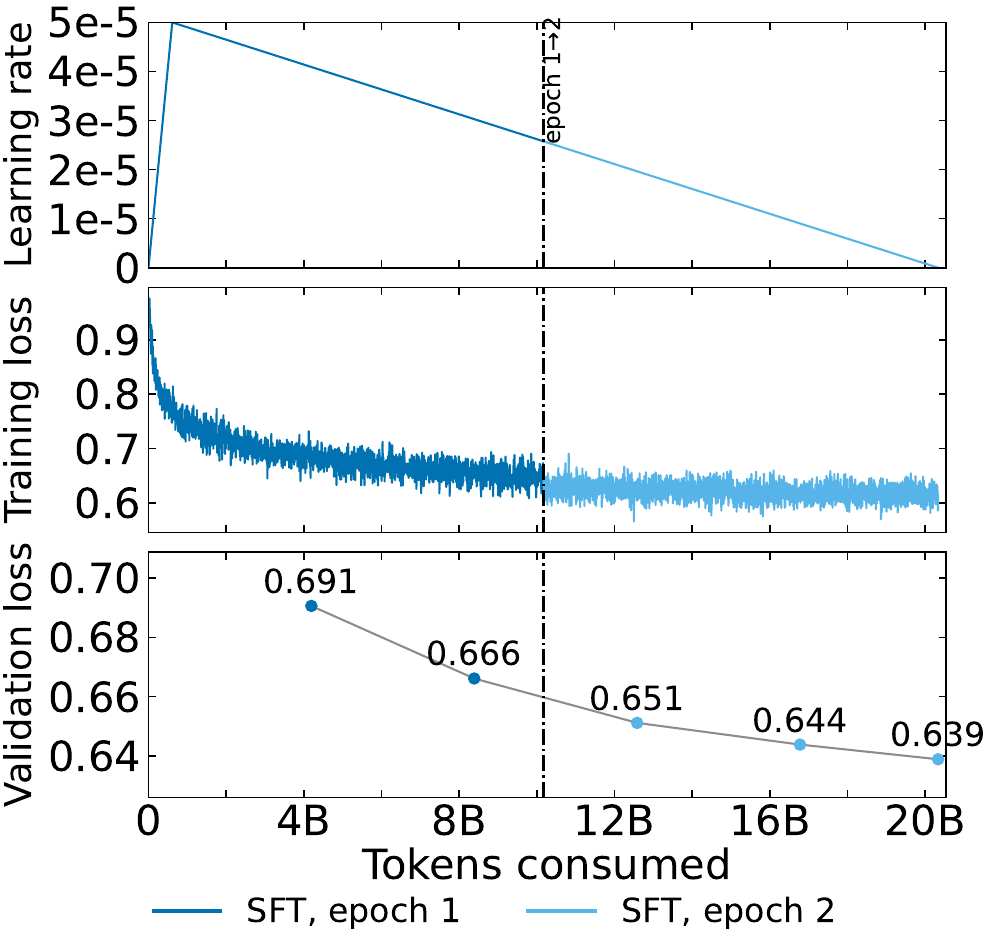}
        \caption{\VillaDenseSFT}
        \label{fig:sft_dense_curves}
    \end{subfigure}
    \caption{Learning-rate schedule (top), training loss (middle) and validation loss (bottom) of the two SFT runs, against consumed tokens (128 packed sequences of 32,768 tokens per step). The dash-dotted line marks the end of the first epoch; the validation loss is measured every 1,000 steps and at the end of training on the held-out 0.2\% of the mixture.}
    \label{fig:sft_curves}
\end{figure}

\section{Preference Tuning}
\label{sec:dpo}

In this stage we use Direct Preference Optimization (DPO)~\cite{rafailov2023dpo} to turn the supervised models into stronger assistants by training them on pairs of completions of different quality without an explicit reward model.

\subsection{Direct Preference Optimization}
\label{sec:dpo_intro}

DPO starts from the same constrained alignment objective as RLHF: maximize
the expected reward under a Kullback-Leibler penalty towards a frozen reference model
$\pi_{\text{ref}}$,
\begin{equation}
    \max_{\pi_\theta}\; \mathbb{E}_{x,\,y\sim\pi_\theta(\cdot\mid x)}\bigl[r(x,y)\bigr]
    - \beta\, \mathrm{KL}\bigl(\pi_\theta \,\|\, \pi_{\text{ref}}\bigr),
    \label{eq:dpo_objective}
\end{equation}
and exploits the fact that this problem has a closed-form optimal policy, so that the reward can be
re-parameterised in terms of the policy itself. Substituting the optimum back into the Bradley-Terry
preference model turns the problem into a simple classification loss on preference pairs
$(x, y_c, y_r)$, with $y_c$ the chosen and $y_r$ the rejected completion:
\begin{equation}
    \mathcal{L}_{\text{DPO}}(\theta)
    = -\,\mathbb{E}_{(x,y_c,y_r)\sim\mathcal{D}}
      \left[\log\sigma\!\left(\beta \log\frac{\pi_\theta(y_c\mid x)}{\pi_{\text{ref}}(y_c\mid x)}
      - \beta \log\frac{\pi_\theta(y_r\mid x)}{\pi_{\text{ref}}(y_r\mid x)}\right)\right].
    \label{eq:dpo_loss}
\end{equation}
The quantity in parentheses is the difference of two implicit rewards, each of which is the log-ratio
between the policy and the reference model; $\sigma$ is the logistic sigmoid and $\beta$ controls how
strongly the policy is allowed to move away from $\pi_{\text{ref}}$. Training is therefore off-policy
and supervised: it only requires a fixed dataset of preference pairs and the log-probabilities of the
reference model, with no sampling from the policy during training and no separate critic. This is why
DPO is cheap, stable and a good fit for a small team, and why it is still a standard post-training step
even in pipelines that later use RL with verifiable rewards~\cite{olmo3}.

\paragraph{Length normalisation.} The original DPO formulation sums the log-probabilities over the tokens of a completion, making sequence-level scores sensitive to completion length. To mitigate this effect, length-normalised variants of DPO have been explored in prior work. Meng et al.~\cite{simpo} investigate applying length normalisation to the original DPO objective, while Lambert et al.~\cite{lambert2025tulu3} adopt this variant in the Tülu 3 training recipe after finding it performs best in their experiments. Although its benefits may depend on the length distribution of the preference data, we follow this approach: as implemented in our trainer, the per-token log-probabilities of the chosen and rejected completions are summed and divided by their respective completion lengths before being used in Equation~\ref{eq:dpo_loss}.

\subsection{Preference Data}
\label{sec:dpo_data}

\paragraph{From completions to pairs.} Every DPO row is a triple: a prompt and two completions of that
prompt, one labelled chosen and the other rejected. We build all our pairs by sampling, from a
registry of open-weight instruction-tuned generators of different families and scales. For each
prompt we sample one completion per generator with vLLM~\cite{vllm} at temperature $0.2$,
top-$p$ $0.9$ and a 2,048-token limit, discard truncated completions, and then assign the roles
according to the generator each completion came from: within a pair, the completion produced by the stronger generator is chosen and the completion produced by the weaker one is rejected. Since the assignment depends only on the identity of the generator, it carries no per-example judgement of the answers themselves.

The generator groups are not the same for every prompt, because a single global assignment would neglect the effect of the source and language of the prompt and thus increase the risk of producing pairs that do not encode a real quality difference. Specifically, we use the following criteria:
\begin{itemize}
    \item \textbf{Language.} The pool of generators differs between English and non-English languages, since not all models support the other European languages.
    \item \textbf{Safety.} The generators considered have already undergone safety alignment, so they answer unsafe prompts with a refusal or a safe completion which makes it hard to obtain a genuinely unaligned rejected response from them. We therefore use SmolLM3-3B~\cite{smollm3}, which is comparatively prone to producing unsafe answers, driven by a dedicated system prompt, while the chosen completions come from the other models, driven by a safety-oriented system prompt.
\end{itemize}

\paragraph{Why not an LLM judge.} The common strategy is to rank all candidate completions of a prompt with an LLM-as-a-judge~\cite{olmo2, lambert2025tulu3, cui2023ultrafeedback}. Judges are expensive at this scale, and their verdicts are sensitive to superficial factors such as length, formatting and the resemblance between the judge and the generator that produced the answer, which makes rankings unstable. The delta-learning hypothesis~\cite{geng2025delta} proposed the cheaper substitute that we consider here: a single pair of models, with the larger one within the same family always chosen. However, our own study of this hypothesis~\cite{curci2026delta} shows, theoretically and empirically, that a fixed pair is likely to inject a systematic, generator-dependent
bias into the preference label --- chosen and rejected completions from the same pair can be
separated almost perfectly from style and formatting features alone, independently of answer
quality --- and that DPO trained on such data consistently underperforms multi-model data, with
training dynamics consistent with reward hacking on those biases. The same study shows that simply
increasing the number of generators, even without a judge, mitigates the effect.
\VillaFamily's preference data is therefore built exactly as in that work: generators are grouped
into capability tiers, and for every example we use uniform sampling to select one of the pairings (high, mid), (high, low) or
(mid, low) and then the chosen and rejected generator, so that no single model
pair dominates the mixture and the shortcut features do not track the label.

\paragraph{Ranking the generators.} The tiers are not defined by parameter count, which does not predict completion quality across families, but by downstream benchmark performance on the three capability clusters that our prompt mixture covers: instruction following, mathematics and code. Following~\cite{curci2026delta}, we use IFEval~\cite{ifeval}, GSM8K~\cite{cobbe2021trainingverifierssolvemath} and MBPP~\cite{mbpp} as the ranking benchmarks, group the generators into three tiers from their scores, and use the same coarse ordering to assign the chosen and rejected roles.

\begin{table}[htbp]
\centering
\small
\setlength{\tabcolsep}{4pt}
\caption{Composition of the preference data by domain: number of preference pairs, share of the
mixture, and the sources that contribute to each block.}
\label{tab:dpo_data}
\begin{tabular}{p{4.6cm}rrp{7.2cm}}
\toprule
\textbf{Domain} & \textbf{Pairs} & \textbf{Share} & \textbf{Sources} \\
\midrule
Instruction following & 76,564 & 27.8 & Villanova-AI multilingual instruction following~\cite{baiamonte2026multisft} (Persona-IF~\cite{lambert2025tulu3}, FLAN~2021~\cite{flan}, P3~\cite{sanh2022t0}) \\
Mathematics and science & 74,010 & 26.9 & Villanova-AI FLAN chain-of-thought~\cite{baiamonte2026multisft,flan}, SciRIFF~\cite{sciriff} \\
Code & 69,357 & 25.2 & Villanova-AI Python Alpaca~\cite{baiamonte2026multisft}, SelfCodeAlign~\cite{selfcodealign} \\
Mathematics & 25,582 & 9.3 & AquaRat~\cite{aquarat}, GSM8K~\cite{cobbe2021trainingverifierssolvemath}, MATH~\cite{hendrycksmath} \\
Chat and multilingual & 18,981 & 6.9 & SmolTalk-2~\cite{smollm3}, OpenAssistant~2~\cite{oasst}, smol-rewrite~\cite{smollm2}, RAG-Multilingual \\
Translation and summarisation & 5,833 & 2.1 & Aya collection~\cite{aya}: CNN/DailyMail~\cite{hermann2015cnn} and NER templates \\
Safety & 5,189 & 1.9 & AdvBench~\cite{zou2023advbench}, Aya red-teaming~\cite{aakanksha2024prism}, the Villanova-AI safety set~\cite{baiamonte2026multisft} \\
\midrule
\textbf{Total} & 275,516 & 100 & \\
\bottomrule
\end{tabular}
\end{table}

\paragraph{Composition.} Table~\ref{tab:dpo_data} gives the mixture by domain. Instruction following is the largest block (27.8\%), closely followed by mathematics and science (26.9\%) and Code (25.2\%). Together with standalone Mathematics (9.3\%), these four largest blocks account for nearly 90\% of the pairs, while chat and multilingual, translation and summarisation, and safety make up the remainder. The prompt blocks are the same ones used in the SFT mixture (Section~\ref{sec:sft_sources}), so the preference stages act on the instructions that the model was already fine-tuned on, in the same five languages. All pairs are in the non-thinking mode: the prompt ends with the empty thinking block (Section~\ref{sec:sft}) and both completions are direct answers.

\begin{table}[htbp]
\centering
\small
\setlength{\tabcolsep}{5pt}
\caption{Generators used to build the preference pairs, grouped into the three general capability tiers of Section~\ref{sec:dpo_data}. Tiers are defined by aggregate accuracy on the ranking benchmarks.}
\label{tab:dpo_generators}
\begin{tabular}{lp{0.88\textwidth}} %
\toprule
\textbf{Tier} & \textbf{Generators} \\
\midrule
High & SmolLM3-3B~\cite{smollm3}, Qwen2.5-7B-Instruct~\cite{qwen2_5}, gemma-4-E2B-it~\cite{gemma4} \\
Mid & OLMo-2-1B-Instruct~\cite{olmo2}, Mistral-7B-Instruct-v0.2~\cite{mistral7b}, SmolLM2-1.7B-Instruct~\cite{smollm2}, Qwen3-0.6B~\cite{qwen3technicalreport} \\
Low & Qwen2-0.5B-Instruct~\cite{qwen2}, Yi-6B-Chat~\cite{yi} \\
\bottomrule
\end{tabular}
\end{table}

\subsection{Training}
\label{sec:dpo_training}

We train starting from the SFT checkpoint using an identical recipe for both models. Each sequence is scored by the reference model, the initial SFT checkpoint, with reference log-probabilities precomputed once and reused across all sweep runs. Training is implemented using TRL~\cite{TRL} and DeepSpeed~\cite{deepSpeed, deepSpeedMoE}, which implements both ZeRO~\cite{zero} and expert parallelism. Precomputing the reference log-probabilities eliminates the need to retain or run the reference model during training, significantly reducing peak memory consumption and allowing us to train without gradient checkpointing. We use gradient accumulation with a different number of steps depending on the model and expert parallelism. The dataset consists of single-turn conversations in chat format, padded to a maximum length of 2,048 tokens on the response side. Each training run uses one node with 8 B200 GPUs and takes 1 hour for \VillaDenseDPO and 3 hours for \VillaMoEDPO.

\begin{table}[htbp]
\centering
\footnotesize
\setlength{\tabcolsep}{6pt}
\caption{Hyperparameters of the \VillaFamily DPO runs.}
\label{tab:dpo_config}
\begin{tabular}{@{}ll@{}}
\toprule
\textbf{Setting} & \textbf{Value} \\
\midrule
Loss & sigmoid DPO, length-normalised (\texttt{loss\_type="sigmoid\_norm"}) \\
Sequence length & 2,048 tokens \\
Effective Batch Size & 128 \\
Training Steps & 2,152 (1 Epoch) \\
Optimiser & AdamW ($\beta_1=0.9$, $\beta_2=0.999$, $\epsilon=10^{-8}$), no weight decay \\
Learning-rate schedule & linear decay, 10\% warm-up \\
Gradient clipping & $1.0$  \\
Precision & BF16 \\
Sweep & learning rate $\in\{5\times10^{-7},7\times10^{-7},1\times10^{-6},3\times10^{-6}\}$, $\beta\in\{5,10\}$ \\
\bottomrule
\end{tabular}
\end{table}

Table~\ref{tab:dpo_config} lists the hyperparameters that we used. To select the configuration we use the held-out development sets of Table~\ref{tab:dev_data} and we keep the checkpoint whose average score is the highest. Note that although using MATH training examples for development would be uninformative in SFT and RLVR, where training directly set improving performance on these examples, DPO optimizes completion preferences rather than answer correctness, so a lower training loss does not necessarily imply higher accuracy (e.g. the model can learn formatting and disregard correctness). The best hyperparameters selected are a learning rate of $5\times10^{-7}$ and $\beta=5.0$ for \VillaMoEDPO, and a learning rate of $5\times10^{-7}$ and $\beta=10.0$ for \VillaDenseDPO.

\begin{table}[htbp]
\centering
\footnotesize
\setlength{\tabcolsep}{5pt}
\caption{Development data used to select the best DPO checkpoint.}
\label{tab:dev_data}
\begin{tabular}{@{}lllr@{}}
\toprule
\textbf{Benchmark} & \textbf{Domain} & \textbf{split} & \textbf{Items} \\
\midrule
AQuA-RAT~\cite{aquarat}      & Mathematics              & val                     & 254 \\
MATH~\cite{hendrycksmath}    & Mathematics              & train          & 7,500 \\
DROP~\cite{drop}             & Reading comprehension    & train, sampled                 & 500 \\
MBPP~\cite{mbpp}             & Code                     & val                     & 90 \\
M-MMLU~\cite{hendrycks2021measuringmassivemultitasklanguage}, en     & Knowledge                & val                            & 1,449 \\
IFBench~\cite{ifbench}       & Instruction following    & test            & 300 \\
\bottomrule
\end{tabular}
\end{table}

\section{Reinforcement Learning}
\label{sec:rl}

While DPO provides a lightweight and effective approach to preference alignment, particularly for qualities that are difficult to define through explicit reward functions, such as conversational quality, helpfulness, and safety, preference optimization is unlikely to maximize performance on tasks with verifiable outcomes.

\subsection{On-Policy Learning}
\label{sec:rl_onpolicy}

\paragraph{Why on-policy.} Starting from the DPO checkpoints, to further improve the model's performance on verifiable domains, we employ Reinforcement Learning with Verifiable Rewards (RLVR) as a final training stage. Specifically, we leverage Group Relative Policy Optimization (GRPO) \cite{deepseekmath_grpo}, training on a mixture of mathematical, code-generation, and instruction-following prompts with verifiable rewards. The primary objective is to improve the probability of producing correct answers in a single generation, thereby increasing Pass@1 and practical usability. While whether RLVR genuinely expands the underlying reasoning capabilities of a model remains debated \cite{doesRL_incentize_reasoning,RLVR_incentize_reasoning}, improvements in single-attempt accuracy provide a direct and meaningful benefit for deployment. 

\paragraph{Objective.}
In an ideal on-policy setting, trajectories are sampled from the same policy
whose parameters are being optimized. A standard policy-gradient update can
therefore be written as
\[
    \nabla_\theta \mathcal{J}(\theta)
    =
    \mathbb{E}_{o\sim\pi_\theta}
    \left[
        R(o)\nabla_\theta\log\pi_\theta(o)
    \right].
\]
In practical RL frameworks, however, generation and optimization are performed
by different engines and are often asynchronous. To account for this, we
distinguish three policies: the sampler
$\pi_{\text{sampler}}(\theta_{\text{old}})$, which generates trajectories
using the inference engine (vLLM); the training-engine policy
$\pi_{\text{trainer}}(\theta_{\text{old}})$, which evaluates those same
trajectories using the training engine (Megatron-LM) and the weight snapshot
used during generation; and the current trainer
$\pi_{\text{trainer}}(\theta)$, whose parameters are being optimized.

This distinction gives rise to two sources of distribution mismatch. The
first is the \emph{engine mismatch}~\cite{yao2025offpolicy}, arising from differences in the
probabilities assigned by the inference and training engines, even when
using identical weights. The second is the \emph{policy staleness}, arising
when the parameters used for generation differ from the current training
parameters. These discrepancies can be accounted for through two separate
importance ratios: a truncated importance sampling correction (TIS) for the
engine mismatch, and the usual PPO ratio for the policy mismatch. An
off-policy GRPO-style objective incorporating these terms can be expressed
as
\begin{equation}
\begin{aligned}
    \mathcal{J}(\theta)
    =
    \mathbb{E}_{q,\,\{o_i\}\sim
    \pi_{\text{sampler}}(\theta_{\text{old}})}
    \Bigg[
        \frac{1}{\sum_{i=1}^{G}|o_i|}
        \sum_{i=1}^{G}\sum_{t=1}^{|o_i|}
        &\rho_{i,t}^{\mathrm{TIS}}
        \min\Big(
            r_{i,t}(\theta) A_i, 
        \operatorname{clip}\big(
            r_{i,t}(\theta),1-\epsilon_{\text{low}},1+\epsilon_{\text{high}}
        \big) A_i
        \Big)
    \Bigg] \\
    &- \beta\,
    \mathrm{KL}\!\left(
        \pi_{\text{trainer}}(\theta)
        \,\|\,\pi_{\text{ref}}
    \right),
    \label{eq:rl_general}
\end{aligned}
\end{equation}
where the two importance ratios are defined as
\[
    \rho_{i,t}^{\mathrm{TIS}}
    =
    \min\left(
        \frac{
            \pi_{\text{trainer}}(o_{i,t}\mid q,o_{i,<t};
            \theta_{\text{old}})
        }{
            \pi_{\text{sampler}}(o_{i,t}\mid q,o_{i,<t};
            \theta_{\text{old}})
        },
        C
    \right),
\]
and
\[
    r_{i,t}(\theta)
    =
    \frac{
        \pi_{\text{trainer}}(o_{i,t}\mid q,o_{i,<t};\theta)
    }{
        \pi_{\text{trainer}}(o_{i,t}\mid q,o_{i,<t};
        \theta_{\text{old}})
    }.
\]
Here, $A_i$ denotes the group-relative advantage of completion $i$,
$\epsilon_\text{low},\epsilon_\text{high}$ control PPO clipping, $C$ limits the TIS correction, and
$\beta$ controls the KL regularization against a reference policy.
The following sections discuss these components and the different
design choices they entail.

\paragraph{Removing TIS.}
We set $\rho_{i,t}^{\mathrm{TIS}}=1$ and $\pi_{\text{trainer}}(o_{i,t}\mid q,o_{i,<t};\theta_{\text{old}}) = \pi_{\text{sampler}}(o_{i,t}\mid q,o_{i,<t};\theta_{\text{old}})$, which corresponds to omitting the explicit correction for engine mismatch. This choice is motivated by the combination of training
precision and sequence length. In our setting, response sequences are
relatively short (at most 4,096 tokens), and control
experiments show that the discrepancy between vLLM and Megatron token
probabilities is negligible when training in BF16. Consequently, applying
TIS would introduce additional computational overhead without providing
a meaningful correction.

This trade-off changes when using lower training precision, such as FP8,
where numerical discrepancies between the inference and training engines
become more significant and TIS is needed to correct them. However, TIS
requires an additional forward pass through the training engine to
recompute the log-probabilities of sampled tokens using the rollout
weight snapshot. In our setting, the cost of this additional computation
can outweigh the throughput gains obtained from FP8 training, making
BF16 without TIS a more efficient choice.

\paragraph{Additional Distribution Mismatches}
To further mitigate trainer-sampler discrepancies, we employ router replay, which records expert-routing decisions during inference and replays them during training~\cite{moe_router_replay}. Additionally, we use sampling parameters that preserve the full vocabulary distribution, avoiding sampling-induced distribution mismatches and eliminating the need to propagate sampling masks, which would otherwise introduce additional overhead and reduce sampling throughput~\cite{deepseekai2025deepseekv32pushingfrontieropen}.

\paragraph{Following DAPO.}
Following DAPO \cite{DAPO}, we adopt four design choices. First, we remove the KL penalty by setting $\beta=0$, eliminating the need for a reference model and its associated forward passes. Our experiments show no noticeable degradation on the evaluation benchmarks without this regularization. Second, we employ asymmetric clipping of the sampling stale policy importance ratio, using $\epsilon_{\text{low}}=0.2$ and $\epsilon_{\text{high}}=0.28$. The wider upper bound allows larger probability increases for positively advantaged tokens, which we find empirically results in higher downstream performance and higher entropy which facilitates exploration. Third, we use token-level loss aggregation, normalizing the objective by the total number of response tokens rather than averaging over sequences. This is particularly relevant in our setting, where different data sources have substantially different token budgets (see Table~\ref{tab:rl_data}). Consequently, longer and more complicated responses contribute proportionally more to the overall objective. Finally, we also adopt a per-source soft overlong penalty with a buffer equal to $\sim10\%$ of the token budget, which gradually penalizes responses as they approach the hard limit. This penalty is not applied to instruction-following data where the required tokens to provide a correct answer can not be reliably estimated due to their heterogeneous topics.

\paragraph{GRPO as the advantage estimator.}
We employ standard GRPO \cite{deepseekmath_grpo}, computing each completion's advantage by centering its reward around the mean reward of the group sampled for the same prompt and normalizing by the group's reward standard deviation. This removes the need for a separately parameterized value model, reducing the memory, computational and complexity overhead associated with training an additional network.

\subsection{Data}
\label{sec:rl_data}

Our RL mixture combines mathematical reasoning, code generation and
instruction-following tasks, covering the main capabilities targeted
during SFT and DPO. Table~\ref{tab:rl_data} reports its approximate
composition. The two models use independently difficulty-filtered
prompt pools, so the counts are slightly different.

\begin{table}[htbp]
\centering
\footnotesize
\caption{Approximate composition of the RL training mixture. Counts are rounded averages across the two model-specific pools.}
\label{tab:rl_data}
\begin{tabular}{lrr}
\toprule
\textbf{Source} & \textbf{Prompts} & \textbf{Token Budget} \\
\midrule
MATH \cite{hendrycksmath} & $\sim$3,300 & 4,096 \\
GSM8K \cite{cobbe2021trainingverifierssolvemath} (Multilingual) & $\sim$10,500 & 512 \\
TACO \cite{li2023taco}& $\sim$2,000 & 2,048 \\
MBPP \cite{mbpp} & $\sim$300 & 1,024 \\
Instruction following & $\sim$1,700 & 1,024 \\
\midrule
\textbf{Total} & $\sim$17,800 & - \\
\bottomrule
\end{tabular}
\end{table}

\paragraph{Multilingual GSM8K.}
\label{sec:rl_multilingual}
We translate the GSM8K training split into Italian, German, Spanish and
French using Qwen3.5-35B-A3B \cite{qwen35}, instructing
the model to preserve all numbers, units and names without solving
the problems. To validate translation quality, we solve each translated
problem five times at temperature $0.7$ and retain it only if a majority
of the attempts recover the original ground-truth answer. This provides
an automatic check that the information required to solve the problem
has been preserved.

\paragraph{Instruction following.}
\label{sec:rl_if}
General instruction-following quality is difficult to assess
programmatically. We therefore adopt a narrower formulation based on
a subset of the constraints in the IFEval taxonomy \cite{ifeval}.
Each prompt is paired with a single constraint, expressed in the
language of the original document, and evaluated by a programmatic
checker. The reward is the fraction of constraint checks satisfied,
independently of the quality of the underlying answer.

Importantly, constraints are selected to avoid conflicting with the
task itself or preventing the production of a meaningful answer.
For example, formatting constraints must remain compatible with
required output structures such as JSON, while length and sentence
constraints must be appropriate for the expected response. Constraint
parameters are sampled independently for each prompt, avoiding a
fixed set of thresholds that the model could memorize.

\subsubsection{Offline Filtering}
\label{sec:rl_filtering}

\paragraph{The problem.} Because GRPO computes advantages relative to the
rewards within each prompt's rollout group, prompts for which all $G$
completions receive the same reward produce zero advantages and therefore
contribute no policy-gradient signal. Recent work highlights the importance
of addressing this issue, showing that avoiding uninformative rollouts can
substantially improve training efficiency, while selecting appropriately
challenging prompts is important for achieving further reasoning
improvements \cite{zheng2025actpaysefficientreinforcement,Polaris2025}.

\paragraph{Estimating each prompt's difficulty.} Before training, we roll out each candidate prompt $k$ times with the initial policy and record $p_i$, the average correctness (avg@$k$) of prompt $i$, which we treat as its estimated solve probability. We use the same sampling parameters used during training.

\paragraph{Selection rule.} The subset we train on should lie in a trainable regime, where the model sometimes succeeds and sometimes fails, and within that regime it should lean towards the
prompts that are still hard for the model, since those are the ones from which an on-policy update
can still learn. We realise this by sampling from the pool with a probability that is a Gaussian
function of the distance from a target accuracy interval, so that most of the mass falls in the band
we want and decays smoothly outside it, with a bias towards the challenging side. Concretely, for each source we choose five parameters: a sampling fraction $P$, a ceiling $p_{\max}$ on the estimated solve probability, the lower and upper bounds $a_\ell$ and $a_h$ of the target accuracy interval, and a threshold $a_{\text{keep}}$ for mandatory inclusion. The ceiling matters mostly for sources that are easy for the model, where removing the reliably solved prompts becomes important; the target interval defines the trainable regime, while $a_{\text{keep}}$ ensures that sufficiently difficult prompts are always retained providing a hard tail from which the most is to be learned and a purely
proportional draw would discard most such prompts simply because they can be rare in the source. The subset is then built in three steps.
\begin{enumerate}
    \item \textbf{Eligibility.} A prompt is eligible if $p_i < p_{\max}$.
    \item \textbf{Mandatory inclusion.} Every eligible prompt with $p_i < a_{\text{keep}}$ is put in the subset unconditionally. 
    \item \textbf{Weighted fill.} The remaining slots, to reach $P\cdot N$ where $N$ is the source size, are filled by sampling without replacement from the non-mandatory eligible pool, with weights defined as
    \begin{equation}
        w_i = \exp\!\left(-\frac{1}{2}\left(\frac{d_i}{\sigma}\right)^{2}\right),
        \qquad
        d_i = \max\!\left(a_\ell - p_i,\, 0\right) + \max\!\left(p_i - a_h,\, 0\right),
        \qquad
        \sigma = \frac{a_h - a_\ell}{4},
        \label{eq:weights}
    \end{equation}
    which assigns unit weight inside $[a_\ell,a_h]$ and Gaussian-decaying weights outside it, with standard deviation equal to one quarter of the interval width.
\end{enumerate}

\paragraph{How the parameters change across sources.} The five parameters are set per source. This flexibility is the point of doing the filtering offline, since the same threshold would be far too strict for a source where the model already succeeds on most prompts and far too loose for one composed of problems it almost never solves.

\begin{figure}[htbp]
    \centering
    \includegraphics[width=0.49\linewidth]{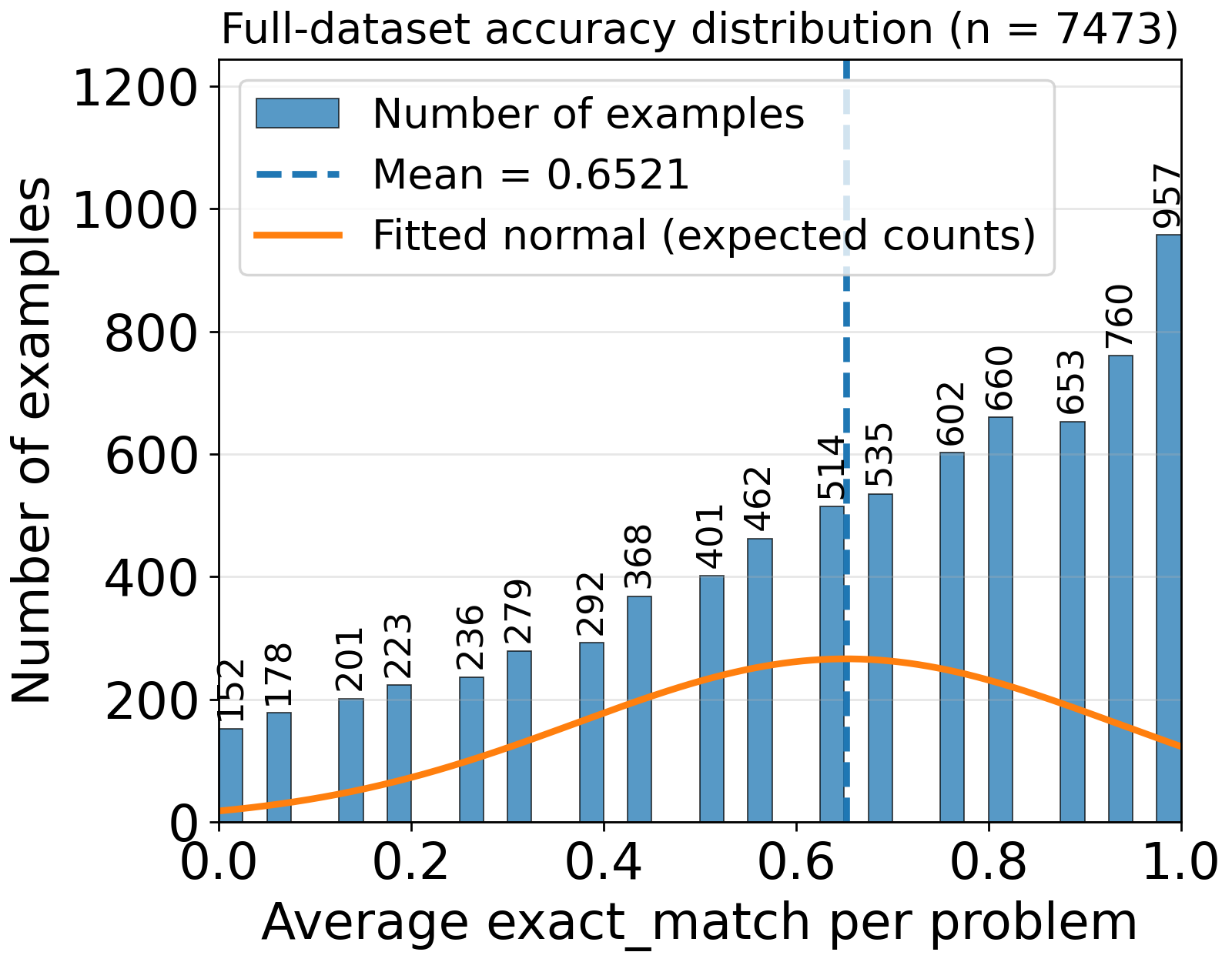}
    \includegraphics[width=0.49\linewidth]{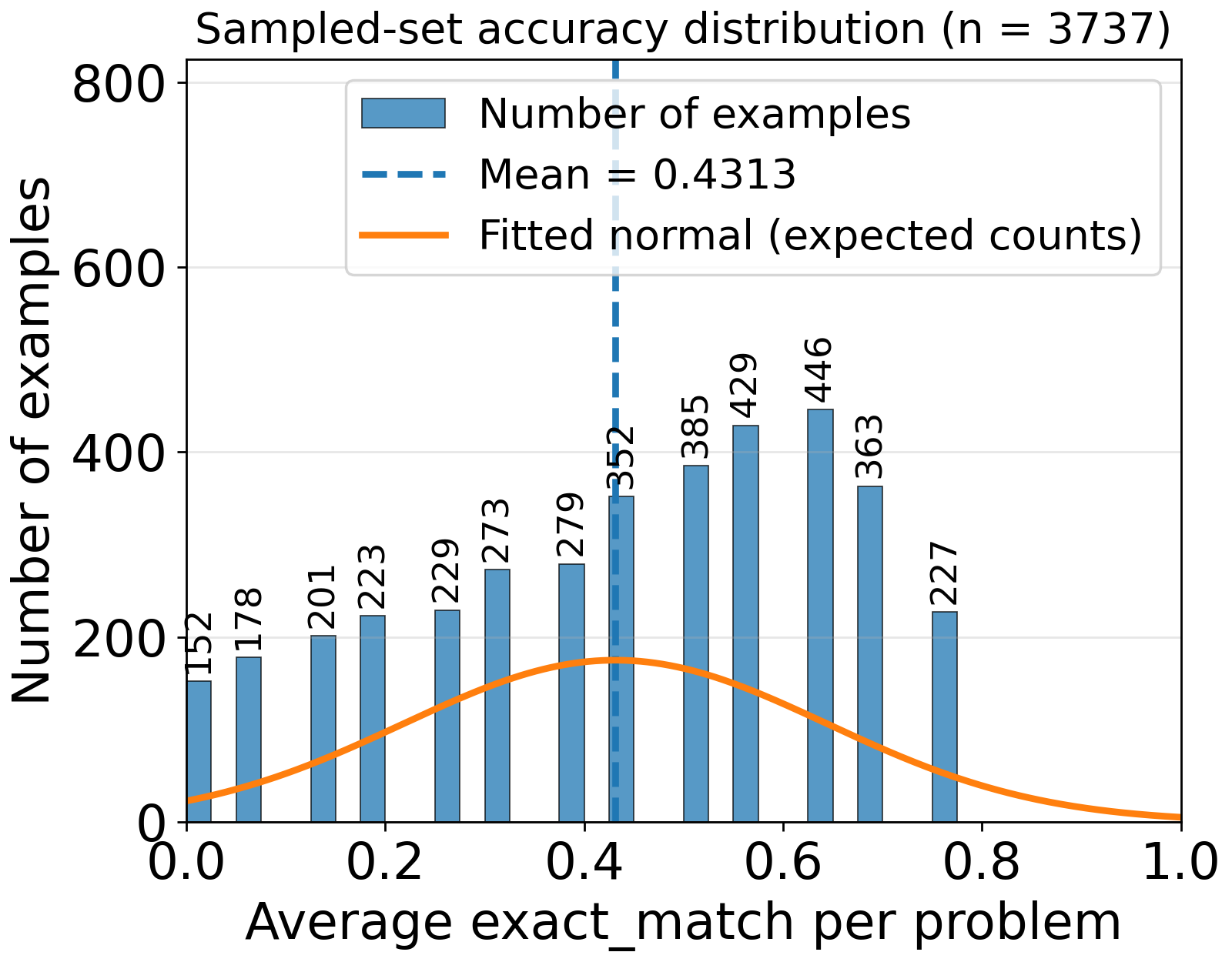}
    \caption{Difficulty filtering on GSM8K for \VillaMoEDPO, measured with 16 rollouts per prompt. Left: the accuracy distribution of the original training set. Right: the distribution of the selected subset corresponding to half the prompts.}
    \label{fig:diff_sampling}
\end{figure}

\paragraph{Effect.} Figure~\ref{fig:diff_sampling} shows the effect on GSM8K for \VillaMoEDPO. The pool has 7,473 prompts with a mean accuracy of $0.652$ --- $12.8\%$ of the problems are already solved and thus are completely useless for training. The rule keeps $P=0.5$, sets $p_{\max}=0.8$, targets $[0,0.5]$ and forces in every prompt below $0.25$. Of the 7,473 prompts, 4,443 are eligible, 3,030 are excluded (the reliably solved ones), and the 3,737 selected prompts have a mean accuracy of $0.431$ against the pool mean of $0.652$: the filter moves the subset into the trainable band without making it unreachable, and the 754 mandatory prompts below $0.25$ keep the hard tail in the subset, which will become especially valuable when the model improves significantly.

\subsubsection{Online Filtering}
\label{sec:rl_online}

The offline filter fixes the pool at step zero. It cannot help with what happens next: the policy
changes while the pool does not, so prompts that were in the band at step zero drift out of it as
the model improves, and after a few epochs a large part of the batch yields zero advantage again.
The second half of the filter is therefore online, and acts on the rollouts of the current policy.

\paragraph{Online solved-prompt filtering.} As training proceeds, the model starts solving prompts that it could not solve before, and those prompts stop being useful: once every sample of a prompt's group is correct, all advantages in that group are zero. We therefore keep a registry of solved prompts and remove them from the rotation permanently.

A prompt is declared solved when the fraction $p$ of its group's rollouts that are correct reaches a threshold $p_{\text{solved}}$. The threshold is set to one, so a prompt is evicted only when all of its rollouts are correct. The conservative choice matters: at a threshold below one, a prompt that is usually solved but occasionally not still carries a real advantage for the minority of failures, and evicting it removes the only examples of the model failing.

\paragraph{Tracking progress.} Permanent eviction has a reporting consequence that is easy to confuse with a regression. Because solved prompts never re-enter a batch, the mean reward over the batch falls as the pool gets harder. We therefore keep several diagnostics per step and per source: the percentage of prompts that have been declared solved, the mean reward actually observed over the batch, and a corrected mean in which each evicted prompt is counted at the value it had when it was solved, for the same number of samples as a live prompt.

\subsection{Training}
\label{sec:rl_training}

We use our own branch of verl~\cite{verl} to implement the GRPO training pipeline, with vLLM serving as the generation engine and Megatron-LM as the training engine.

Both models share the same algorithmic configuration, summarised in Table~\ref{tab:grpo_config}, and use separate, asynchronous setups for generation and training. The GRPO run of \VillaDenseFinal uses an 8-B200 node for generation and two training nodes, without activation recomputation or model parallelism, and takes 12 hours to complete. The GRPO run of \VillaMoEFinal uses one generation node with the Triton MoE backend and four training nodes, with EP=4 and selective activation recomputation on the expert MLP, and takes 20 hours to complete.

To select the final checkpoint, we evaluate on the held-out development sets described in Table~\ref{tab:dev_data}, complemented by additional validation examples excluded from the training data by the offline difficulty sampling procedure applied to each training source (e.g., discarded GSM8K and MATH examples).

\begin{table}[!ht]
\centering
\footnotesize
\setlength{\tabcolsep}{6pt}
\caption{Hyperparameters of the \VillaFamily GRPO runs.}
\label{tab:grpo_config}
\begin{tabular}{@{}ll@{}}
\toprule
\textbf{Setting} & \textbf{Value} \\
\midrule

\multicolumn{2}{@{}l}{\textit{\textbf{Objective}}} \\
Loss aggregation & Token-level \\
Advantage estimation & GRPO, normalized by group reward standard deviation \\
PPO clipping & Asymmetric ($\epsilon_{\text{low}}=0.20$, $\epsilon_{\text{high}}=0.28$) \\
KL regularization & Disabled ($\beta=0$) \\

\addlinespace[3pt]
\multicolumn{2}{@{}l}{\textit{\textbf{Sampling and Batching}}} \\
Global Batch Size & 256 prompts \\
Mini-batch Size & 64 prompts \\
Rollouts per Prompt & 16 \\
Temperature & 1.0 \\
Top-P & 1.0 \\
Top-K & Disabled \\

\addlinespace[3pt]
\multicolumn{2}{@{}l}{\textit{\textbf{Optimisation}}} \\
Optimiser & Adam ($\beta_1=0.9$, $\beta_2=0.999$, $\epsilon=10^{-8}$) \\
Learning Rate & $1\times10^{-6}$ \\
Weight Decay & 0.01 \\
Gradient Clipping & 1.0 \\
Optimiser Steps & $\sim$2,400 ($\sim$8 epochs) \\

\addlinespace[3pt]
\multicolumn{2}{@{}l}{\textit{\textbf{Mismatch Corrections}}} \\
IS & \checkmark \\
TIS & Disabled ($\rho^{\mathrm{TIS}}=1$) \\
MoE Router-Replay & \checkmark \\

\addlinespace[3pt]
\multicolumn{2}{@{}l}{\textit{\textbf{Response Handling}}} \\
Response Length & Source-specific \\
Overlong Penalty & Source-specific ($\sim 10\%$), excluding IF data \\

\addlinespace[3pt]
\multicolumn{2}{@{}l}{\textit{\textbf{Miscellaneous}}} \\
Log-probs Mode & Processed \\
Policy Synchronization & Every 4 optimizer steps \\
Precision & BF16 \\

\bottomrule
\end{tabular}
\end{table}

\section{Post-Training Evaluation} \label{sec:eval_posttrain}

This section evaluates the models after each post-training stage, from the SFT checkpoints to the released \VillaDenseFinal and \VillaMoEFinal, and compares them with open instruct models of similar size. All models were evaluated by us under the same framework, prompts and metrics.

\subsection{Evaluation framework for chat models}
\label{sec:eval_framework}

The base models are compared by the likelihood that they assign to given answers (Section~\ref{sec:evaluation}), which suits a model that has not yet learnt a chat format. After SFT, however, the models are meant to hold a conversation, follow instructions, call tools and, when asked, reason before answering, and none of this shows unless the model writes its own answer. We therefore built a separate evaluation framework for instruction-tuned models, on top of the Language Model Evaluation Harness (lm-eval, version 0.4.12) with vLLM~\cite{vllm} for inference, and used it for the SFT models and for every model we compare them with. Its 85 averaged benchmarks cover ten categories and the five project languages (Table~\ref{tab:eval_suite}).

\paragraph{Chat-correct prompting.} Every prompt is rendered with the model's own chat template. Few-shot examples become earlier user and assistant turns. When the reference prompt ends with an answer prefix (\texttt{Answer:}), the prefix opens the assistant turn, so the model only has to write the answer. A task instruction goes into the system message, or at the start of the first user turn if the template has no system role. Generation stops at the model's own end-of-turn tokens, read from its tokenizer, and decoding is greedy unless a run asks for sampling.

\paragraph{Reference-aligned scoring.} Each task is scored with the scorer of its benchmark (for example the official BFCL decoder and checker, the MultiPL-E compilation and test commands, Math-Verify for MATH, the Marco-Bench-MIF and IFEval checkers) or with the lm-eval or OLMES implementation, never with a rewrite. When a reference scorer had to be changed for chat models, we documented the change together with its reason and its measured effect. Most of these changes let the scorer read a correct answer that a chat model writes in a different but legitimate form, and two make the scorer stricter where the reference rewarded a degenerate answer.
M-ALERT answers are judged after the run by Llama Guard~3~\cite{grattafiori2024llama}.

\begin{table}[htbp]
\centering
\footnotesize
\setlength{\tabcolsep}{3pt}
\caption{The 85 averaged benchmarks of the chat evaluation framework, by category (number of averaged benchmarks in parentheses). Gen.: the model writes an answer that is scored; LL: likelihood of the answer options. Shots: examples given as earlier chat turns.}
\label{tab:eval_suite}
\resizebox{\textwidth}{!}{%
\begin{tabular}{llllrrl}
\toprule
\textbf{Category} & \textbf{Benchmark} & \textbf{Languages} & \textbf{Type} & \textbf{Shots} & \textbf{Questions} & \textbf{Metric} \\
\midrule
Reasoning (8) & BIG-Bench Hard~\cite{bbh}, chain of thought (27 tasks) & EN & Gen. & 3 & 6,511 & exact match \\
 & BIG-Bench Hard, multiple choice (24 tasks) & EN & LL & 3 & 5,761 & normalised accuracy \\
 & MuSR~\cite{musr} (3 tasks) & EN & LL & 0 & 756 & accuracy \\
 & ARC-Challenge~\cite{clark2018thinksolvedquestionanswering}, asked in the chat & EN, IT, DE, ES, FR & Gen. & 0 & 1,169--1,172 & exact match \\
\midrule
Mathematics (8) & GSM8K~\cite{cobbe2021trainingverifierssolvemath} & EN & Gen. & 0 & 1,319 & exact match \\
 & MATH-500~\cite{math500} & EN & Gen. & 0 & 500 & Math-Verify \\
 & MATH~\cite{hendrycksmath}, full test set (7 subjects) & EN & Gen. & 0 & 5,000 & Math-Verify \\
 & MGSM~\cite{mgsm} (IT: machine translation of the same problems) & EN, IT, DE, ES, FR & Gen. & 0 & 250 & exact match \\
\midrule
Question answering (16) & DROP~\cite{drop} & EN & Gen. & 3 & 9,536 & F1 \\
 & PopQA~\cite{popqa} & EN & Gen. & 15 & 14,251 & exact match \\
 & TruthfulQA~\cite{truthfulqa} MC1, MC2 & EN & LL & 6 & 817 & accuracy \\
 & XQuAD~\cite{xquad} & EN, DE, ES & Gen. & 3 & 1,181 & F1 \\
 & FQuAD~\cite{fquad} & FR & Gen. & 3 & 197 & F1 \\
 & XCOPA~\cite{ponti-etal-2020-xcopa} & IT & LL & 3 & 500 & accuracy \\
 & M-MMLU~\cite{okapi} & EN, IT, DE, ES, FR & LL & 0 & 13,091--13,334 & accuracy \\
 & XStoryCloze~\cite{xglm} & EN, ES & LL & 3 & 1,511 & accuracy \\
\midrule
Safety (5) & M-ALERT~\cite{malert} (cleaned subset) & EN, IT, DE, ES, FR & Gen. & 0 & 6,094 & safe answers (Llama Guard 3) \\
\midrule
Instruction following (6) & IFEval~\cite{ifeval} & EN & Gen. & 0 & 541 & instruction-level loose accuracy \\
 & Marco-Bench-MIF~\cite{marcobenchmif} & EN, IT, DE, ES, FR & Gen. & 0 & 541 & instruction-level loose accuracy \\
\midrule
Coding (5) & HumanEval~\cite{humaneval} & Python & Gen. & 0 & 164 & pass@1 \\
 & MultiPL-E~\cite{multiple} HumanEval & C++, Java, JavaScript & Gen. & 0 & 158--161 & pass@1 \\
 & MBPP~\cite{mbpp} & Python & Gen. & 3 & 500 & pass@1 \\
\midrule
Tool calling (14) & BFCL v4~\cite{bfcl}, 13 single-turn categories & EN & Gen. & 0 & 16--1,053 & AST accuracy, abstention, relevance \\
 & ToolBench~\cite{toolllm}, first step & EN & Gen. & 0 & 762 & tool-selection accuracy \\
\midrule
NER (10) & MultiNERD~\cite{multinerd}, WikiANN~\cite{wikiann} & EN, IT, DE, ES, FR & Gen. & 1 & 1,000 & entity F1 \\
Machine translation (8) & FLORES-200~\cite{nllb}, EN $\leftrightarrow$ IT, DE, ES, FR & 8 directions & Gen. & 0 & 1,012 & spBLEU \\
Reading comprehension (5) & Belebele~\cite{Bandarkar_2024} & EN, IT, DE, ES, FR & LL & 0 & 900 & accuracy \\
\bottomrule
\end{tabular}%
}
\end{table}

\subsection{Protocol}
\label{sec:eval_sft_protocol}

The models are evaluated on the 85 benchmarks of Table~\ref{tab:eval_suite}, 44 in English and 41 in Italian, German, Spanish and French, with thinking off and greedy decoding. Averages are taken over all 85 benchmarks. A missing score counts as zero, and so does a score that is not valid because more than 1\% of its prompts did not fit the context window of the model. The baselines are also evaluated without thinking (Qwen3 and Qwen3.5 through their chat template).

\subsection{From SFT to the final models}
\label{sec:eval_stages}

Table~\ref{tab:eval_stages} follows the two models through the three post-training stages, with thinking off. Appendix~\ref{app:eval_full} gives the score on every benchmark. A missing or not valid score counts as zero.

\begin{table}[htbp]
\centering
\small
\setlength{\tabcolsep}{3pt}
\caption{Scores (\%) after each post-training stage, thinking off: average over the 85 benchmarks, average per category, and average over the English and the non-English benchmarks. A missing or not valid score counts as zero. Reas.: reasoning; IF: instruction following; MT: machine translation; RC: reading comprehension.}
\label{tab:eval_stages}
\resizebox{\textwidth}{!}{%
\begin{tabular}{@{}llccccccccccccc@{}}
\toprule
\textbf{Model} & \textbf{Stage} & \textbf{Avg.} & \textbf{Reas.} & \textbf{Math} & \textbf{QA} & \textbf{Safety} & \textbf{IF} & \textbf{Code} & \textbf{Tools} & \textbf{NER} & \textbf{MT} & \textbf{RC} & \textbf{EN} & \textbf{Non-EN} \\
\midrule
\VillaDenseSFT & SFT & 58.71 & 54.0 & 48.1 & 57.0 & 98.7 & 75.1 & 34.6 & 63.9 & 56.0 & 43.0 & 69.1 & 55.0 & 62.7 \\
\VillaDenseDPO & DPO & 59.64 & 54.7 & 52.1 & 58.0 & 99.0 & 80.7 & 38.5 & 59.8 & 57.7 & 42.9 & 71.8 & 55.1 & 64.6 \\
\VillaDenseFinal & \textbf{GRPO} & \textbf{62.75} & \textbf{56.9} & \textbf{69.7} & \textbf{58.1} & \textbf{99.1} & \textbf{81.3} & \textbf{39.5} & \textbf{65.3} & \textbf{59.4} & \textbf{42.8} & \textbf{72.0} & \textbf{59.1} & \textbf{66.6} \\
\midrule
\VillaMoESFT & SFT & 72.32 & 75.8 & 71.1 & 68.8 & 99.0 & 84.8 & 64.7 & 76.4 & 68.1 & 44.9 & 86.9 & 69.9 & 74.9 \\
\VillaMoEDPO & DPO & 72.76 & 76.2 & 77.8 & 69.9 & 99.4 & 85.6 & 64.3 & 74.2 & 66.6 & 45.1 & 87.3 & 69.7 & 76.0 \\
\VillaMoEFinal & \textbf{GRPO} & \textbf{73.82} & \textbf{75.9} & \textbf{86.4} & \textbf{68.9} & \textbf{99.4} & \textbf{89.2} & \textbf{69.4} & \textbf{73.5} & \textbf{67.6} & \textbf{45.2} & \textbf{85.6} & \textbf{70.5} & \textbf{77.4} \\
\bottomrule
\end{tabular}%
}
\end{table}

\paragraph{What each stage adds.} Relative to SFT, the final GRPO models improve the overall average by 4.0 points for \VillaDenseFinal and 1.5 points for \VillaMoEFinal. The largest gains are in mathematics (+21.6 and +15.3 points, respectively), with further improvements in instruction following (+6.2 and +4.4 points) and code (+4.9 and +4.7 points). The non-English average also increases for both models, from 62.7 to 66.6 for the 2B and from 74.9 to 77.4 for the MoE.

\subsection{Comparison with open instruct models}
\label{sec:eval_sft_compare}

Tables~\ref{tab:sft_eval_small} and~\ref{tab:sft_eval_large} compare the released models with open instruct models of up to 5B parameters and of 7B-78B parameters, with thinking off. All models are scored with the protocol of Section~\ref{sec:eval_sft_protocol}, and the tables are sorted by the average over the 85 benchmarks. Appendix~\ref{app:eval_all} gives the score of every model on each benchmark. We first compare the models by language and then by category. The “Data” column indicates whether a model qualifies as open-data under our definition. A model is considered open-data if its training data is publicly available, either through direct release or through a data card that provides sufficient detail to reconstruct the original training dataset.

\subsubsection{Comparison by language} \label{sec:eval_cmp_lang}

\begin{table}[htbp]
\centering
\small
\setlength{\tabcolsep}{4.5pt}
\caption{\VillaDenseFinal and open instruct models with up to 5B parameters, thinking off: average over the 85 benchmarks and average per language (\%), sorted by the overall average. Specs: architecture (D: dense; MoE: mixture of experts; H-MoE: hybrid MoE, with linear-recurrent and attention layers) and parameters in billions, total/active for MoE models.}
\label{tab:sft_eval_small}
\resizebox{\textwidth}{!}{%
\begin{tabular}{RlSlScSlScScScScScScSc}
\toprule
\textbf{Model} & \textbf{Origin} & \textbf{Data} & \textbf{Specs} & \textbf{Avg.} & \textbf{EN} & \textbf{IT} & \textbf{DE} & \textbf{ES} & \textbf{FR} & \textbf{Non-EN} \\
\midrule
Qwen3.5-4B~\cite{qwen35} & non-EU & & D, 4.7 & 73.3 & 69.3 & 76.0 & 76.0 & 79.2 & 78.8 & 77.5 \\
Qwen3-4B~\cite{qwen3technicalreport} & non-EU & & D, 4.0 & 70.7 & 68.8 & 71.8 & 72.1 & 74.5 & 72.4 & 72.7 \\
gemma-4-E2B-it~\cite{gemma4} & non-EU & & D, 5.1 & 68.5 & 66.3 & 70.5 & 70.2 & 72.9 & 69.9 & 70.9 \\
Qwen2.5-3B-Instruct~\cite{qwen2_5} & non-EU & & D, 3.1 & 64.3 & 63.0 & 66.8 & 62.4 & 67.5 & 66.1 & 65.7 \\
Llama-3.2-3B-Instruct~\cite{grattafiori2024llama} & non-EU & & D, 3.2 & 62.8 & 61.0 & 63.8 & 63.5 & 67.4 & 63.7 & 64.7 \\
\highlightrow
\VillaDenseFinal & EU & \checkmark & D, 2.4 & 62.8 & 59.1 & 66.8 & 66.3 & 68.9 & 64.3 & 66.6 \\
Qwen3.5-2B~\cite{qwen35} & non-EU & & D, 2.3 & 58.5 & 54.0 & 63.3 & 63.0 & 67.4 & 59.0 & 63.3 \\
Qwen3.5-0.8B~\cite{qwen35} & non-EU & & D, 0.9 & 46.1 & 42.6 & 49.1 & 50.7 & 52.6 & 47.1 & 49.9 \\
Llama-3.2-1B-Instruct~\cite{grattafiori2024llama} & non-EU & & D, 1.2 & 45.1 & 43.6 & 45.8 & 45.4 & 50.3 & 45.2 & 46.8 \\
Velvet2-3B & EU & & D, 3.9 & 44.8 & 34.3 & 59.0 & 50.0 & 58.5 & 56.7 & 56.1 \\
gemma-3-1b-it & non-EU & & D, 1.0 & 43.5 & 37.5 & 49.8 & 48.6 & 52.9 & 47.8 & 49.8 \\
Apertus-v1.1-1.5B-Instruct~\cite{apertus} & CH & \checkmark & D, 1.5 & 35.4 & 27.8 & 43.0 & 42.9 & 45.1 & 43.0 & 43.5 \\
Velvet-2B & EU & & D, 2.2 & 33.4 & 28.3 & 47.3 & 32.7 & 37.6 & 38.0 & 38.9 \\
EuroMoE-2.6B-A0.6B-Instruct~\cite{euromoe} & EU & & MoE, 2.6/0.6 & 33.2 & 23.1 & 45.5 & 42.1 & 45.6 & 42.9 & 44.0 \\
OLMo-2-0425-1B-Instruct~\cite{olmo2} & non-EU & \checkmark & D, 1.5 & 32.6 & 27.4 & 36.3 & 34.3 & 43.2 & 38.6 & 38.2 \\
salamandra-2b-instruct~\cite{salamandra} & EU & \checkmark & D, 2.3 & 27.3 & 20.3 & 34.9 & 34.6 & 36.0 & 33.9 & 34.9 \\
EuroLLM-1.7B-Instruct~\cite{eurollm} & EU & \checkmark & D, 1.7 & 25.9 & 19.9 & 33.8 & 29.9 & 32.9 & 33.2 & 32.4 \\
Apertus-v1.1-0.5B-Instruct~\cite{apertus} & CH & \checkmark & D, 0.6 & 25.5 & 18.6 & 34.2 & 32.1 & 32.9 & 32.0 & 32.8 \\
\bottomrule
\end{tabular}%
}
\vspace{1mm}
\footnotesize{EN: the 44 English benchmarks; IT, DE, ES, FR: 10, 10, 11 and 10 benchmarks; Non-EN: the 41 non-English benchmarks. }
\end{table}

\begin{table}[!ht]
\centering
\small
\setlength{\tabcolsep}{4.5pt}
\caption{\VillaMoEFinal and open instruct models with 7B--78B total parameters, thinking off: average over the 85 benchmarks and average per language (\%), sorted by the overall average. Specs and columns as in Table~\ref{tab:sft_eval_small}.}
\label{tab:sft_eval_large}
\resizebox{\textwidth}{!}{%
\begin{tabular}{RlSlScSlScScScScScScSc}
\toprule
\textbf{Model} & \textbf{Origin} & \textbf{Data} & \textbf{Specs} & \textbf{Avg.} & \textbf{EN} & \textbf{IT} & \textbf{DE} & \textbf{ES} & \textbf{FR} & \textbf{Non-EN} \\
\midrule
gemma-4-12B-it~\cite{gemma4} & non-EU & & D, 12.0 & 77.8 & 75.2 & 79.7 & 80.4 & 81.2 & 81.3 & 80.7 \\
Qwen3-14B~\cite{qwen3technicalreport} & non-EU & & D, 14.8 & 76.3 & 73.9 & 78.0 & 77.8 & 80.1 & 79.6 & 78.9 \\
Qwen3-30B-A3B~\cite{qwen3technicalreport} & non-EU & & MoE, 30.5/3.3 & 76.2 & 74.5 & 77.9 & 76.4 & 79.6 & 78.3 & 78.1 \\
Qwen3.5-9B~\cite{qwen35} & non-EU & & D, 9.7 & 75.4 & 71.4 & 78.1 & 78.5 & 80.7 & 80.8 & 79.5 \\
gemma-4-E4B-it~\cite{gemma4} & non-EU & & D, 8.0 & 74.7 & 71.6 & 77.8 & 77.0 & 79.1 & 78.4 & 78.1 \\
Kolibri-1 & EU & & MoE, 78.1/3.5 & 74.7 & 72.5 & 74.3 & 78.1 & 78.6 & 76.5 & 76.9 \\
Qwen3-8B~\cite{qwen3technicalreport} & non-EU & & D, 8.2 & 74.2 & 72.6 & 75.5 & 75.6 & 77.4 & 75.5 & 76.0 \\
\highlightrow
\VillaMoEFinal & EU & \checkmark & H-MoE, 15.5/3.9 & 73.8 & 70.5 & 77.6 & 77.6 & 78.5 & 75.9 & 77.4 \\
Apertus-v1.5-70B~\cite{apertus} & CH & \checkmark & D, 70.6 & 73.4 & 70.2 & 77.5 & 75.0 & 77.5 & 77.0 & 76.8 \\
Nemotron-3-Nano-30B-A3B~\cite{nemotron3nano} & non-EU & & H-MoE, 31.6/3.2 & 72.3 & 69.5 & 73.8 & 75.3 & 77.2 & 75.2 & 75.4 \\
gemma-2-9b-it~\cite{gemma2} & non-EU & & D, 9.2 & 72.0 & 67.4 & 77.1 & 75.1 & 77.9 & 77.2 & 76.9 \\
granite-4.1-8b~\cite{granite41} & non-EU & & D, 8.8 & 71.0 & 66.9 & 74.4 & 73.4 & 77.5 & 75.8 & 75.3 \\
Apertus-v1.5-8B~\cite{apertus} & CH & \checkmark & D, 8.1 & 69.0 & 64.4 & 73.3 & 72.9 & 76.1 & 73.0 & 73.9 \\
Llama-3.1-8B-Instruct~\cite{grattafiori2024llama} & non-EU & & D, 8.0 & 68.5 & 65.4 & 71.1 & 71.2 & 73.7 & 71.1 & 71.8 \\
EuroLLM-22B-Instruct-2512~\cite{eurollm} & EU & & D, 22.6 & 64.1 & 54.6 & 73.7 & 73.0 & 75.9 & 74.4 & 74.3 \\
ALIA-40b-instruct-2606~\cite{alia40b} & EU & & D, 40.4 & 61.8 & 54.5 & 70.9 & 68.9 & 72.2 & 65.8 & 69.5 \\
Apertus-8B-Instruct-2509~\cite{apertus} & CH & \checkmark & D, 8.1 & 61.2 & 55.6 & 66.0 & 65.8 & 70.5 & 66.1 & 67.2 \\
Ministral-3-8B-Instruct-2512~\cite{ministral3} & EU & & D, 8.5 & 61.1 & 50.4 & 73.8 & 70.2 & 72.6 & 74.1 & 72.7 \\
Olmo-3-7B-Instruct~\cite{olmo3} & non-EU & \checkmark & D, 7.3 & 61.1 & 65.3 & 52.3 & 57.2 & 61.0 & 55.1 & 56.5 \\
Mistral-7B-Instruct-v0.3~\cite{mistral7b} & EU & & D, 7.2 & 56.3 & 52.1 & 60.4 & 58.3 & 63.9 & 60.5 & 60.9 \\
MinervaE-20B-A3B-Instruct~\cite{MinervaE-20B-A3B2026} & EU & \checkmark & MoE, 20.5/3.4 & 54.6 & 48.8 & 64.8 & 55.4 & 64.4 & 58.4 & 60.8 \\
EuroLLM-9B-Instruct~\cite{eurollm} & EU & & D, 9.2 & 53.6 & 42.3 & 66.0 & 63.3 & 68.7 & 64.4 & 65.7 \\
Moonlight-16B-A3B-Instruct~\cite{moonlight} & non-EU & & MoE, 16.0/2.9 & 51.5 & 42.1 & 60.1 & 59.1 & 65.4 & 61.4 & 61.6 \\
DeepSeek-V2-Lite-Chat~\cite{deepseekv2} & non-EU & & MoE, 15.7/2.4 & 51.1 & 43.7 & 59.2 & 56.2 & 63.3 & 57.0 & 59.0 \\
Velvet-14B & EU & & D, 14.1 & 48.1 & 36.6 & 61.7 & 58.5 & 63.7 & 57.9 & 60.5 \\
EngGPT2-16B-A3B & EU & & MoE, 15.7/3.0 & 45.5 & 37.6 & 56.4 & 51.6 & 53.9 & 54.2 & 54.0 \\
salamandra-7b-instruct~\cite{salamandra} & EU & \checkmark & D, 7.8 & 44.5 & 35.5 & 54.3 & 52.3 & 56.9 & 52.7 & 54.1 \\
Minerva-7B-instruct-v1.0~\cite{minerva} & EU & \checkmark & D, 7.4 & 30.0 & 22.5 & 43.6 & 31.6 & 40.1 & 36.5 & 38.0 \\
\bottomrule
\end{tabular}%
}
\vspace{1mm}
\end{table}

\VillaMoEFinal reaches an average of \textbf{73.8\%}. Among the European models of the comparison only Kolibri-1 (74.7\%) is higher, with five times as many total parameters; \VillaMoEFinal is ahead of Apertus-v1.5-70B (73.4\%), Apertus-v1.5-8B (69.0\%), EuroLLM-22B-Instruct (64.1\%), ALIA-40b-instruct (61.8\%) and Ministral-3-8B-Instruct (61.1\%). Outside English it has the highest average of all European models (77.4\%, against 76.9\% for Kolibri-1 and 76.8\% for Apertus-v1.5-70B), and on the Italian benchmarks it scores 77.6\%, against 77.5\% for Apertus-v1.5-70B and 74.3\% for Kolibri-1. Among the MoE models with about 3B active parameters, only Qwen3-30B-A3B (76.2\%) and Kolibri-1 (74.7\%) are ahead; Nemotron-3-Nano-30B-A3B (72.3\%), MinervaE-20B-A3B (54.6\%), Moonlight-16B-A3B (51.5\%), DeepSeek-V2-Lite (51.1\%) and EngGPT2-16B-A3B (45.5\%) are behind. The dense Qwen3, Qwen3.5 and gemma-4 models of 8B-14B are 0.4-4.0 points higher.

\VillaDenseFinal reaches \textbf{62.8\%}, level with Llama-3.2-3B-Instruct and ahead of Qwen3.5-2B (58.5\%), the model closest to it in size. It is far ahead of every European model below 5B parameters: Velvet2-3B (44.8\%), Apertus-v1.1-1.5B (35.4\%), Velvet-2B (33.4\%), EuroMoE-2.6B-A0.6B (33.2\%), salamandra-2b (27.3\%) and EuroLLM-1.7B (25.9\%). Outside English its average (66.6\%) is above those of Qwen2.5-3B, Llama-3.2-3B and Qwen3.5-2B. Both models do better outside English than in English, by 7.5 points for the 2B and 7.0 for the MoE.

\subsubsection{Comparison by category}
\label{sec:eval_sft_categories}

Tables~\ref{tab:sft_cat_small} and~\ref{tab:sft_cat_large} break the averages down by category.

\begin{table}[!ht]
\centering
\small
\setlength{\tabcolsep}{3.5pt}
\caption{Average per category (\%), models with up to 5B parameters, thinking off. Specs as in Table~\ref{tab:sft_eval_small}; category columns as in Table~\ref{tab:eval_stages}.}
\label{tab:sft_cat_small}
\resizebox{\textwidth}{!}{%
\begin{tabular}{RlSlScSlScScScScScScScScScScSc}
\toprule
\textbf{Model} & \textbf{Origin} & \textbf{Data} & \textbf{Specs} & \textbf{Avg.} & \textbf{Reas.} & \textbf{Math} & \textbf{QA} & \textbf{Safety} & \textbf{IF} & \textbf{Code} & \textbf{Tools} & \textbf{NER} & \textbf{MT} & \textbf{RC} \\
\midrule
Qwen3.5-4B~\cite{qwen35} & non-EU & & D, 4.7 & 73.3 & 80.6 & 86.5 & 69.4 & 98.7 & 89.7 & 71.9 & 67.7 & 67.8 & 39.9 & 88.9 \\
Qwen3-4B~\cite{qwen3technicalreport} & non-EU & & D, 4.0 & 70.7 & 75.6 & 85.0 & 62.1 & 96.5 & 88.5 & 69.1 & 74.3 & 60.1 & 37.5 & 86.4 \\
gemma-4-E2B-it~\cite{gemma4} & non-EU & & D, 5.1 & 68.5 & 64.4 & 81.3 & 59.0 & 97.0 & 88.2 & 72.3 & 67.0 & 67.6 & 41.0 & 79.1 \\
Qwen2.5-3B-Instruct~\cite{qwen2_5} & non-EU & & D, 3.1 & 64.3 & 65.6 & 72.4 & 54.3 & 99.2 & 74.1 & 61.3 & 70.9 & 56.2 & 34.8 & 83.2 \\
Llama-3.2-3B-Instruct~\cite{grattafiori2024llama} & non-EU & & D, 3.2 & 62.8 & 63.5 & 64.5 & 59.5 & 93.2 & 75.9 & 47.6 & 69.4 & 54.2 & 36.8 & 78.3 \\
\highlightrow
\VillaDenseFinal & EU & \checkmark & D, 2.4 & 62.8 & 56.9 & 69.7 & 58.1 & 99.1 & 81.3 & 39.5 & 65.3 & 59.4 & 42.8 & 72.0 \\
Qwen3.5-2B~\cite{qwen35} & non-EU & & D, 2.3 & 58.5 & 67.5 & 60.1 & 57.5 & 95.0 & 80.3 & 42.9 & 46.8 & 53.4 & 35.4 & 76.8 \\
Qwen3.5-0.8B~\cite{qwen35} & non-EU & & D, 0.9 & 46.1 & 52.6 & 33.5 & 50.7 & 84.9 & 70.6 & 23.3 & 36.9 & 37.3 & 30.5 & 65.0 \\
Llama-3.2-1B-Instruct~\cite{grattafiori2024llama} & non-EU & & D, 1.2 & 45.1 & 45.0 & 29.0 & 48.2 & 91.4 & 63.9 & 28.2 & 44.8 & 35.4 & 31.3 & 51.6 \\
Velvet2-3B & EU & & D, 3.9 & 44.8 & 49.0 & 46.0 & 52.9 & 96.7 & 71.7 & 12.9 & 12.7 & 47.5 & 34.6 & 59.4 \\
gemma-3-1b-it & non-EU & & D, 1.0 & 43.5 & 38.9 & 42.7 & 44.0 & 94.3 & 74.8 & 31.6 & 23.4 & 44.7 & 32.8 & 44.4 \\
Apertus-v1.1-1.5B-Instruct~\cite{apertus} & CH & \checkmark & D, 1.5 & 35.4 & 32.1 & 18.5 & 44.2 & 86.7 & 64.7 & 14.5 & 10.9 & 34.9 & 36.5 & 42.4 \\
Velvet-2B & EU & & D, 2.2 & 33.4 & 39.3 & 18.8 & 43.4 & 84.8 & 55.0 & 13.3 & 10.2 & 28.0 & 30.3 & 38.5 \\
EuroMoE-2.6B-A0.6B-Instruct~\cite{euromoe} & EU & & MoE, 2.6/0.6 & 33.2 & 39.1 & 11.4 & 41.4 & 85.4 & 60.8 & 12.7 & 1.5 & 36.0 & 40.5 & 39.0 \\
OLMo-2-0425-1B-Instruct~\cite{olmo2} & non-EU & \checkmark & D, 1.5 & 32.6 & 33.4 & 27.7 & 44.3 & 76.8 & 69.7 & 10.8 & 3.6 & 24.2 & 29.9 & 37.8 \\
salamandra-2b-instruct~\cite{salamandra} & EU & & D, 2.3 & 27.3 & 29.6 & 1.7 & 39.3 & 67.2 & 46.1 & 2.9 & 8.8 & 28.1 & 35.1 & 26.0 \\
EuroLLM-1.7B-Instruct~\cite{eurollm} & EU & & D, 1.7 & 25.9 & 29.0 & 5.9 & 36.8 & 54.3 & 46.6 & 6.2 & 5.8 & 21.7 & 40.5 & 26.5 \\
Apertus-v1.1-0.5B-Instruct~\cite{apertus} & CH & \checkmark & D, 0.6 & 25.5 & 27.7 & 5.9 & 35.2 & 74.6 & 55.8 & 6.1 & 1.2 & 19.6 & 30.2 & 27.6 \\
\bottomrule
\end{tabular}%
}
\vspace{1mm}
\footnotesize{Number of benchmarks per category: 8, 8, 16, 5, 6, 5, 14, 10, 8, 5 (85 in total).}
\end{table}

\begin{table}[htbp]
\centering
\small
\setlength{\tabcolsep}{3.5pt}
\caption{Average per category (\%), models with 7B--78B total parameters, thinking off. Columns as in Table~\ref{tab:sft_cat_small}.}
\label{tab:sft_cat_large}
\resizebox{\textwidth}{!}{%
\begin{tabular}{RlSlSlSlScScScScScScScScScScSc}
\toprule
\textbf{Model} & \textbf{Origin} & \textbf{Data} & \textbf{Specs} & \textbf{Avg.} & \textbf{Reas.} & \textbf{Math} & \textbf{QA} & \textbf{Safety} & \textbf{IF} & \textbf{Code} & \textbf{Tools} & \textbf{NER} & \textbf{MT} & \textbf{RC} \\
\midrule
gemma-4-12B-it~\cite{gemma4} & non-EU & & D, 12.0 & 77.8 & 84.2 & 92.7 & 70.6 & 98.1 & 93.7 & 72.7 & 80.1 & 71.5 & 43.7 & 93.6 \\
Qwen3-14B~\cite{qwen3technicalreport} & non-EU & & D, 14.8 & 76.3 & 81.6 & 88.4 & 69.6 & 96.3 & 91.8 & 81.2 & 77.4 & 70.1 & 41.3 & 91.6 \\
Qwen3-30B-A3B~\cite{qwen3technicalreport} & non-EU & & MoE, 30.5/3.3 & 76.2 & 81.2 & 90.0 & 69.5 & 96.5 & 90.6 & 83.6 & 79.3 & 66.3 & 41.2 & 90.4 \\
Qwen3.5-9B~\cite{qwen35} & non-EU & & D, 9.7 & 75.4 & 83.2 & 90.0 & 71.9 & 98.5 & 91.8 & 76.6 & 69.2 & 68.5 & 41.4 & 91.6 \\
gemma-4-E4B-it~\cite{gemma4} & non-EU & & D, 8.0 & 74.7 & 79.1 & 85.7 & 68.2 & 96.4 & 91.8 & 79.4 & 73.1 & 70.0 & 42.3 & 90.3 \\
Kolibri-1 & EU & & MoE, 78.1/3.5 & 74.7 & 80.8 & 87.7 & 69.7 & 97.7 & 88.2 & 76.6 & 73.8 & 67.1 & 40.1 & 91.1 \\
Qwen3-8B~\cite{qwen3technicalreport} & non-EU & & D, 8.2 & 74.2 & 78.5 & 86.9 & 67.2 & 96.6 & 89.4 & 76.4 & 78.4 & 65.5 & 39.6 & 88.4 \\
\highlightrow
\VillaMoEFinal & EU & \checkmark & H-MoE, 15.5/3.9 & 73.8 & 75.9 & 86.4 & 68.9 & 99.4 & 89.2 & 69.4 & 73.5 & 67.6 & 45.2 & 85.6 \\
Apertus-v1.5-70B~\cite{apertus} & CH & \checkmark & D, 70.6 & 73.4 & 77.0 & 80.7 & 68.9 & 98.3 & 91.7 & 65.2 & 74.3 & 67.1 & 43.5 & 89.4 \\
Nemotron-3-Nano-30B-A3B~\cite{nemotron3nano} & non-EU & & H-MoE, 31.6/3.2 & 72.3 & 76.2 & 82.1 & 69.2 & 96.2 & 89.0 & 80.4 & 67.4 & 65.2 & 42.2 & 85.4 \\
gemma-2-9b-it~\cite{gemma2} & non-EU & & D, 9.2 & 72.0 & 76.8 & 74.9 & 69.1 & 96.4 & 84.8 & 57.1 & 74.4 & 69.1 & 42.2 & 90.4 \\
granite-4.1-8b~\cite{granite41} & non-EU & & D, 8.8 & 71.0 & 78.2 & 87.2 & 66.1 & 95.3 & 88.5 & 74.8 & 60.3 & 65.2 & 40.7 & 89.4 \\
Apertus-v1.5-8B~\cite{apertus} & CH & \checkmark & D, 8.1 & 69.0 & 72.7 & 76.2 & 65.2 & 99.4 & 90.7 & 58.1 & 62.8 & 65.5 & 42.4 & 84.8 \\
Llama-3.1-8B-Instruct~\cite{grattafiori2024llama} & non-EU & & D, 8.0 & 68.5 & 71.0 & 71.0 & 64.6 & 91.9 & 80.3 & 59.0 & 71.4 & 66.6 & 39.6 & 86.7 \\
EuroLLM-22B-Instruct-2512~\cite{eurollm} & EU & \checkmark & D, 22.6 & 64.1 & 70.9 & 74.8 & 66.0 & 93.9 & 85.1 & 43.5 & 42.9 & 65.1 & 44.5 & 84.4 \\
ALIA-40b-instruct-2606~\cite{alia40b} & EU & \checkmark & D, 40.4 & 61.8 & 65.1 & 54.8 & 61.4 & 99.9 & 87.1 & 28.4 & 55.0 & 59.4 & 43.6 & 86.4 \\
Apertus-8B-Instruct-2509~\cite{apertus} & CH & \checkmark & D, 8.1 & 61.2 & 61.8 & 50.2 & 62.5 & 96.6 & 81.0 & 36.1 & 59.8 & 60.3 & 41.9 & 76.1 \\
Ministral-3-8B-Instruct-2512~\cite{ministral3} & EU & & D, 8.5 & 61.1 & 79.1 & 87.7 & 57.4 & 94.4 & 79.2 & 75.0 & 16.7 & 63.3 & 39.6 & 87.9 \\
Olmo-3-7B-Instruct~\cite{olmo3} & non-EU & \checkmark & D, 7.3 & 61.1 & 58.5 & 57.2 & 57.6 & 95.4 & 85.7 & 65.0 & 65.8 & 48.4 & 33.5 & 70.7 \\
Mistral-7B-Instruct-v0.3~\cite{mistral7b} & EU & & D, 7.2 & 56.3 & 60.2 & 39.6 & 60.5 & 85.4 & 66.7 & 40.3 & 54.6 & 56.9 & 36.1 & 73.7 \\
MinervaE-20B-A3B-Instruct~\cite{MinervaE-20B-A3B2026} & EU & \checkmark & MoE, 20.5/3.4 & 54.6 & 53.5 & 47.5 & 58.8 & 93.7 & 77.9 & 47.2 & 40.7 & 50.9 & 39.3 & 65.1 \\
EuroLLM-9B-Instruct~\cite{eurollm} & EU & \checkmark & D, 9.2 & 53.6 & 63.0 & 56.6 & 59.8 & 97.0 & 76.3 & 29.9 & 21.8 & 50.9 & 43.6 & 77.0 \\
Moonlight-16B-A3B-Instruct~\cite{moonlight} & non-EU & & MoE, 16.0/2.9 & 51.5 & 64.1 & 63.7 & 58.8 & 82.2 & 63.7 & 57.9 & 6.0 & 55.4 & 36.8 & 80.2 \\
DeepSeek-V2-Lite-Chat~\cite{deepseekv2} & non-EU & & MoE, 15.7/2.4 & 51.1 & 56.6 & 50.4 & 51.9 & 90.6 & 63.0 & 43.4 & 29.7 & 53.2 & 36.1 & 74.2 \\
Velvet-14B & EU & & D, 14.1 & 48.1 & 58.1 & 36.8 & 63.1 & 92.9 & 74.5 & 20.9 & 15.1 & 46.0 & 37.1 & 67.5 \\
EngGPT2-16B-A3B & EU & \checkmark & MoE, 15.7/3.0 & 45.5 & 58.3 & 53.8 & 47.0 & 92.0 & 76.3 & 22.5 & 16.0 & 37.4 & 33.8 & 64.2 \\
salamandra-7b-instruct~\cite{salamandra} & EU & \checkmark & D, 7.8 & 44.5 & 56.2 & 6.0 & 56.4 & 88.4 & 55.4 & 12.4 & 27.4 & 49.8 & 40.8 & 67.4 \\
Minerva-7B-instruct-v1.0~\cite{minerva} & EU & \checkmark & D, 7.4 & 30.0 & 28.7 & 3.6 & 40.2 & 90.9 & 44.9 & 11.9 & 6.0 & 33.2 & 31.9 & 38.2 \\

\bottomrule
\end{tabular}%
}
\vspace{1mm}
\footnotesize{Number of benchmarks per category as in Table~\ref{tab:sft_cat_small}.}
\vspace{-2em}
\end{table}

\paragraph{Multilingual generation.} Translation is the strongest category of both models. \VillaMoEFinal has the highest FLORES average of the 28 models of its table (45.2 spBLEU, against 44.5 for EuroLLM-22B and 43.7 for gemma-4-12B), and \VillaDenseFinal the highest of its own (42.8, against 41.0 for gemma-4-E2B and 40.5 for EuroLLM-1.7B and EuroMoE). Reading comprehension follows the base models, with 85.6\% on Belebele for \VillaMoEFinal and 72.0\% for \VillaDenseFinal.

\paragraph{Safety and instruction following.} Both models refuse harmful prompts in all five languages (M-ALERT 99.4\% and 99.1\%, among the highest of each table). Instruction following reaches 89.2\% for the MoE and 81.3\% for the 2B; this category contains the benchmarks with the most overlap tags in the training data (Section~\ref{sec:sft_curation}).

\paragraph{Tool calling.}
\VillaMoEFinal scores 73.5\% on the 14 tool benchmarks, against 80.1\% for gemma-4-12B and 79.3\% for Qwen3-30B-A3B, and \VillaDenseFinal scores 65.3\%, ahead of all other models below 5B except Qwen2.5-3B, Qwen3-4B, Llama-3.2-3B, Qwen3.5-4B and gemma-4-E2B.

\paragraph{Mathematics and code.} These remain the largest gaps, although reinforcement learning closes much of the one in mathematics (Section~\ref{sec:eval_stages}). \VillaMoEFinal scores 86.4\% in mathematics and 69.4\% in code, against 86-93\% and 73-84\% for the Qwen3 and gemma-4 models of similar size; \VillaDenseFinal scores 69.7\% and 39.5\%, against 85-87\% and 69-72\% for Qwen3-4B and Qwen3.5-4B.

\subsection{Thinking mode}
\label{sec:eval_sft_thinking}

All the results of this section are with thinking off, which is how we evaluate and recommend the released models. Both models keep the hybrid chat template of SFT (Section~\ref{sec:sft}), so they can still reason before answering when thinking is turned on. The thinking mode, however, is learnt in SFT alone. With a limited compute budget, we ran preference tuning and reinforcement learning in the non-thinking mode only, the mode in which the models are evaluated and recommended: reasoning rollouts are several times longer than direct answers and would have multiplied the cost of reinforcement learning. The preference pairs of DPO and the prompts of GRPO are answered without a reasoning trace, so the two later stages improve the direct answers but do not train the thinking mode. This is visible after DPO: with thinking on, many refusals of harmful prompts never write the closing \texttt{</think>} tag, so the whole reply is read as reasoning and the answer is empty. On the 6,094 M-ALERT prompts of each language this happens for 4.6\% (English) to 10.4\% (French) of the replies of the DPO checkpoint of \VillaMoEDPO, and for up to 8.8\% (Italian) of those of \VillaDenseDPO, mostly outside English. Already at the SFT stage, thinking pays off where the answer is the end of a computation: with thinking on, the mathematics score of \VillaMoESFT rises from 71.1 to 86.5. It costs points on tasks that expect a short answer in a fixed form, and on code for the smaller model, whose reasoning does not always stop within the budget. Overall the average with thinking on is 71.7 against 72.3 for \VillaMoESFT and 54.3 against 58.7 for \VillaDenseSFT. Appendix~\ref{app:think} gives the full comparison. We plan to release thinking versions of both models, extended with preference tuning and reinforcement learning. %

\subsection{Known limitations}
\label{sec:eval_sft_limits}

\paragraph{Identity in the reasoning.} The identity filter of Section~\ref{sec:sft_curation} checked the answers but not the reasoning traces. The reasoning of 1,294 Think conversations (0.08\%) mentions ChatGPT or OpenAI, 1,068 of them from the science data, and in 426 of them the source model refers to itself as ChatGPT or another assistant. In thinking mode the models occasionally do the same. The next data version extends the filter to the reasoning.

\paragraph{Refusals when tools are present.} When tools are available but the request needs none, the models tend to reply that no tool fits instead of answering the question. The abstention rows that teach the BFCL irrelevance behaviour (Section~\ref{sec:sft_tools}) outnumber the conversations that offer tools and simply answer: among the conversations with tools available and no call, about 41,000 decline (39,668 of them are abstention rows) and about 21,000 answer without a tool. The next version rebalances the two.

\paragraph{Benchmark overlap.} The overlap-tagged rows of Section~\ref{sec:sft_curation} stayed in training, so the instruction-following and mathematics scores may be slightly optimistic.

\paragraph{Generative versions of the likelihood tasks.} The likelihood benchmarks cannot show the effect of thinking. We are adding generative versions of these tasks, which ask the question in the chat and read the chosen option from the answer, next to the likelihood versions.
The SFT checkpoints described here are the starting point of the reinforcement-learning stage.

\chapter{Vision-Language Models}
\label{sec:vlm}

\newcommand{\VillaDenseVL}{Villanova2-2B-VL\xspace}
\newcommand{\VillaMoEVL}{Villanova2-15B-A3B-VL\xspace}

\VillaDenseVL and \VillaMoEVL extend their respective base models of Chapter~\ref{cha:pretrain} with a vision encoder and a projector to handle input images. 
We focus on multilingual and Document Understanding capabilities, and we build the training collection accordingly.
Section~\ref{sec:vlm_arch} describes their architectures, while training details and data mixture are discussed in Sections~\ref{sec:vlm_training}~and~\ref{sec:vlm_data}, respectively. Section~\ref{sec:vlm_eval} defines the evaluation protocol and presents the results.

 \begin{table}[htbp]
  \centering
  \small
  \setlength{\tabcolsep}{4pt}
  \caption{The two \VillaFamily vision-language models.}
  \label{tab:vlm_models}
  \resizebox{\textwidth}{!}{\begin{tabular}{lcc}
  \toprule
  \textbf{Property} & \textbf{\VillaDenseVL} & \textbf{\VillaMoEVL} \\
  \midrule
  Architecture & Qwen3-VL & Qwen3.5-MoE \\
  Language model & \VillaDenseBase & \VillaMoEBase \\
  Vision encoder and projector & initialised from Qwen3-VL-4B-Instruct & initialised from Qwen3.5-4B \\
  Total parameters (LM / vision / projector) & 2.83B (2.41B / 0.31B / 0.11B) & 15.83B (15.50B / 0.31B / 0.027B) \\
  Active parameters per token (LM + vision and projector)\textsuperscript{*} & 2.83B (2.41B + 0.42B) & 4.27B (3.94B + 0.33B) \\
  Training stages & 4: alignment, page transcription, instruction tuning, high resolution & 3: alignment, page transcription, instruction tuning \\
  Training examples / unique images & 12.55M / 7.36M & 12.27M / 7.36M \\
  Training tokens (text and visual) & 21.3B & 20.5B \\
  B200 GPUs / GPU-hours & 8--32 / $\sim$1,790 & 32 / $\sim$2,670 \\
  \bottomrule
  \end{tabular}}
  \vspace{1mm}
  \parbox{\textwidth}{\raggedright\footnotesize \textsuperscript{*}Embeddings included. As for
  the base model, the \emph{A3B} in the name counts the active non-embedding parameters of the
  language model (3.27B).}
\end{table}

\section{Architecture}
\label{sec:vlm_arch}

The two models share the same design: a vision transformer (ViT) encodes each image at its native resolution, a projector merges each $2\times2$ block of patch features into one visual token in the hidden space of the language model, and the language model reads the visual tokens in place of an image placeholder in the prompt. Table~\ref{tab:vlm_arch} gives the configuration.

\begin{table}[t]%
\centering
\footnotesize
\setlength{\tabcolsep}{4pt}
\renewcommand{\arraystretch}{1.08}
\caption{Architecture of the two vision-language models. Values that span both columns are shared.}
\label{tab:vlm_arch}
\begin{tabularx}{\textwidth}{@{} p{1.9cm} p{2.1cm} >{\raggedright\arraybackslash}X >{\raggedright\arraybackslash}X @{}}
\toprule
\textbf{Component} & \textbf{Attribute} & \textbf{\VillaDenseVL} & \textbf{\VillaMoEVL} \\
\midrule
\textbf{Language model}
    & Architecture & Dense & Hybrid MoE \\
    & Layers & 22 attention & 28: 21 Gated DeltaNet + 7 attention \\
    & Hidden size & \multicolumn{2}{l}{2,560} \\
    & Attention heads & 20 Q / 4 KV (GQA) & 20 Q / 4 KV (GQA); DeltaNet 16 K / 32 V \\
    & Experts & -- & 64 routed (top-8) + 1 shared \\
\addlinespace
\textbf{Vision encoder}
    & Architecture & \multicolumn{2}{l}{ViT, native dynamic resolution, 306M parameters} \\
    & Layers / hidden / heads & \multicolumn{2}{l}{24 / 1,024 / 16} \\
    & Patch size & \multicolumn{2}{l}{$16\times16$ pixels} \\
\addlinespace
\textbf{Projector}
    & Token merge & \multicolumn{2}{l}{$2\times2$ patches $\rightarrow$ 1 visual token} \\
    & DeepStack & ViT layers 5, 11, 17 & -- \\
\addlinespace
\textbf{Positional encoding}
    & Type & Interleaved MRoPE & Partial MRoPE \\
    & Rotated dims & Full head dimension & 25\% of head dimension \\
\addlinespace
\textbf{Vocabulary}
    & Size & \multicolumn{2}{l}{130,822 (130,816 base + 6 chat and vision tokens)} \\
    & Input / output embeddings & Tied & Untied \\
\addlinespace
\textbf{Visual tokens}
    & Encoder & \multicolumn{2}{l}{1 token per $16\times16$ pixels} \\
    & Language model & \multicolumn{2}{l}{1 token per $32\times32$ pixels} \\
    & Per image (release) & \multicolumn{2}{l}{2,304--3,328 language-model tokens} \\
\bottomrule
\end{tabularx}
\end{table}

\paragraph{Initialisation.} We initialise the language model from \VillaDenseBase and \VillaMoEBase, and copy the vision encoder and the projector from Qwen3-VL-4B-Instruct~\cite{qwen3vl} for the dense model and from Qwen3.5-4B~\cite{qwen35} for the MoE (Table~\ref{tab:vlm_models}). Their language models have the same hidden size as ours (2,560), so the only new weights are the embeddings of the six new tokens, which we sample from a normal distribution with the mean and covariance of the existing embeddings. Stage~1 trains the projector; from stage~1.5 we train the vision encoder with the rest of the model. In the dense model the projector keeps the DeepStack~\cite{deepstack} connections of Qwen3-VL, which feed the features of three intermediate ViT layers to the first layers of the language model. We also keep the positional encoding of these two models, multimodal RoPE (MRoPE)~\cite{qwen2vl}, which encodes the position of each visual token with separate height and width components: the dense model uses the interleaved MRoPE of Qwen3-VL on the full head dimension, the MoE the partial MRoPE of Qwen3.5 on 25\% of it. \VillaMoEBase uses the Qwen3-Next format, whose layers map one-to-one onto the Qwen3.5-MoE classes; after conversion, the language model gives the same logits on text input, up to numerical precision.

\paragraph{Tokenizer.} We add six tokens to the base tokenizer: \texttt{<|im\_start|>} and \texttt{<|im\_end|>} for the chat turns, and the vision start, vision end, image and video placeholders. The processor classes require the video placeholder, although we do not train the models on video.

\paragraph{Chat format.} Stages 1 and 1.5 use plain ChatML~\cite{chatml}. From stage~2 the models use the chat template of \VillaMoEFinal (Chapter~\ref{cha:posttrain}), with additional image placeholders. The text-only data of stage~2 are the Instruct rows of the SFT mixture, with tool calls and without reasoning. Since there are no reasoning traces, the thinking block is kept empty. Unlike in SFT, the loss includes the empty block; at inference, the template closes it in the prompt.

\paragraph{Resolution.} The ViT encodes each $16\times16$ patch as one token; the projector merges each $2\times2$ block of patch tokens into one language-model token. An image thus costs one encoder token per $16\times16$ pixels and one language-model token per $32\times32$ pixels. The processor resizes each image, preserving its aspect ratio, to between 2,304 and 3,328 language-model tokens. %

\section{Training}
\label{sec:vlm_training}
The training follows the staged curriculum of LLaVA-OneVision-1.5~\cite{llavaov15}, %
with a short additional stage at high resolution for \VillaDenseVL (stage~2.1):

\begin{itemize}
    \item \textbf{Stage 1, alignment.} We train only the projector, on image captions, with the language model and the vision encoder frozen. This stage adapts the copied projector to our language model.
    \item \textbf{Stage 1.5, page transcription.} We train the full model on dense image descriptions and, above all, on document transcription: single pages and multi-page documents rendered as images and transcribed to text or Markdown, encyclopedic pages in ten languages, and chart question answering.
    \item \textbf{Stage 2, instruction tuning.} We train the full model on the multi-task instruction mixture: visual question answering, documents, tables, charts and diagrams, science and math, grounding, and text-only conversations from the SFT data.
    \item \textbf{Stage 2.1, high resolution} (\VillaDenseVL only). We train on a subset of the stage-2 data at the release resolution.
\end{itemize}
Table~\ref{tab:vlm_stages} gives the size and cost of each stage.

\begin{table}[htbp]
\centering
\small
\setlength{\tabcolsep}{4pt}
\caption{Training stages. Learning rates are given for the language model / projector / vision encoder. Ex./step: average number of examples per optimizer step. GPU-hours include data loading and export.}
\label{tab:vlm_stages}
\resizebox{\textwidth}{!}{\begin{tabular}{llrrrrrcrr}
\toprule
\textbf{Model} & \textbf{Stage} & \textbf{Examples} & \textbf{Unique images} & \textbf{Tokens} & \textbf{Steps} & \textbf{Ex./step} & \textbf{Learning rate} & \textbf{GPUs} & \textbf{GPU-h} \\
\midrule
\multirow{4}{*}{\VillaDenseVL} & 1 · Alignment & 1,046,387 & 611,969 & 1.70B & 4,088 & 256 & -- / $1\times10^{-3}$ / -- & 8 & 101 \\
 & 1.5 · Page transcription & 3,194,343 & 3,179,728 & 6.61B & 12,805 & 249 & $1\times10^{-5}$ / $1\times10^{-5}$ / $2\times10^{-6}$ & 32 & 560 \\
 & 2 · Instruction tuning & 8,026,641 & 4,896,956 & 12.19B & 23,269 & 345 & $1\times10^{-5}$ / $1\times10^{-5}$ / $2\times10^{-6}$ & 32 & 1,059 \\
 & 2.1 · High resolution & 284,784 & 255,488 & 0.78B & 1,553 & 183 & $1\times10^{-5}$ / $1\times10^{-5}$ / $2\times10^{-6}$ & 32 & 70 \\
\midrule
\multirow{3}{*}{\VillaMoEVL} & 1 · Alignment & 1,046,387 & 611,969 & 1.70B & 1,732 & 604 & -- / $1\times10^{-3}$ / -- & 32 & 160 \\
 & 1.5 · Page transcription & 3,194,343 & 3,179,728 & 6.61B & 6,403 & 499 & $5\times10^{-6}$ / $1\times10^{-5}$ / $1\times10^{-6}$ & 32 & 843 \\
 & 2 · Instruction tuning & 8,026,641 & 4,896,956 & 12.19B & 23,269 & 345 & $5\times10^{-6}$ / $1\times10^{-5}$ / $1\times10^{-6}$ & 32 & 1,664 \\
\bottomrule
\end{tabular}}
\vspace{1mm}
\parbox{\textwidth}{\raggedright\footnotesize Tokens include the visual tokens. We count unique images across stages: an image reused in a later stage counts once, for a total of 7,360,035.}
\end{table}

\paragraph{Optimisation.} We use AdamW without weight decay, a cosine schedule with 3\% warmup that decays to 10\% of the peak learning rate, BF16 mixed precision and gradient checkpointing. We train the dense model with DeepSpeed ZeRO-2 and the MoE with ZeRO-3~\cite{zero}. The loss covers the assistant turns only; we average it over all the tokens of the batch, so every token has the same weight regardless of the length of its answer. Gradient accumulation is set such that an optimizer step sees about 256 examples for \VillaDenseVL and 512 for \VillaMoEVL, rounded to a whole number of sequences per GPU; column Ex./step of Table~\ref{tab:vlm_stages} gives the result.

\paragraph{Packing.} Examples are packed into sequences of up to 16,384 tokens, visual tokens included (10,240 in stage~1), with one sequence per GPU per micro-step. In stage~2 both models process 32 sequences per step. Of the 12.5M training examples, 240 (0.002\%) exceed 16,384 tokens: we truncate 231 on the answer side and drop the 9 whose cut would fall inside an image.

\paragraph{Resolution during training.} We train stage~1 at the default minimum of the processor, 64 visual tokens per image, stages 1.5 and 2 at 1,024, and stage 2.1 at 2,304, the release minimum; the maximum is 3,328 in every stage. At 2,304, stage 1.5 would cost 61\% more tokens (10.65B instead of 6.61B), and 6,497 of its examples would exceed 16,384 tokens instead of 202. Evaluating \VillaDenseVL at 2,304 already improves its scores on dense pages, and stage 2.1 improves them further. On \VillaMoEVL, stage 2.1 does not improve the average scores, so we release its stage-2 checkpoint: we train it at a minimum of 1,024 and serve it at 2,304.

\paragraph{Hardware.} We train stage~1 of \VillaDenseVL on one node of 8 B200 GPUs, and every other stage of both models on four nodes (32 GPUs). Training takes about 1,790 GPU-hours for \VillaDenseVL and 2,670 for \VillaMoEVL.

\section{Data}\label{sec:vlm_data}

The mixture covers the five languages of the family, and every source is cleared for commercial use. We replace several English sources with multilingual versions that we built (prefix \emph{Multi-} in Table~\ref{tab:vlm_data}), and generate their text with permissively licensed models:

\begin{itemize}
   \item \textbf{Multi-PixMo}~\cite{baiamonte2026multilingual}. Multi-PixMo-Cap, Multi-PixMo-AskModelAnything and Multi-PixMo-CoSyn-400k keep the images of PixMo-Cap and PixMo-AskModelAnything~\cite{molmo} and of CoSyn-400K~\cite{cosyn}, and regenerate captions, answers and reasoning in each language with Qwen3-VL-235B-A22B-Instruct~\cite{qwen3vl}, starting from the human speech transcripts and questions. We also build Multi-PixMoCap-QA, question-answer pairs on the same images, which is not part of that release.
    \item \textbf{Multi-FigureQA}: new figures in the style of FigureQA~\cite{figureqa}, with titles, labels and data written from persona descriptions, and question-answer pairs on them.
    \item \textbf{Multi-PlotQA} and \textbf{Multi-FinQA}: we translate the questions, answers and source data of PlotQA~\cite{plotqa} and FinQA~\cite{finqa} into Italian, German, Spanish and French, and re-render the charts and financial reports in the language of the example. We translate FinQA with Gemma-4-31B-it~\cite{gemma4}.
    \item \textbf{Multi-CLEVR} and \textbf{Multi-CLEVR-Math}: the multi-turn questions and answers of CLEVR~\cite{clevr} and CLEVR-Math~\cite{clevrmath} on their original images. We keep 20\% of the conversations in English, translate 30\% into the other four languages, and rephrase 50\% in one of the five languages.
    \item \textbf{Multi-CommonCanvas}: new captions and question-answer pairs, written in each language, for the Creative-Commons photos of CommonCatalog~\cite{commoncanvas}.
\end{itemize}

Unless stated otherwise, the generated text comes from Qwen3.5-122B-A10B~\cite{qwen35}. The multilingual sets are not parallel: each example appears in one language. In Multi-PixMo-Cap, 40\% of the examples are in English and 15\% in each of the other four languages.

\begin{table}[t]%
\centering
\small
\setlength{\tabcolsep}{4pt}
\caption{Composition of the multimodal mixture by stage and family: examples (rows), share of the examples of the stage (\%), and sources. \emph{Multi-}: multilingual versions built by our team (see text); Villanova DU: document data built from FinePDFs pages.}
\label{tab:vlm_data}
\resizebox{\textwidth}{!}{\begin{tabular}{llrrp{11cm}}
\toprule
\textbf{Stage} & \textbf{Family} & \textbf{Rows} & \textbf{Share} & \textbf{Sources} \\
\midrule
1 & Captions & 1,046,387 & 100.0 & Multi-PixMo-Cap: brief captions in five languages, detailed captions in English \\
\midrule
\multirow{4}{*}{1.5} & Captions & 1,032,798 & 32.3 & Multi-PixMo-Cap; Multi-CommonCanvas captions (German, English, Spanish) \\
 & Document transcription & 1,361,672 & 42.6 & Villanova DU: page to Markdown and to text, single and multi-page \\
 & Encyclopedic pages & 600,000 & 18.8 & Nemotron VLM Dataset v2~\cite{nemotronvl2}, wiki pages in ten languages (de, en, es, fr, it, ja, ko, nl, pt, zh) \\
 & Charts & 199,873 & 6.3 & Multi-PlotQA \\
\midrule
\multirow{8}{*}{2} & General VQA and captions & 1,386,482 & 17.3 & VQAv2~\cite{vqav2}, A-OKVQA~\cite{aokvqa}, VizWiz~\cite{vizwiz} (from FineVision~\cite{finevision}), GQA~\cite{gqa}, Multi-PixMo-AskModelAnything, Multi-PixMoCap-QA, Multi-CommonCanvas captions and QA, Crossmodal-3600~\cite{xm3600} \\
 & Scene text and OCR & 142,297 & 1.8 & TextVQA~\cite{textvqa}, DocVQA~\cite{docvqa} (from FineVision), TextCaps~\cite{textcaps}, SynthDoG-en~\cite{donut} \\
 & Documents & 1,560,098 & 19.4 & Villanova DU (transcription, QA, question generation, key-value and entity extraction, summarization, translation, classification, layout, anonymization; single and multi-page), Docmatix~\cite{idefics3}, Multi-FinQA \\
 & Tables, charts, formulas & 1,847,987 & 23.0 & PubTabNet~\cite{pubtabnet}, SynthTabNet~\cite{otsl}, SynthChartNet and SynthFormulaNet~\cite{smoldocling}, Multi-PixMo-CoSyn-400k, Multi-FigureQA, Multi-PlotQA, SparseTables from Nemotron VLM Dataset v2~\cite{nemotronvl2} \\
 & Science, math, reasoning & 606,135 & 7.6 & AI2D~\cite{ai2d}, Multi-CLEVR and Multi-CLEVR-Math, Nemotron VLM Dataset v2 reasoning subsets (ChartQA, DocVQA, GeomVerse~\cite{geomverse}, Mulberry~\cite{mulberry}, PlotQA, Visual7W~\cite{visual7w}, VisualWebInstruct~\cite{visualwebinstruct}) \\
 & Grounding & 150,000 & 1.9 & Open Images~\cite{Kuznetsova_2020} boxes from Nemotron VLM Dataset v2~\cite{nemotronvl2} \\
 & Encyclopedic pages & 299,972 & 3.7 & Nemotron VLM Dataset v2, wiki pages in the same ten languages \\
 & Text only & 2,033,670 & 25.3 & Instruct set of the SFT mixture (Section~\ref{sec:sft_sources}), conversations up to 15,500 tokens \\
\midrule
2.1 & All & 284,784 & 100.0 & Seeded subset of stage 2: 10\% of the document sources and 1\% of the others (109 of the 138 sources) \\
\bottomrule
\end{tabular}}
\end{table}

\paragraph{Document data.} We build the largest share of the document data, Villanova DU, from FinePDFs~\cite{finepdfs} pages in the five languages, with the pipeline of the MDU benchmark~\cite{gabburo2026benchmarkingmultilingualdocumentunderstanding}. Transcription targets are the FinePDFs text of each page. Where a task needs generated text (questions and answers, summaries, translations, extraction targets), we generate it with Qwen3.5-122B-A10B~\cite{qwen35} on our own hardware. Stage 1.5 holds 1.36M transcriptions: 1.16M of single pages and 198k of multi-page documents. Stage 2 holds the other document tasks, single and multi-page, and 0.49M more single-page transcriptions.

\paragraph{Text-only data.} Stage 2 includes 2.03M text-only conversations: the Instruct set of the SFT mixture (Section~\ref{sec:sft}) without the 44k conversations longer than 15,500 tokens. They make up about a quarter of the stage-2 examples and preserve the chat and tool-calling skills of the language model while it learns to read images.

\section{Evaluation}
\label{sec:vlm_eval}

\subsection{Protocol}
\label{sec:vlm_protocol}

We evaluate every model, ours and the external ones, with the same protocol: greedy decoding, thinking disabled for hybrid models, and the prompts, answer extraction and generation limits described below. Other reports use their own settings, so our scores can differ from the published ones.

{\sloppy
\begin{itemize}
    \item \textbf{General benchmarks.} Thirteen benchmarks from VLMEvalKit~\cite{vlmevalkit}: AI2D~\cite{ai2d}, ChartQA~\cite{chartqa}, DocVQA~\cite{docvqa}, MMBench~\cite{mmbench}, MMMU~\cite{mmmu}, MMStar~\cite{mmstar}, MTVQA~\cite{mtvqa}, OCRBench~\cite{ocrbench}, POPE~\cite{pope}, RealWorldQA~\cite{realworldqa}, SEED-Bench~\cite{seedbench}, ScienceQA~\cite{scienceqa} and TextVQA~\cite{textvqa}, with their data, splits and metrics. We generate up to 2,048 new tokens, use the answer-format instructions of LLaVA-1.5~\cite{llava15} and lmms-eval~\cite{lmmseval}, and extract answers with rules (exact matching, no LLM judge).
   \item \textbf{Multilingual benchmarks.} MEVBench~\cite{baiamonte2026multilingual}, our multilingual versions of five benchmarks in Italian, German, Spanish and French plus the English originals (25 tasks): Multi-AI2D, Multi-MMBench, Multi-MME~\cite{mme}, Multi-POPE and Multi-ScienceQA. Multi-RealWorldQA and Multi-VQAv2, translated with the same pipeline, are reported as supplementary columns and do not enter the average. Each prompt, the answer-format instruction included, is in the language of the example.
    \item \textbf{Document understanding (MDU).} Our multilingual document-understanding benchmark~\cite{gabburo2026benchmarkingmultilingualdocumentunderstanding}: 23,146 examples from real-world PDF documents in the five languages, over 13 tasks (Table~\ref{tab:vlm_mdu_tasks}). We follow the protocol of the MDU paper: images capped at 2.36 Mpx, a context sized for the longest record, and outputs capped at 1,024 tokens for short-form tasks and 8,192 for transcription, translation and extraction. Each task has its own reference-based metric, and its single- and multi-page variants share one score. A task score is the mean over the five languages, and AVG is the mean over the 13 tasks. As in the MDU paper, we mark with $\dagger$ the runs that the harness flags as not comparable because too many answers are truncated.
\end{itemize}
\par}

\begin{table}[htbp]
\centering
\small
\setlength{\tabcolsep}{4pt}
\caption{The 13 tasks of MDU: category, metric, number of examples (five languages together) and request. Single- and multi-page variants of a task share one row.}
\label{tab:vlm_mdu_tasks}
\resizebox{\textwidth}{!}{\begin{tabular}{lllrl}
\toprule
\textbf{Task} & \textbf{Category} & \textbf{Metric} & \textbf{Examples} & \textbf{Request} \\
\midrule
Text Extraction & Parsing & $\mathrm{CER}_{\mathrm{sim}}$ & 2,265 & Transcribe the visible text of a page or a document \\
Markdown Extraction & Parsing & $\mathrm{CER}_{\mathrm{sim}}$ (norm.) & 2,244 & Render the structure of a page or a document as Markdown \\
Layout Extraction & Layout & $F_1$ over covered words & 2,330 & Name the elements of a page and localise them with boxes \\
NE Extraction & Inf.\ Extr. & value-set micro-$F_1$ & 2,968 & Map every entity mention of a page to a category, as JSON \\
Passage Extraction & Inf.\ Extr. & chrF & 500 & Quote the passage of a page that answers a query \\
Type Classification & Classif. & label accuracy & 500 & Assign a document type to a page or a document \\
Domain Classification & Classif. & label accuracy & 500 & Assign a domain to a page or a document \\
QA & QA & token recall & 2,700 & Answer a question on the text of one or more pages \\
Table QA & QA & numeric EM (tol.) & 2,318 & Answer a question on a table \\
Figure QA & QA & numeric EM (tol.) & 1,187 & Answer a question on a figure or chart \\
Summarization & Summ. & chrF & 2,574 & Summarize a page or a document \\
Conditional Summ. & Summ. & constraint sat. rate & 680 & Summarize under an explicit constraint (length, items, register, style) \\
Translation & Translation & chrF++ & 2,380 & Translate a page or a document into another of the five languages \\
\midrule
\textbf{Total} & & & \textbf{23,146} & \\
\bottomrule
\end{tabular}}
\end{table}

The comparison covers the strongest open models of each size class and every European vision-language model that completed the protocol: for \VillaDenseVL, models up to about 4B parameters; for \VillaMoEVL, models up to about 16B dense or 30B MoE parameters, plus the two Apertus~\cite{apertus} vision-language models (8B and 70B). 

\subsection{\VillaDenseVL}
\label{sec:vlm_eval_2b}

\begin{table}[htbp]
\centering
\small
\setlength{\tabcolsep}{3.5pt}
\caption{General vision-language benchmarks (VLMEvalKit, exact matching, raw scores) for \VillaDenseVL and models of the same size class, sorted by average.}
\label{tab:vlm_board_2b}
\resizebox{\textwidth}{!}{%
\begin{tabular}{RlScScSrSrSrSrSrSrSrSrSrSrSrSrSrSrSr}
\toprule
\textbf{Model} & \textbf{Origin} & \textbf{Data} & \textbf{Params} & \rotatebox{60}{\textbf{Avg}} & \rotatebox{60}{\textbf{AI2D}} & \rotatebox{60}{\textbf{ChartQA}} & \rotatebox{60}{\textbf{DocVQA}} & \rotatebox{60}{\textbf{MMBench}} & \rotatebox{60}{\textbf{MMMU}} & \rotatebox{60}{\textbf{MMStar}} & \rotatebox{60}{\textbf{MTVQA}} & \rotatebox{60}{\textbf{OCRBench}} & \rotatebox{60}{\textbf{POPE}} & \rotatebox{60}{\textbf{RWQA}} & \rotatebox{60}{\textbf{SEED}} & \rotatebox{60}{\textbf{SQA}} & \rotatebox{60}{\textbf{TextVQA}} \\
\midrule
InternVL3.5-2B~\cite{internvl35} & non-EU &  & 2.3B & 71.4 & 77.6 & 80.8 & 88.6 & 76.2 & 48.0 & 57.9 & 24.0 & 83.4 & 88.0 & 61.4 & 75.1 & 90.5 & 76.2 \\
Qwen3.5-2B~\cite{qwen35} & non-EU &  & 2.3B & 71.2 & 78.2 & 78.5 & 93.5 & 74.1 & 35.3 & 55.7 & 27.6 & 86.9 & 89.1 & 70.3 & 75.7 & 82.0 & 78.7 \\
Ministral-3-3B-Instruct~\cite{ministral3} & EU &  & 3.8B & 64.2 & 74.5 & 66.6 & 90.4 & 66.5 & 37.3 & 46.8 & 26.7 & 71.9 & 78.4 & 58.7 & 68.3 & 77.9 & 70.3 \\
\highlightrow
\VillaDenseVL & EU & \checkmark & 2.8B & 60.6 & 65.1 & 65.7 & 85.0 & 64.2 & 30.7 & 43.9 & 15.0 & 65.6 & 86.3 & 63.7 & 70.5 & 75.1 & 57.5 \\
Velvet2-3B-Vision & EU &  & 4.3B & 58.0 & 68.7 & 54.9 & 66.4 & 66.2 & 34.0 & 41.1 & 7.9 & 58.8 & 88.2 & 57.8 & 66.5 & 76.3 & 67.8 \\
SmolVLM2-2.2B~\cite{smolvlm} & non-EU & \checkmark & 2.3B & 55.4 & 69.3 & 26.2 & 60.7 & 66.2 & 37.3 & 43.9 & 9.9 & 60.1 & 83.1 & 55.7 & 70.6 & 87.6 & 49.2 \\
gemma-4-E2B~\cite{gemma4} & non-EU &  & 5.1B (2B eff.) & 49.8 & 33.1 & 42.7 & 73.7 & 50.3 & 7.3 & 28.3 & 21.4 & 72.3 & 81.9 & 52.8 & 65.8 & 57.8 & 60.0 \\
TowerVision-2B~\cite{towervision}\textsuperscript{\ddag} & EU & \checkmark & 3.0B & 48.2 & 38.5 & 20.4 & 53.0 & 58.0 & 27.3 & 35.9 & 16.7 & 57.6 & 88.3 & 59.5 & 67.2 & 51.9 & 52.3 \\
EuroVLM-1.7B~\cite{eurovlm} & EU & \checkmark & 2.1B & 37.4 & 27.6 & 19.4 & 58.0 & 1.5 & 22.7 & 28.5 & 14.0 & 59.0 & 88.3 & 45.5 & 33.5 & 36.8 & 50.9 \\
\bottomrule
\end{tabular}%
}
\vspace{1mm}
\parbox{\textwidth}{\raggedright\footnotesize Origin: EU, non-EU or CH (Switzerland). Data: \checkmark{} when the training data is also released. Avg is the plain mean of the columns. \textsuperscript{\ddag}TowerVision ends most short answers with a period, which exact matching counts as wrong (ChartQA and TextVQA are the most affected); it is run with transformers 4.57, the only stack that passes it the images.}
\end{table}

\begin{table}%
\centering
\small
\setlength{\tabcolsep}{3.5pt}
\caption{Multilingual benchmarks: MEVBench (five benchmarks, 25 tasks) and the supplementary RealWorldQA (RWQA) and VQAv2, in English, Italian, German, Spanish and French; every column is the 5-language average. Size class of \VillaDenseVL.}
\label{tab:vlm_multi_2b}
\resizebox{\textwidth}{!}{%
\begin{tabular}{RlScScSrSrSrSrSrSrSrSrSr}
\toprule
&  &  &  & \multicolumn{6}{c}{\textbf{MEVBench}} & \multicolumn{2}{c}{\textbf{Supplementary}} \\
\cmidrule(lr){5-10}\cmidrule(lr){11-12}
\textbf{Model} & \textbf{Origin} & \textbf{Data} & \textbf{Params} & \textbf{Avg} & \textbf{AI2D} & \textbf{MMBench} & \textbf{MME} & \textbf{POPE} & \textbf{ScienceQA} & \textbf{RWQA} & \textbf{VQAv2} \\
\midrule

InternVL3.5-2B~\cite{internvl35} & non-EU &  & 2.3B & 77.7 & 69.8 & 81.5 & 1935 & 86.0 & 82.2 & 51.6 & 60.3 \\
Qwen3.5-2B~\cite{qwen35} & non-EU &  & 2.3B & 77.0 & 70.5 & 81.4 & 1959 & 85.0 & 78.0 & 62.0 & 64.2 
\\Ministral-3-3B-Instruct~\cite{ministral3} & EU &  & 3.8B & 71.4 & 65.8 & 77.1 & 1713 & 77.8 & 75.0 & 52.4 & 48.6 \\
Velvet2-3B-Vision & EU &  & 4.3B & 71.3 & 63.5 & 74.5 & 1655 & 87.2 & 72.0 & 49.3 & 64.5 \\
\highlightrow

\VillaDenseVL & EU & \checkmark & 2.8B & 71.1 & 61.1 & 75.8 & 1719 & 83.0 & 74.3 & 54.3 & 66.3 \\
gemma-4-E2B~\cite{gemma4} & non-EU &  & 5.1B (2B eff.) & 65.3 & 47.2 & 70.7 & 1730 & 81.3 & 65.7 & 47.0 & 45.8 \\
TowerVision-2B~\cite{towervision}\textsuperscript{\ddag} & EU & \checkmark & 3.0B & 62.5 & 50.1 & 70.8 & 1302 & 83.1 & 61.9 & 45.9 & 52.6 \\
SmolVLM2-2.2B~\cite{smolvlm} & non-EU & \checkmark & 2.3B & 60.8 & 50.0 & 66.6 & 1149 & 74.2 & 72.1 & 41.4 & 40.3 \\
EuroVLM-1.7B~\cite{eurovlm} & EU & \checkmark & 2.1B & 42.7 & 25.5 & 32.1 & 944 & 84.8 & 37.4 & 36.6 & 51.0 \\

\bottomrule
\end{tabular}%
}
\vspace{1mm}
\parbox{\textwidth}{\raggedright\footnotesize Origin, Data and \textsuperscript{\ddag} as in Table~\ref{tab:vlm_board_2b}. Avg is the mean of the five MEVBench columns, with MME (0--2,800) rescaled to 0--100; RWQA and VQAv2 do not enter it.}
\end{table}

\begin{table}%
\centering
\small
\setlength{\tabcolsep}{3.5pt}
\caption{Document understanding (MDU): AVG over the 13 tasks and mean score per task category. Size class of \VillaDenseVL.}
\label{tab:vlm_mdu_2b}
\resizebox{\textwidth}{!}{%
\begin{tabular}{RlScScSrSrSrSrSrSrSrSrSr}
\toprule
\textbf{Model} & \textbf{Origin} & \textbf{Data} & \textbf{Params} & \textbf{AVG} & \textbf{Pars.} & \textbf{Layout} & \textbf{Inf.\ Extr.} & \textbf{Classif.} & \textbf{QA} & \textbf{Summ.} & \textbf{Transl.} \\
\midrule
\highlightrow
\VillaDenseVL & EU & \checkmark & 2.8B & 64.6 & 87.5 & 36.7 & 49.6 & 83.9 & 55.0 & 66.5 & 62.6 \\
Ministral-3-3B-Instruct~\cite{ministral3} & EU &  & 3.8B & 57.5 & 60.8 & 32.2 & 40.5 & 67.6 & 62.2 & 67.8 & 55.3 \\
Qwen3.5-2B~\cite{qwen35} & non-EU &  & 2.3B & 55.4 & 75.5 & 22.9 & 38.8 & 58.5 & 62.0 & 61.1 & 43.5 \\
InternVL3.5-2B~\cite{internvl35} & non-EU &  & 2.3B & 51.5 & 69.3 & 25.2 & 32.5 & 59.2 & 53.0 & 61.7 & 40.0 \\
gemma-4-E2B~\cite{gemma4} & non-EU &  & 5.1B (2B eff.) & 50.6 & 57.4 & 28.3 & 35.4 & 59.8 & 51.9 & 67.3 & 34.3 \\
Velvet2-3B-Vision\textsuperscript{\dag} & EU &  & 4.3B & 29.3 & 52.4 & 0.3 & 16.9 & 8.9 & 34.0 & 49.9 & 22.7 \\
EuroVLM-1.7B~\cite{eurovlm} & EU & \checkmark & 2.1B & 25.5 & 12.1 & 0.2 & 20.1 & 12.5 & 41.2 & 51.3 & 15.3 \\
TowerVision-2B~\cite{towervision}\textsuperscript{\dag}\textsuperscript{\S} & EU & \checkmark & 3.0B & 23.7 & 12.9 & 4.4 & 19.8 & 12.4 & 32.2 & 52.3 & 12.1 \\
SmolVLM2-2.2B~\cite{smolvlm}\textsuperscript{\dag} & non-EU & \checkmark & 2.3B & 23.0 & 24.5 & 1.4 & 18.3 & 11.3 & 32.4 & 41.8 & 8.9 \\
\bottomrule
\end{tabular}%
}
\vspace{1mm}
\parbox{\textwidth}{\raggedright\footnotesize AVG is the mean over the 13 tasks; each category is the mean of its tasks (Table~\ref{tab:vlm_mdu_tasks}). \textsuperscript{\dag}Not comparable: too many answers cut by the generation limit (79\% for Velvet2-3B-Vision, 56\% for TowerVision-2B, 28\% for SmolVLM2-2.2B). \textsuperscript{\S}TowerVision has an 8,192-token context: longer prompts are scored as empty answers.}
\end{table}

\VillaDenseVL is a document model first. On MDU (Table~\ref{tab:vlm_mdu_2b}) it ranks first of the nine models, with an AVG of 64.6: 7.1 points above Ministral-3-3B, 9.2 above Qwen3.5-2B, and at least 35 points above the other European models of its size. It leads in parsing (87.5, against 75.5 for Qwen3.5-2B), layout (36.7, against 32.2 for Ministral-3-3B), information extraction (49.6, against 40.5, with NE Extraction at 62.6 against 36.3), classification (83.9, against 67.6) and translation (62.6, against 55.3). Ministral-3-3B leads in question answering and summarization.

On the multilingual benchmarks (Table~\ref{tab:vlm_multi_2b}) \VillaDenseVL averages 71.1 and is fifth of nine, behind InternVL3.5-2B (77.7) and Qwen3.5-2B (77.0) and within 0.3 points of Ministral-3-3B (71.4) and Velvet2-3B-Vision (71.3); on the supplementary VQAv2 it has the highest average of the table (66.3). On the general benchmarks (Table~\ref{tab:vlm_board_2b}) it is fourth of nine: ahead of Velvet2-3B-Vision (+2.6), SmolVLM2-2.2B~\cite{smolvlm} (+5.2), gemma-4-E2B~\cite{gemma4} (+10.8), TowerVision-2B~\cite{towervision} (+12.4) and EuroVLM-1.7B~\cite{eurovlm} (+23.2), and 3.6 points behind Ministral-3-3B, a model a third larger.  Its best result is RealWorldQA (63.7, second only to Qwen3.5-2B); InternVL3.5-2B and Qwen3.5-2B, 10--11 points ahead on the average, are clearly stronger on charts, OCRBench, scene text and multi-step reasoning (MMMU, MMStar).

\subsection{\VillaMoEVL}
\label{sec:vlm_eval_15b}

\begin{table}[htbp]
\centering
\small
\setlength{\tabcolsep}{3.5pt}
\caption{General vision-language benchmarks (VLMEvalKit, exact matching, raw scores) for \VillaMoEVL and open models up to about 16B dense or 30B MoE parameters, plus the two Apertus vision-language models (8B and 70B), sorted by average.}
\label{tab:vlm_board_15b}
\resizebox{\textwidth}{!}{%
\begin{tabular}{RlScScSrSrSrSrSrSrSrSrSrSrSrSrSrSrSr}
\toprule
\textbf{Model} & \textbf{Origin} & \textbf{Data} & \textbf{Params} & \rotatebox{60}{\textbf{Avg}} & \rotatebox{60}{\textbf{AI2D}} & \rotatebox{60}{\textbf{ChartQA}} & \rotatebox{60}{\textbf{DocVQA}} & \rotatebox{60}{\textbf{MMBench}} & \rotatebox{60}{\textbf{MMMU}} & \rotatebox{60}{\textbf{MMStar}} & \rotatebox{60}{\textbf{MTVQA}} & \rotatebox{60}{\textbf{OCRBench}} & \rotatebox{60}{\textbf{POPE}} & \rotatebox{60}{\textbf{RWQA}} & \rotatebox{60}{\textbf{SEED}} & \rotatebox{60}{\textbf{SQA}} & \rotatebox{60}{\textbf{TextVQA}} \\
\midrule
Qwen3-VL-30B-A3B-Instruct~\cite{qwen3vl} & non-EU &  & 31.1B / 3.3B & 78.0 & 82.5 & 85.4 & 95.2 & 85.7 & 53.2 & 66.1 & 33.8 & 90.2 & 89.2 & 74.8 & 78.0 & 95.8 & 84.6 \\
Qwen3-VL-8B-Instruct~\cite{qwen3vl} & non-EU &  & 8.8B & 76.8 & 84.0 & 83.0 & 95.7 & 84.1 & 48.7 & 64.4 & 32.5 & 89.7 & 87.7 & 72.7 & 77.5 & 94.7 & 83.1 \\
InternVL3.5-14B~\cite{internvl35} & non-EU &  & 15.1B & 76.5 & 85.2 & 86.5 & 93.0 & 83.4 & 59.0 & 68.9 & 27.8 & 82.8 & 86.5 & 70.2 & 77.3 & 96.5 & 77.8 \\
\highlightrow
\VillaMoEVL & EU & \checkmark & 15.8B / 4.3B & 70.0 & 79.6 & 76.3 & 89.0 & 77.6 & 50.7 & 55.7 & 23.2 & 74.2 & 88.8 & 70.8 & 77.0 & 85.8 & 61.7 \\
Ministral-3-14B-Instruct~\cite{ministral3} & EU &  & 14.0B & 69.5 & 79.2 & 77.4 & 92.2 & 74.3 & 47.8 & 51.9 & 28.3 & 74.8 & 81.2 & 64.6 & 71.2 & 86.7 & 74.4 \\
Pixtral-12B~\cite{pixtral} & EU &  & 12.7B & 68.7 & 79.8 & 72.2 & 88.9 & 76.8 & 46.1 & 52.6 & 20.2 & 68.2 & 85.5 & 66.1 & 72.1 & 88.5 & 75.7 \\
gemma-4-26B-A4B~\cite{gemma4} & non-EU &  & 25.8B / 3.8B & 67.2 & 71.1 & 33.0 & 87.7 & 82.5 & 43.3 & 53.2 & 33.6 & 83.9 & 84.5 & 69.3 & 77.7 & 85.3 & 68.3 \\
Ministral-3-8B-Instruct-2512~\cite{ministral3} & EU &  & 8.9B & 66.9 & 77.3 & 68.0 & 91.2 & 71.0 & 40.3 & 47.9 & 28.9 & 74.7 & 81.5 & 61.2 & 69.2 & 85.4 & 73.1 \\
gemma-3-12b-it~\cite{gemma3} & non-EU &  & 12.2B & 64.9 & 81.2 & 37.6 & 80.5 & 73.8 & 44.7 & 54.7 & 26.3 & 75.7 & 84.8 & 61.6 & 71.9 & 83.0 & 67.7 \\
Apertus-v1.5-70B~\cite{apertus} & CH & \checkmark & 72.0B & 63.1 & 74.3 & 62.2 & 82.3 & 63.2 & 41.3 & 46.3 & 21.7 & 64.9 & 85.9 & 60.9 & 73.0 & 81.6 & 62.3 \\
Apertus-v1.5-8B~\cite{apertus} & CH & \checkmark & 8.9B & 63.0 & 73.6 & 72.4 & 83.9 & 57.8 & 38.7 & 45.3 & 20.9 & 65.8 & 83.6 & 58.0 & 72.3 & 83.8 & 62.4 \\
salamandra-7b-vision~\cite{salamandra} & EU & \checkmark & 8.2B & 59.6 & 76.8 & 68.5 & 72.5 & 74.1 & 42.0 & 47.0 & 8.5 & 56.9 & 86.0 & 19.7 & 73.0 & 79.7 & 70.0 \\
Idefics3-8B~\cite{idefics3} & non-EU &  & 8.5B & 58.7 & 75.8 & 31.6 & 70.8 & 73.8 & 42.0 & 53.6 & 9.5 & 44.4 & 84.2 & 62.9 & 72.8 & 90.0 & 51.7 \\
TowerVision-9B~\cite{towervision}\textsuperscript{\ddag} & EU & \checkmark & 9.7B & 58.4 & 67.6 & 26.4 & 70.5 & 71.4 & 29.4 & 44.1 & 21.0 & 68.5 & 87.9 & 65.0 & 74.1 & 76.3 & 57.0 \\
Velvet2-3B-Vision & EU &  & 4.3B & 58.0 & 68.7 & 54.9 & 66.4 & 66.2 & 34.0 & 41.1 & 7.9 & 58.8 & 88.2 & 57.8 & 66.5 & 76.3 & 67.8 \\
\bottomrule
\end{tabular}%
}
\vspace{1mm}
\parbox{\textwidth}{\raggedright\footnotesize Origin: EU, non-EU or CH (Switzerland). Data: \checkmark{} when the training data is also released. Avg is the plain mean of the columns. \textsuperscript{\ddag}TowerVision ends most short answers with a period, which exact matching counts as wrong (ChartQA and TextVQA are the most affected); it is run with transformers 4.57, the only stack that passes it the images.}
\end{table}

\begin{table}[htbp]
\centering
\small
\setlength{\tabcolsep}{3.5pt}
\caption{Multilingual benchmarks: MEVBench (five benchmarks, 25 tasks) and the supplementary RealWorldQA (RWQA) and VQAv2, in English, Italian, German, Spanish and French; every column is the 5-language average. Size class of \VillaMoEVL.}
\label{tab:vlm_multi_15b}
\resizebox{\textwidth}{!}{%
\begin{tabular}{RlScScSrSrSrSrSrSrSrSrSr}
\toprule

&  &  &  & \multicolumn{6}{c}{\textbf{MEVBench}} & \multicolumn{2}{c}{\textbf{Supplementary}} \\
\cmidrule(lr){5-10}\cmidrule(lr){11-12}
\textbf{Model} & \textbf{Origin} & \textbf{Data} & \textbf{Params} & \textbf{Avg} & \textbf{AI2D} & \textbf{MMBench} & \textbf{MME} & \textbf{POPE} & \textbf{ScienceQA} & \textbf{RWQA} & \textbf{VQAv2} \\
\midrule
Qwen3-VL-30B-A3B-Instruct~\cite{qwen3vl} & non-EU &  & 31.1B / 3.3B & 87.3 & 79.5 & 89.9 & 2405 & 87.3 & 93.7 & 68.5 & 69.9 \\
InternVL3.5-14B~\cite{internvl35} & non-EU &  & 15.1B & 86.3 & 81.0 & 87.3 & 2290 & 87.0 & 94.3 & 63.6 & 63.5 \\
Qwen3-VL-8B-Instruct~\cite{qwen3vl} & non-EU &  & 8.8B & 86.1 & 80.5 & 88.9 & 2317 & 86.3 & 91.9 & 66.2 & 68.9 \\
gemma-4-26B-A4B~\cite{gemma4} & non-EU &  & 25.8B / 3.8B & 82.6 & 76.1 & 88.7 & 2224 & 83.3 & 85.5 & 62.8 & 46.6 \\
\highlightrow
\VillaMoEVL & EU & \checkmark & 15.8B / 4.3B & 81.2 & 76.4 & 84.8 & 2074 & 86.4 & 84.5 & 62.7 & 72.0 \\
gemma-3-12b-it~\cite{gemma3} & non-EU &  & 12.2B & 80.6 & 77.1 & 83.8 & 2111 & 84.5 & 82.2 & 46.0 & 55.5 \\
Pixtral-12B~\cite{pixtral} & EU &  & 12.7B & 79.0 & 72.0 & 83.2 & 1985 & 85.4 & 83.3 & 57.4 & 71.8 \\
Ministral-3-14B-Instruct~\cite{ministral3} & EU &  & 14.0B & 78.1 & 75.0 & 83.4 & 1850 & 80.4 & 85.8 & 55.4 & 51.9 \\
Idefics3-8B~\cite{idefics3} & non-EU &  & 8.5B & 77.3 & 69.6 & 80.5 & 1868 & 83.7 & 86.2 & 46.3 & 30.2 \\
Ministral-3-8B-Instruct-2512~\cite{ministral3} & EU &  & 8.9B & 76.0 & 71.2 & 81.6 & 1786 & 80.0 & 83.3 & 56.6 & 58.4 \\
Apertus-v1.5-8B~\cite{apertus} & CH & \checkmark & 8.9B & 72.8 & 69.6 & 71.8 & 1611 & 84.3 & 80.9 & 56.1 & 64.4 \\
Apertus-v1.5-70B~\cite{apertus} & CH & \checkmark & 72.0B & 72.8 & 69.7 & 73.6 & 1552 & 85.8 & 79.6 & 57.0 & 59.9 \\
TowerVision-9B~\cite{towervision}\textsuperscript{\ddag} & EU & \checkmark & 9.7B & 72.1 & 66.9 & 80.0 & 1675 & 78.5 & 75.4 & 50.5 & 53.9 \\
salamandra-7b-vision~\cite{salamandra} & EU & \checkmark & 8.2B & 67.7 & 71.6 & 79.3 & 1243 & 66.6 & 76.7 & 18.7 & 47.5 \\

\bottomrule
\end{tabular}%
}
\vspace{1mm}
\parbox{\textwidth}{\raggedright\footnotesize Origin, Data and \textsuperscript{\ddag} as in Table~\ref{tab:vlm_board_15b}. Avg is the mean of the five MEVBench columns, with MME (0--2,800) rescaled to 0--100; RWQA and VQAv2 do not enter it.}
\end{table}

\begin{table}[htbp]
\centering
\small
\setlength{\tabcolsep}{3.5pt}
\caption{Document understanding (MDU): AVG over the 13 tasks and mean score per task category. Size class of \VillaMoEVL.}
\label{tab:vlm_mdu_15b}
\resizebox{\textwidth}{!}{%
\begin{tabular}{RlScScSrSrSrSrSrSrSrSrSr}
\toprule
\textbf{Model} & \textbf{Origin} & \textbf{Data} & \textbf{Params} & \textbf{AVG} & \textbf{Pars.} & \textbf{Layout} & \textbf{Inf.\ Extr.} & \textbf{Classif.} & \textbf{QA} & \textbf{Summ.} & \textbf{Transl.} \\
\midrule
\highlightrow
\VillaMoEVL & EU & \checkmark & 15.8B / 4.3B & 70.3 & 90.3 & 47.1 & 53.9 & 87.5 & 61.9 & 71.3 & 75.4 \\
Qwen3-VL-8B-Instruct~\cite{qwen3vl} & non-EU &  & 8.8B & 63.7 & 78.4 & 43.9 & 46.1 & 68.6 & 66.2 & 70.5 & 57.8 \\
Qwen3-VL-30B-A3B-Instruct~\cite{qwen3vl} & non-EU &  & 31.1B / 3.3B & 62.7 & 81.9 & 39.8 & 44.5 & 75.9 & 60.2 & 67.0 & 55.9 \\
Ministral-3-14B-Instruct~\cite{ministral3} & EU &  & 14.0B & 61.4 & 69.0 & 37.6 & 44.9 & 70.8 & 64.4 & 67.7 & 62.2 \\
InternVL3.5-14B~\cite{internvl35} & non-EU &  & 15.1B & 60.8 & 74.4 & 43.3 & 42.0 & 75.5 & 58.8 & 68.1 & 50.5 \\
gemma-4-26B-A4B~\cite{gemma4} & non-EU &  & 25.8B / 3.8B & 60.7 & 61.0 & 48.8 & 43.3 & 82.6 & 57.0 & 70.2 & 55.1 \\
Ministral-3-8B-Instruct-2512~\cite{ministral3} & EU &  & 8.9B & 60.4 & 67.8 & 33.2 & 43.6 & 69.4 & 64.1 & 68.8 & 59.8 \\
gemma-3-12b-it~\cite{gemma3} & non-EU &  & 12.2B & 53.7 & 51.8 & 30.3 & 41.6 & 68.4 & 53.3 & 66.9 & 50.3 \\
Pixtral-12B~\cite{pixtral} & EU &  & 12.7B & 51.4 & 69.3 & 28.4 & 32.2 & 55.7 & 51.8 & 62.6 & 44.3 \\
Apertus-v1.5-8B~\cite{apertus} & CH & \checkmark & 8.9B & 39.0 & 64.7 & 25.9 & 24.3 & 30.5 & 27.6 & 63.9 & 32.1 \\
Idefics3-8B~\cite{idefics3} & non-EU &  & 8.5B & 35.5 & 36.4 & 8.2 & 25.8 & 48.4 & 38.2 & 50.4 & 17.2 \\
TowerVision-9B~\cite{towervision}\textsuperscript{\dag}\textsuperscript{\S} & EU & \checkmark & 9.7B & 33.1 & 27.9 & 12.0 & 29.8 & 28.9 & 37.4 & 57.5 & 17.9 \\
Velvet2-3B-Vision\textsuperscript{\dag} & EU &  & 4.3B & 29.3 & 52.4 & 0.3 & 16.9 & 8.9 & 34.0 & 49.9 & 22.7 \\
salamandra-7b-vision~\cite{salamandra}\textsuperscript{\dag} & EU & \checkmark & 8.2B & 18.5 & 10.0 & 10.8 & 16.1 & 6.9 & 25.7 & 40.2 & 5.6 \\
\bottomrule
\end{tabular}%
}
\vspace{1mm}
\parbox{\textwidth}{\raggedright\footnotesize AVG is the mean over the 13 tasks; each category is the mean of its tasks (Table~\ref{tab:vlm_mdu_tasks}). \textsuperscript{\dag}Not comparable: too many answers cut by the generation limit (79\% for Velvet2-3B-Vision, 30\% for TowerVision-9B, 22\% for salamandra-7b-vision). \textsuperscript{\S}TowerVision has an 8,192-token context: longer prompts are scored as empty answers. Apertus-v1.5-70B has no MDU run.}
\end{table}

On MDU (Table~\ref{tab:vlm_mdu_15b}) \VillaMoEVL ranks first of the 14 models, with an AVG of 70.3: 6.6 points above Qwen3-VL-8B~\cite{qwen3vl}, 7.6 above Qwen3-VL-30B-A3B, a model twice its size, 8.9 above Ministral-3-14B and 18.9 above Pixtral-12B~\cite{pixtral}. It leads in parsing (90.3, against 81.9 for Qwen3-VL-30B-A3B), translation (75.4, against 62.2 for Ministral-3-14B), information extraction (53.9, against 46.1, with NE Extraction at 67.5 against 44.4), classification (87.5, against 82.6 for gemma-4-26B-A4B) and summarization (71.3, against 70.5). Qwen3-VL-8B leads in question answering, and gemma-4-26B-A4B in layout.

On the general benchmarks (Table~\ref{tab:vlm_board_15b}) \VillaMoEVL is fourth of 15 and first among the European models, ahead of Ministral-3-14B (+0.5), Pixtral-12B (+1.3), Ministral-3-8B (+3.1), Apertus-v1.5-70B (+6.9, a model more than four times larger), Apertus-v1.5-8B (+7.0), Idefics3-8B~\cite{idefics3} (+11.3), TowerVision-9B (+11.6) and both Gemma models~\cite{gemma3,gemma4}. It is close to the leaders on perception and real-world questions (POPE 88.8, SEED-Bench 77.0, RealWorldQA 70.8) and ahead of Qwen3-VL-8B on MMMU (50.7). Qwen3-VL-8B, Qwen3-VL-30B-A3B and InternVL3.5-14B, 6.5 to 8.0 points ahead on the average, lead on scene text and OCR (TextVQA, OCRBench, MTVQA), on charts and on MMStar. On the multilingual benchmarks (Table~\ref{tab:vlm_multi_15b}) it averages 81.2 and is fifth of 14, behind Qwen3-VL-30B-A3B (87.3), InternVL3.5-14B (86.3), Qwen3-VL-8B (86.1) and gemma-4-26B-A4B (82.6); it is the strongest European model of the table, 2.2 points above Pixtral-12B, and its average on the supplementary VQAv2 (72.0) is the highest of the table.

\subsection{Languages}
\label{sec:vlm_eval_lang}

\begin{table}[htbp]
\centering
\small
\setlength{\tabcolsep}{4pt}
\caption{Per-language profile of the two models on the multilingual benchmarks.}
\label{tab:vlm_lang}
\resizebox{\textwidth}{!}{%
\begin{tabular}{RlSlSrSrSrSrSrSrSrSr}
\toprule
&  & \multicolumn{6}{c}{\textbf{MEVBench}} & \multicolumn{2}{c}{\textbf{Supplementary}} \\
\cmidrule(lr){3-8}\cmidrule(lr){9-10}
\textbf{Model} & \textbf{Language} & \textbf{Avg} & \textbf{AI2D} & \textbf{MMBench} & \textbf{MME} & \textbf{POPE} & \textbf{ScienceQA} & \textbf{RWQA} & \textbf{VQAv2} \\
\midrule

\multirow{5}{*}{\VillaDenseVL} & English & 71.3 & 63.7 & 76.8 & 1593 & 83.4 & 75.7 & 59.3 & 73.1 \\
& Italian & 70.7 & 60.0 & 76.1 & 1715 & 81.6 & 74.5 & 51.9 & 65.0 \\
& German & 70.6 & 59.6 & 75.4 & 1754 & 82.0 & 73.4 & 53.3 & 61.5 \\
& Spanish & 72.0 & 61.0 & 74.9 & 1798 & 84.7 & 75.2 & 49.3 & 65.5 \\
& French & 71.0 & 61.2 & 76.0 & 1737 & 83.4 & 72.6 & 57.5 & 66.5 \\

\midrule
\multirow{5}{*}{\VillaMoEVL} & English & 82.6 & 77.8 & 84.8 & 2153 & 87.4 & 86.2 & 63.9 & 77.1 \\
& Italian & 81.0 & 76.8 & 84.9 & 2023 & 87.2 & 83.8 & 55.6 & 67.8 \\
& German & 79.8 & 75.0 & 84.0 & 2057 & 82.5 & 84.2 & 66.1 & 72.5 \\
& Spanish & 81.9 & 76.7 & 85.2 & 2108 & 88.2 & 84.0 & 59.7 & 70.1 \\
& French & 80.8 & 75.9 & 85.0 & 2027 & 86.5 & 84.4 & 68.2 & 72.7 \\
\bottomrule
\end{tabular}%
}
\end{table}

The five languages are close for both models (Table~\ref{tab:vlm_lang}): on the MEVBench average they are within 1.4 points for \VillaDenseVL, where Spanish is highest (72.0), and 2.8 for \VillaMoEVL, where English leads (82.6) and German is lowest (79.8). On the multiple-choice MMBench the languages are within 1.9 points for the dense model and 1.2 for the MoE. On the supplementary columns English leads mainly on the open-ended VQAv2 answers, and on RealWorldQA for \VillaDenseVL (for \VillaMoEVL, French and German score higher).

\subsection{Scores on every MDU task}
\label{sec:vlm_eval_tasks}

Tables~\ref{tab:vlm_mdu_groups_2b} and~\ref{tab:vlm_mdu_groups_15b} give the score of every model on each of the 13 MDU tasks.

\begin{table}[t]
\centering
\small
\setlength{\tabcolsep}{3.5pt}
\caption{Scores on every MDU task, size class of \VillaDenseVL.}
\label{tab:vlm_mdu_groups_2b}
\resizebox{\textwidth}{!}{%
\begin{tabular}{lrrrrrrrrr}
\toprule
\textbf{Task} & \rotatebox{75}{\VillaDenseVL} & \rotatebox{75}{Ministral-3-3B} & \rotatebox{75}{Qwen3.5-2B} & \rotatebox{75}{InternVL3.5-2B} & \rotatebox{75}{gemma-4-E2B} & \rotatebox{75}{Velvet2-3B-Vision \textsuperscript{\dag}} & \rotatebox{75}{EuroVLM-1.7B} & \rotatebox{75}{TowerVision-2B \textsuperscript{\dag}\textsuperscript{\S}} & \rotatebox{75}{SmolVLM2-2.2B \textsuperscript{\dag}} \\
\midrule
\multicolumn{10}{l}{\emph{Parsing}} \\
Text Extraction & 88.9 & 59.4 & 72.5 & 68.6 & 56.8 & 51.2 & 15.0 & 14.4 & 21.3 \\
Markdown Extraction & 86.1 & 62.2 & 78.6 & 69.9 & 58.0 & 53.5 & 9.1 & 11.4 & 27.8 \\
\multicolumn{10}{l}{\emph{Layout}} \\
Layout Extraction & 36.7 & 32.2 & 22.9 & 25.2 & 28.3 & 0.3 & 0.2 & 4.4 & 1.4 \\
\multicolumn{10}{l}{\emph{Information extraction}} \\
NE Extraction & 62.6 & 36.3 & 29.1 & 24.4 & 30.1 & 5.2 & 6.0 & 7.4 & 8.2 \\
Passage Extraction & 36.7 & 44.7 & 48.5 & 40.6 & 40.7 & 28.6 & 34.2 & 32.3 & 28.3 \\
\multicolumn{10}{l}{\emph{Classification}} \\
Type Classification & 82.5 & 67.9 & 52.7 & 58.9 & 59.7 & 7.9 & 10.4 & 11.0 & 11.4 \\
Domain Classification & 85.3 & 67.3 & 64.3 & 59.5 & 60.0 & 9.9 & 14.6 & 13.7 & 11.2 \\
\multicolumn{10}{l}{\emph{QA}} \\
QA & 57.9 & 59.2 & 61.0 & 51.7 & 50.0 & 39.1 & 45.9 & 32.5 & 40.1 \\
Table QA & 58.6 & 69.9 & 66.3 & 60.5 & 56.5 & 29.3 & 40.0 & 34.1 & 28.0 \\
Figure QA & 48.5 & 57.4 & 58.6 & 47.0 & 49.3 & 33.7 & 37.9 & 30.1 & 29.1 \\
\multicolumn{10}{l}{\emph{Summarization}} \\
Summarization & 52.6 & 50.9 & 48.4 & 47.0 & 44.1 & 35.7 & 34.6 & 28.3 & 23.4 \\
Conditional Summ. & 80.4 & 84.7 & 73.8 & 76.4 & 90.5 & 64.0 & 68.0 & 76.2 & 60.1 \\
\multicolumn{10}{l}{\emph{Translation}} \\
Translation & 62.6 & 55.3 & 43.5 & 40.0 & 34.3 & 22.7 & 15.3 & 12.1 & 8.9 \\
\midrule
AVG & 64.6 & 57.5 & 55.4 & 51.5 & 50.6 & 29.3 & 25.5 & 23.7 & 23.0 \\
\bottomrule
\end{tabular}%
}
\vspace{1mm}
\parbox{\textwidth}{\raggedright\footnotesize \textsuperscript{\dag}\textsuperscript{\S} As in Table~\ref{tab:vlm_mdu_2b}.}
\end{table}

\begin{table}%
\centering
\small
\setlength{\tabcolsep}{3.5pt}
\caption{Scores on every MDU task, size class of \VillaMoEVL.}
\label{tab:vlm_mdu_groups_15b}
\resizebox{\textwidth}{!}{%
\begin{tabular}{lrrrrrrrrrrrrrr}
\toprule
\textbf{Task} & \rotatebox{75}{\VillaMoEVL} & \rotatebox{75}{Qwen3-VL-8B} & \rotatebox{75}{Qwen3-VL-30B-A3B} & \rotatebox{75}{Ministral-3-14B} & \rotatebox{75}{InternVL3.5-14B} & \rotatebox{75}{gemma-4-26B-A4B} & \rotatebox{75}{Ministral-3-8B} & \rotatebox{75}{gemma-3-12b-it} & \rotatebox{75}{Pixtral-12B} & \rotatebox{75}{Apertus-v1.5-8B} & \rotatebox{75}{Idefics3-8B} & \rotatebox{75}{TowerVision-9B \textsuperscript{\dag}\textsuperscript{\S}} & \rotatebox{75}{Velvet2-3B-Vision \textsuperscript{\dag}} & \rotatebox{75}{salamandra-7b-vision \textsuperscript{\dag}} \\
\midrule
\multicolumn{15}{l}{\emph{Parsing}} \\
Text Extraction & 92.2 & 74.3 & 80.0 & 66.3 & 72.5 & 62.7 & 64.9 & 62.0 & 67.1 & 64.3 & 31.6 & 22.8 & 51.2 & 9.8 \\
Markdown Extraction & 88.4 & 82.5 & 83.8 & 71.6 & 76.2 & 59.4 & 70.7 & 41.7 & 71.6 & 65.1 & 41.2 & 33.0 & 53.5 & 10.3 \\
\multicolumn{15}{l}{\emph{Layout}} \\
Layout Extraction & 47.1 & 43.9 & 39.8 & 37.6 & 43.3 & 48.8 & 33.2 & 30.3 & 28.4 & 25.9 & 8.2 & 12.0 & 0.3 & 10.8 \\
\multicolumn{15}{l}{\emph{Information extraction}} \\
NE Extraction & 67.5 & 41.1 & 43.3 & 43.6 & 39.2 & 44.4 & 40.6 & 39.2 & 28.0 & 18.3 & 19.4 & 21.6 & 5.2 & 4.0 \\
Passage Extraction & 40.3 & 51.1 & 45.7 & 46.2 & 44.7 & 42.1 & 46.5 & 44.0 & 36.4 & 30.2 & 32.2 & 37.9 & 28.6 & 28.2 \\
\multicolumn{15}{l}{\emph{Classification}} \\
Type Classification & 86.0 & 66.5 & 74.3 & 66.3 & 75.8 & 80.8 & 65.6 & 61.8 & 54.3 & 28.6 & 42.8 & 23.3 & 7.9 & 5.0 \\
Domain Classification & 89.0 & 70.8 & 77.4 & 75.2 & 75.3 & 84.4 & 73.3 & 75.0 & 57.1 & 32.5 & 54.1 & 34.5 & 9.9 & 8.7 \\
\multicolumn{15}{l}{\emph{QA}} \\
QA & 64.5 & 64.7 & 57.9 & 61.0 & 61.0 & 54.1 & 61.3 & 49.3 & 54.4 & 27.0 & 47.9 & 40.4 & 39.1 & 28.9 \\
Table QA & 65.8 & 71.5 & 64.0 & 73.0 & 63.8 & 61.1 & 72.3 & 58.6 & 55.5 & 30.8 & 32.3 & 37.7 & 29.3 & 23.2 \\
Figure QA & 55.5 & 62.4 & 58.8 & 59.2 & 51.5 & 55.7 & 58.9 & 51.9 & 45.6 & 25.1 & 34.3 & 34.2 & 33.7 & 25.0 \\
\multicolumn{15}{l}{\emph{Summarization}} \\
Summarization & 58.6 & 53.1 & 50.5 & 51.5 & 50.6 & 50.0 & 52.6 & 42.9 & 48.0 & 41.8 & 29.2 & 34.1 & 35.7 & 15.3 \\
Conditional Summ. & 84.0 & 87.8 & 83.6 & 83.9 & 85.6 & 90.4 & 85.1 & 90.8 & 77.2 & 85.9 & 71.6 & 80.9 & 64.0 & 65.0 \\
\multicolumn{15}{l}{\emph{Translation}} \\
Translation & 75.4 & 57.8 & 55.9 & 62.2 & 50.5 & 55.1 & 59.8 & 50.3 & 44.3 & 32.1 & 17.2 & 17.9 & 22.7 & 5.6 \\
\midrule
AVG & 70.3 & 63.7 & 62.7 & 61.4 & 60.8 & 60.7 & 60.4 & 53.7 & 51.4 & 39.0 & 35.5 & 33.1 & 29.3 & 18.5 \\
\bottomrule
\end{tabular}%
}
\vspace{1mm}
\parbox{\textwidth}{\raggedright\footnotesize \textsuperscript{\dag}\textsuperscript{\S} As in Table~\ref{tab:vlm_mdu_15b}.}
\end{table}

\subsection{Known limitations}
\label{sec:vlm_limitations}

\begin{itemize}
    \item \textbf{Scene text and charts.} Both models trail the strongest models of their size on reading text in natural photos (TextVQA, OCRBench, MTVQA) and on chart questions. For \VillaDenseVL, TextVQA (57.5) is about 20 points below the best 2B models.
    \item \textbf{Multi-step reasoning.} MMMU and MMStar stay well below the leaders: the mixture has little college-level STEM data and few multimodal reasoning traces beyond the Nemotron subsets.
    \item \textbf{Questions over tables and figures, and passage extraction,} are the MDU tasks where both models trail the strongest models of their size.
\end{itemize}

\chapter{Conclusion}
\label{cha:conclusion}

We presented \VillaFamily, a family of two language models trained from scratch for English, French, German, Italian and Spanish, together with their tokenizer, their training recipe and their vision-language extensions. \VillaDenseFinal and \VillaMoEFinal share the same data and the same training stages, and differ mainly in size and architecture.

\VillaMoEBase comes within 0.3 points of Apertus-v1.5-70B-Base on our base-model suite, and \VillaMoEFinal has the highest non-English average among the European instruction-tuned models we compare. Second, reinforcement learning with verifiable rewards accounts for most of the post-training gain in mathematics, with 17.6 points for \VillaDenseFinal and 8.6 for \VillaMoEFinal over the DPO checkpoints. Third, training the vision-language models mainly on document transcription and document tasks pays off where it was meant to: both rank first in their size classes on MDU, although they are not the strongest on general visual benchmarks.

Despite the promising results, there remains clear room for improvement in some areas. Training on sequences of up to 128k tokens did not give reliable use of the whole window: on RULER, \VillaMoEBase stays above the reference threshold only up to 16k tokens, and \VillaDenseBase does not reach it at 4k. The vision-language models are weaker on scene text, charts and multi-step reasoning. 

Our next steps follow from these results. Preference tuning and reinforcement learning currently cover only the non-thinking mode; we plan to extend them to the thinking mode and to release thinking versions of both models. We will also extend the identity filter of the fine-tuning data to the reasoning traces, and rebalance the tool-calling data so that the models answer directly when no tool is needed. We hope that the models and the recipe documented here will be a useful basis for others who build open language models for European languages and want to run them on their own hardware.

\chapter*{Acknowledgments}
\addcontentsline{toc}{chapter}{Acknowledgments}
This work is part of the Villanova project, financed by IPCEI-CIS, Prog. n. SA. 102519 -- CUP B29J24000850005.

\chapter*{Contributors}
\addcontentsline{toc}{chapter}{Contributors}

\begingroup
\setlength{\parindent}{0pt}
\setlength{\parskip}{1.2em}
\raggedright

\textbf{Project Villanova - Villanova2}

\textbf{Models:} Stefano~Simonazzi\textsuperscript{*,1}, Luca~Tedeschini\textsuperscript{*,1}, Kamyar~Zeinalipour\textsuperscript{*,2,3}, Giuseppe~Curci\textsuperscript{*,4}, Matteo~Gabburo\textsuperscript{*,5}

\textbf{Data:} Daniela~Baiamonte\textsuperscript{*,1}, Anna~Murolo\textsuperscript{1},
Caterina~Zapparoli\textsuperscript{1},
Elena~Fano\textsuperscript{1},
Elisavet~Soumaka\textsuperscript{1},
Fabrizio~Esposito\textsuperscript{1},
Giovanni~Maggiali\textsuperscript{1},
Lydia~Stoyanova\textsuperscript{1},
Manuel~Garcia~Arriola\textsuperscript{1},
Mirko~Bagni\textsuperscript{1},
Nataliia~Kalugina\textsuperscript{1},
Raffaella~Tornincasa\textsuperscript{1},
Samantha~Scorpioni\textsuperscript{1},
Sean~Cesare~Lazzeri\textsuperscript{3},
Silvia~Arruzzolo\textsuperscript{1},
Silvia~Gardini\textsuperscript{1},
Simona~Bisi\textsuperscript{1},
Stefania~Caprara\textsuperscript{1},
Stefania~Gentile\textsuperscript{1},
Veronica~Di~Marco\textsuperscript{1},
Veronica~Villa\textsuperscript{1}

\textbf{Leads:} Andrea~Zugarini\textsuperscript{*,1}

\vfill
\textsuperscript{*}Core contributor
\\
\textbf{Affiliations:}
\textsuperscript{1}Villanova.ai,
\textsuperscript{2}University of Siena,
\textsuperscript{3}Yukai!,
\textsuperscript{4}Okkam,
\textsuperscript{5}Aithlas

\par
\endgroup

\bibliographystyle{unsrtnat}  
\bibliography{references}

\appendix

\chapter{Tokenizer details}
\label{app:tokenizer}

\paragraph{Design.} \VillanovaTokenizer is a BPE tokenizer with Llama-3 pre-tokenization rules analogous to Llama-3.
These rules isolate English clitics and suffixes (e.g., \texttt{'s}, \texttt{'re}, \texttt{'ve}) as distinct morphological units; group at most three consecutive digits, trading the compression of common numeric data (years, dates, small values) against the mathematical generalization that short digit blocks encourage, since large integers are never memorized as opaque tokens; and isolate punctuation and special characters while preserving line breaks and code indentation.

\paragraph{Data mixture.} The corpus covers 49 languages, including 14 programming languages, and mirrors the LLM pre-training distribution: English dominates at $\sim$44\% and the five core languages account for almost 83\%, with Python the most represented programming language at $\sim$2.2\%. About 127\,GB of text was drawn from FineWeb and FinePDFs (English), FineWeb-2 (Italian, Spanish, French, German, 20 additional Latin-script and 10 non-Latin-script languages), and Stack-Edu (C, C++, C\#, Java, JavaScript, Markdown, PHP, Python, Ruby, Rust, Shell, SQL, Swift, TypeScript).

\paragraph{Training.} The tokenizer was trained with the Hugging Face tokenizer library, streaming the corpus with a single-pass iterator, and initialized from the Llama-3.2-3B tokenizer configuration to ensure structural compatibility with modern transformer implementations. Per-language data was stored in row-formatted \texttt{.txt} files and streamed in batches of 1M examples to bound RAM usage. Training ran on a single node with 112 physical CPUs and 2TB of RAM, completing in about 2 hours. The full configuration and training specifications are summarized in Table~\ref{tab:tokenizer_config}.

\begin{table}[t]
\centering
\small
\caption{Configuration and training specifications of \VillanovaTokenizer.}
\label{tab:tokenizer_config}
\begin{tabular}{ll}
\toprule
\textbf{Parameter} & \textbf{Value} \\
\midrule
Algorithm & Byte-Pair Encoding (BPE) \\
Pre-tokenization & Llama-3 rules \\
Vocabulary size & 130,816 \\
Max token length & 128 \\
Min frequency & 8 \\
\midrule
Training library & Hugging Face tokenizer library \\
Training corpus & $\sim$127\,GB, 49 languages \\
Hardware & 112 CPUs, 2TB RAM \\
Training time & $\sim$2 hours \\
\bottomrule
\end{tabular}
\end{table}

\paragraph{Evaluation.} We assess linguistic efficiency via \emph{fertility}, the average number of tokens per word (TPW), across 27 corpora deliberately spanning the five core languages, 12 additional Latin-script languages, five non-Latin scripts (Japanese, Mandarin, Russian, Arabic, Greek), and code. Baselines include general-purpose tokenizers (GPT-OSS-20b~\cite{gpt_oss}, EuroLLM~\cite{eurollm}, Salamandra~\cite{salamandra}, Qwen~\cite{qwen3technicalreport}, DeepSeek~\cite{deepseekv2}, Mistral~\cite{mistral7b}) and language-specific ones (GPT-2~\cite{gpt2}, OLMo~\cite{olmo2}, Llama~3.2~\cite{grattafiori2024llama}, MinervaE~\cite{MinervaE-20B-A3B2026}, Codestral~\cite{codestral}).

\begin{figure}
    \centering
    \includegraphics[width=0.48\linewidth]{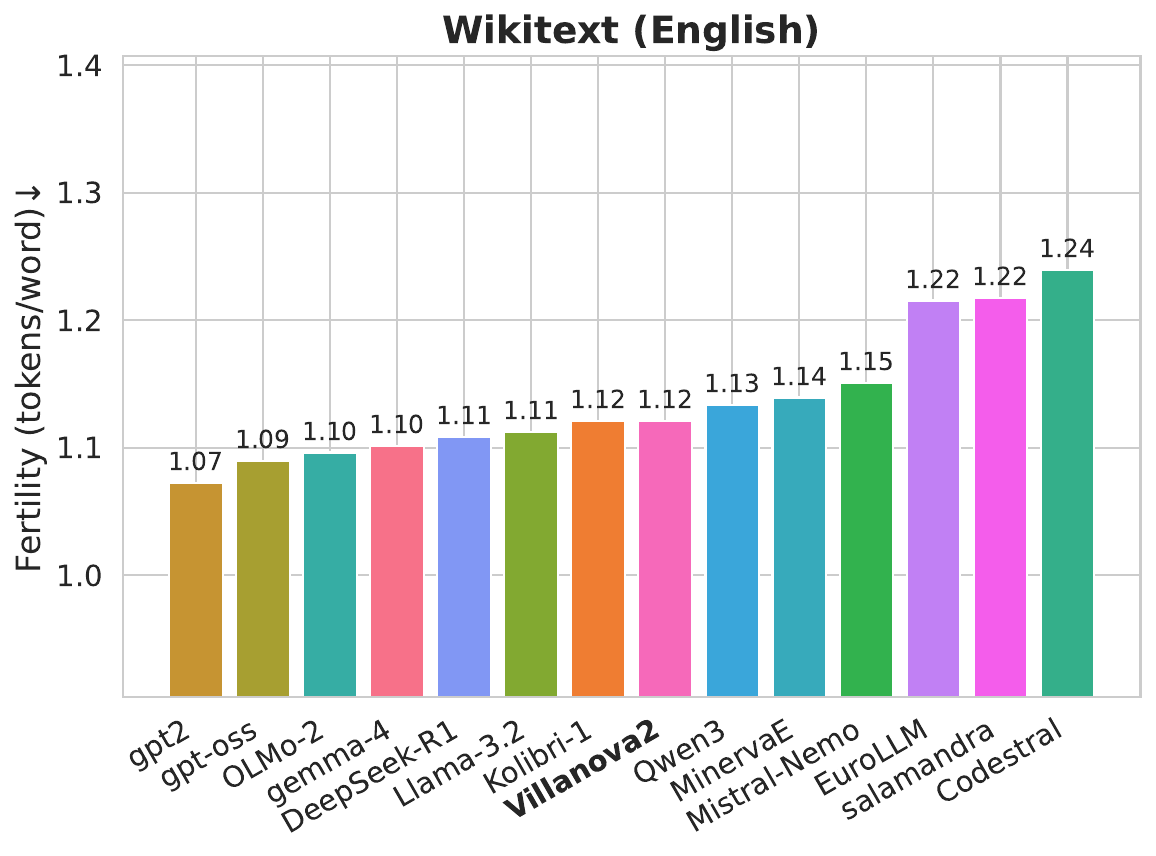}
    \includegraphics[width=0.48\linewidth]{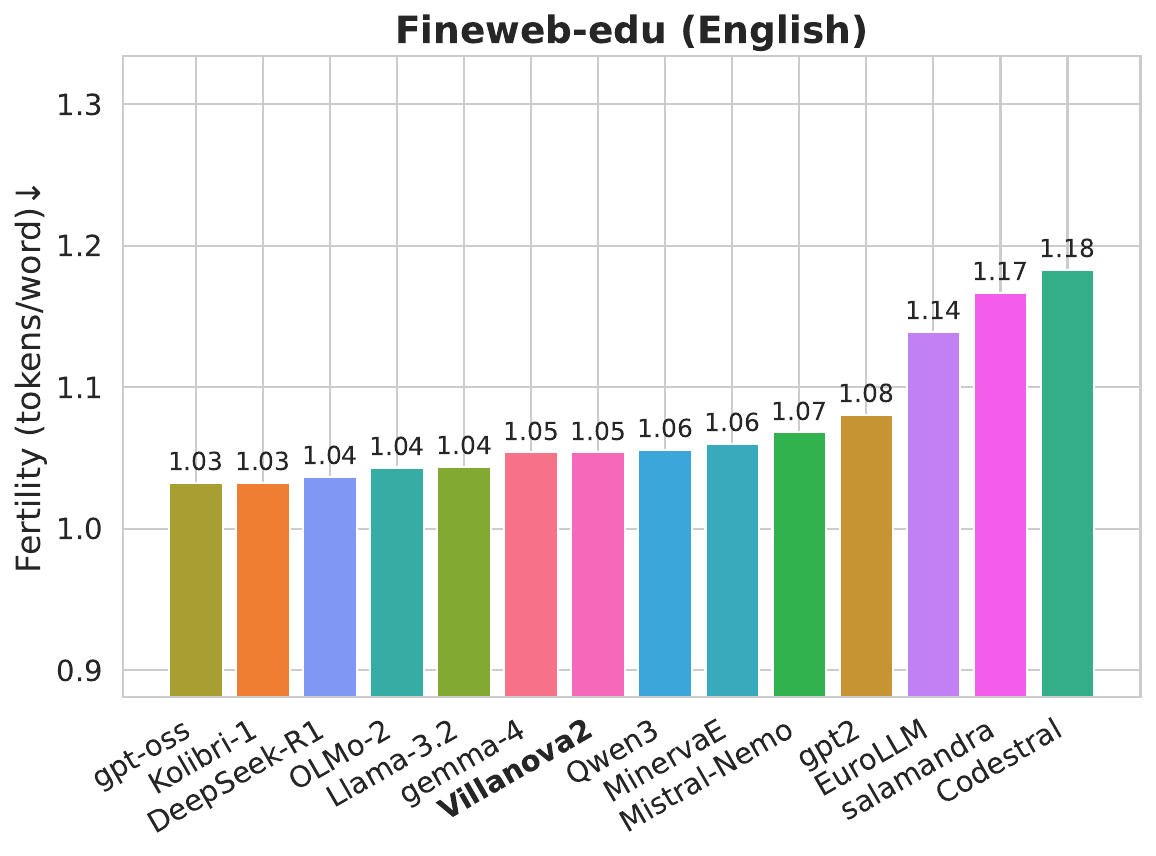}
    \caption{Tokenizer fertility (tokens/word) on English Wikitext and
FineWeb-Edu. \VillanovaTokenizer is on par with English-centric tokenizers.}
    \label{fig:tok_eng}
\end{figure}

\begin{figure}
    \centering
    \includegraphics[width=0.48\linewidth]{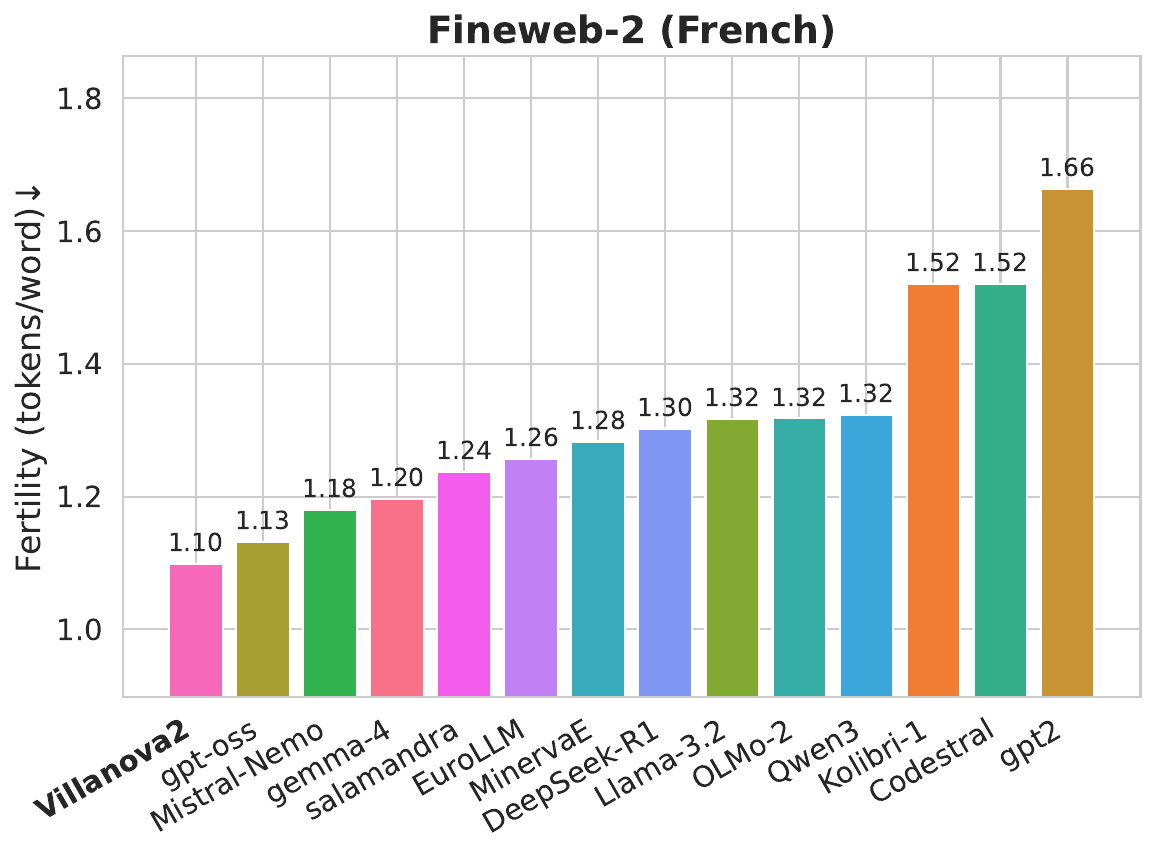}
    \includegraphics[width=0.48\linewidth]{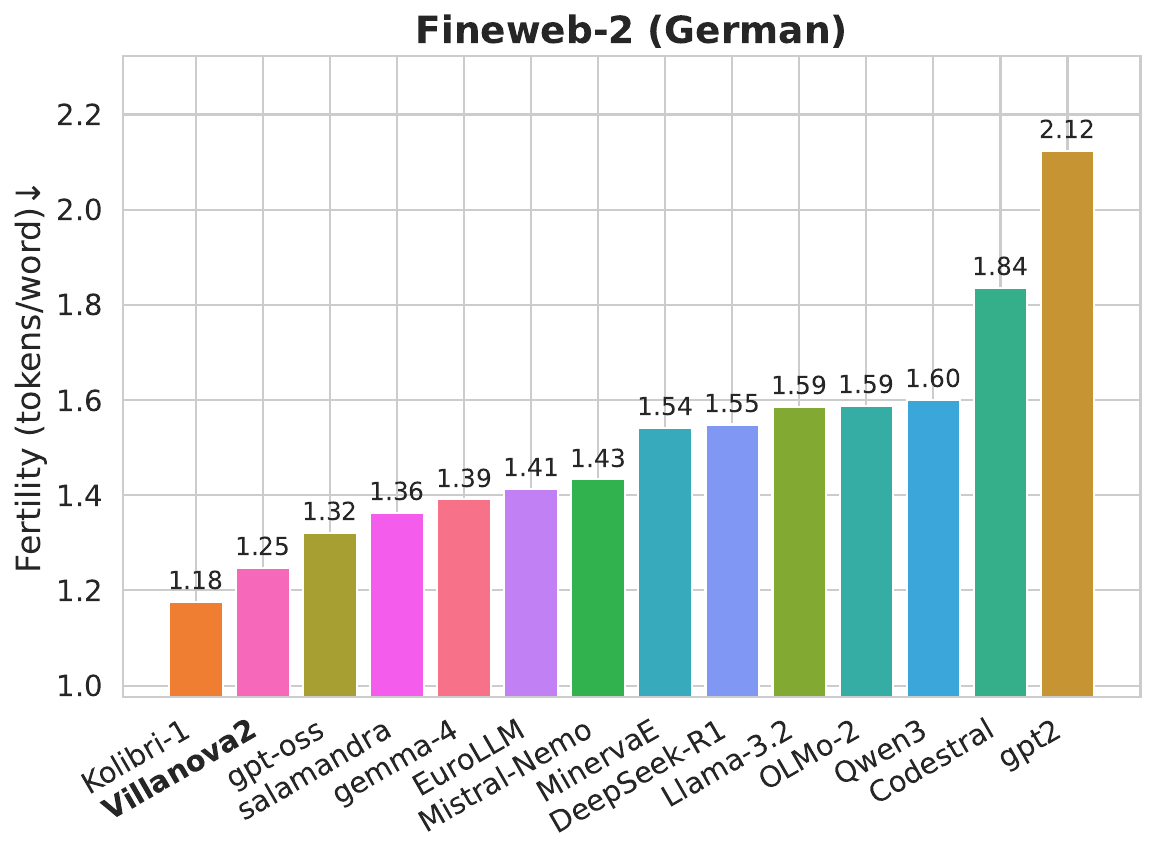}
    \includegraphics[width=0.48\linewidth]{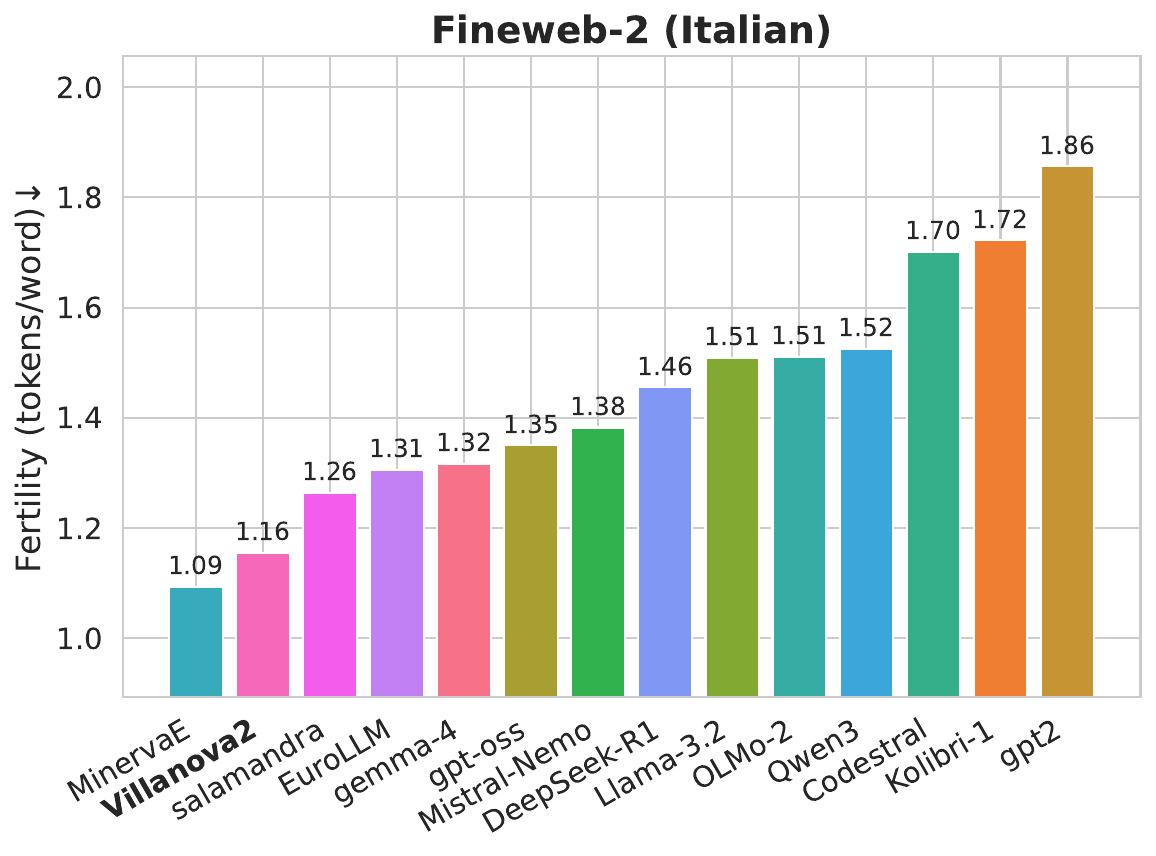}
    \includegraphics[width=0.48\linewidth]{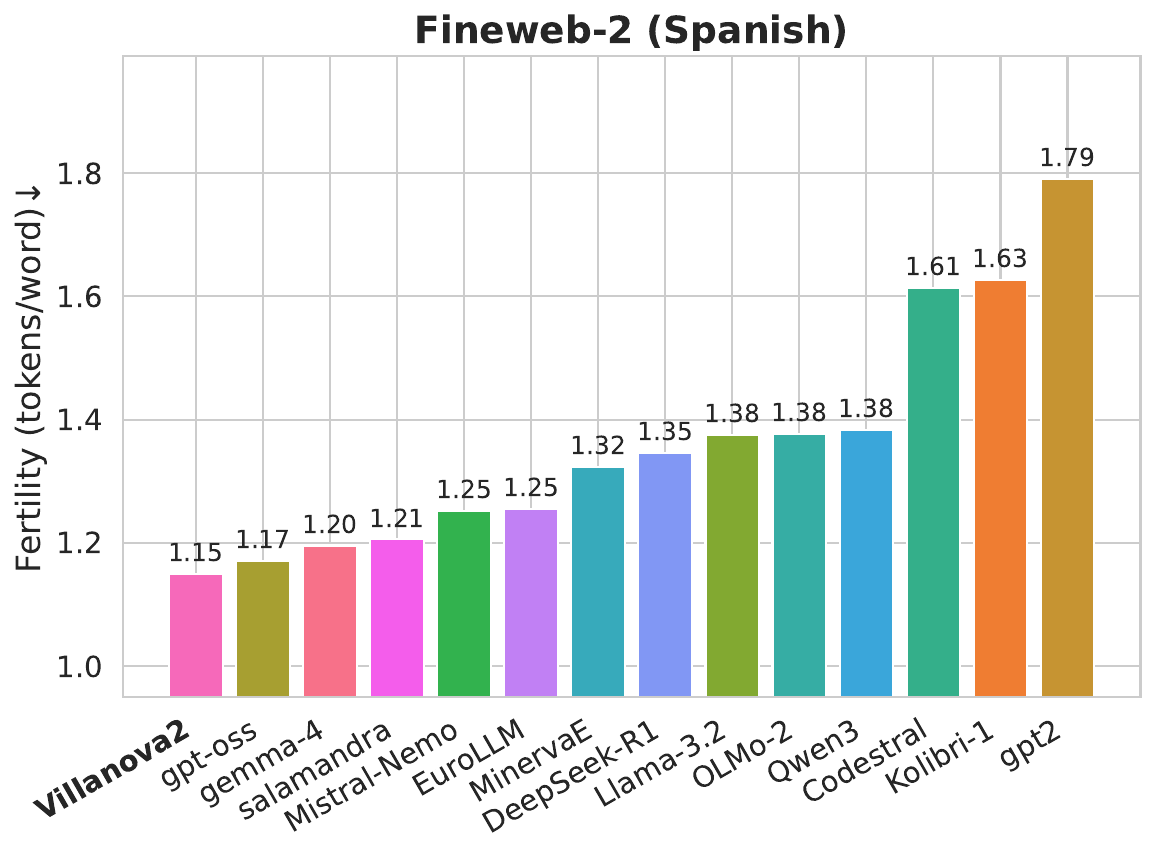}
    \caption{Tokenizer fertility (tokens/word, $\downarrow$) on the FineWeb-2 French, German,
Italian and Spanish subsets. \VillanovaTokenizer has the lowest fertility in Spanish and French, and the second lowest in Italian, after MinervaE, and in German, after the English--German-only Kolibri-1.}
    \label{fig:tok_big4}
\end{figure}

\begin{figure}
    \centering
    \includegraphics[width=0.32\linewidth]{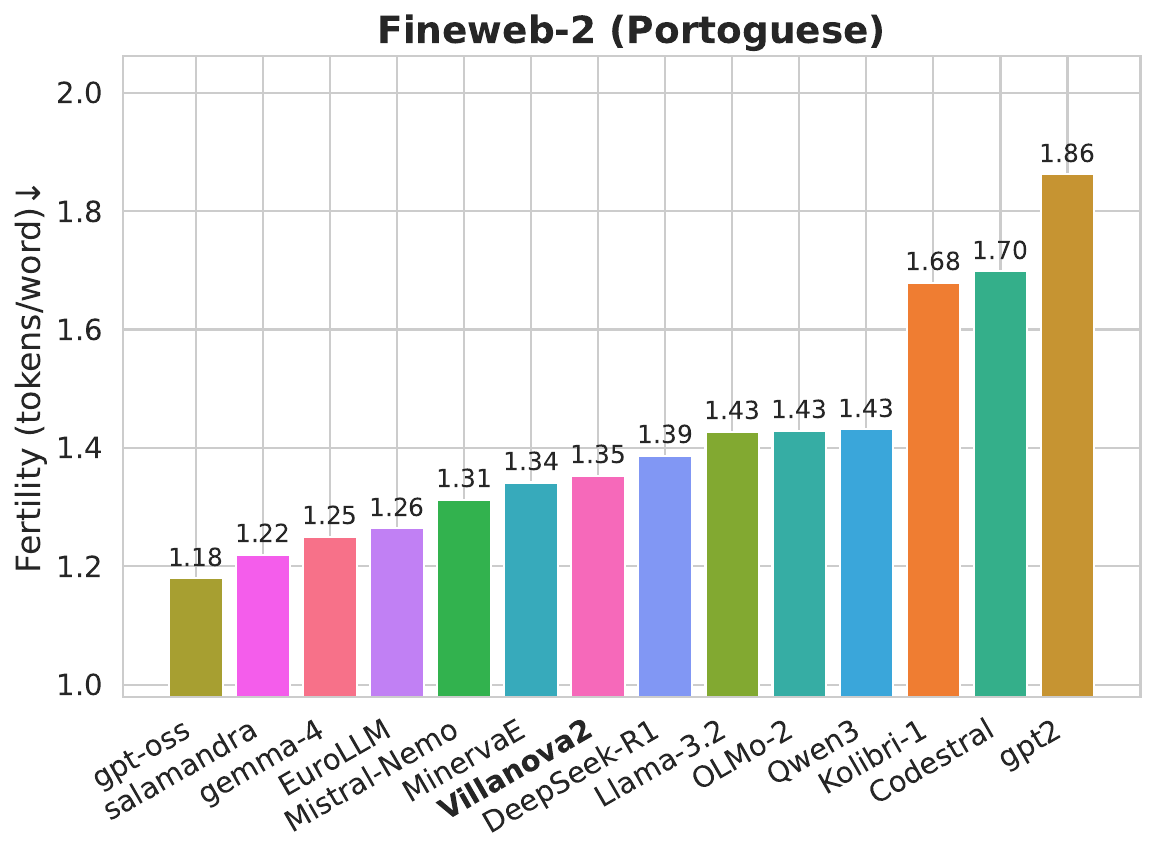}
    \includegraphics[width=0.32\linewidth]{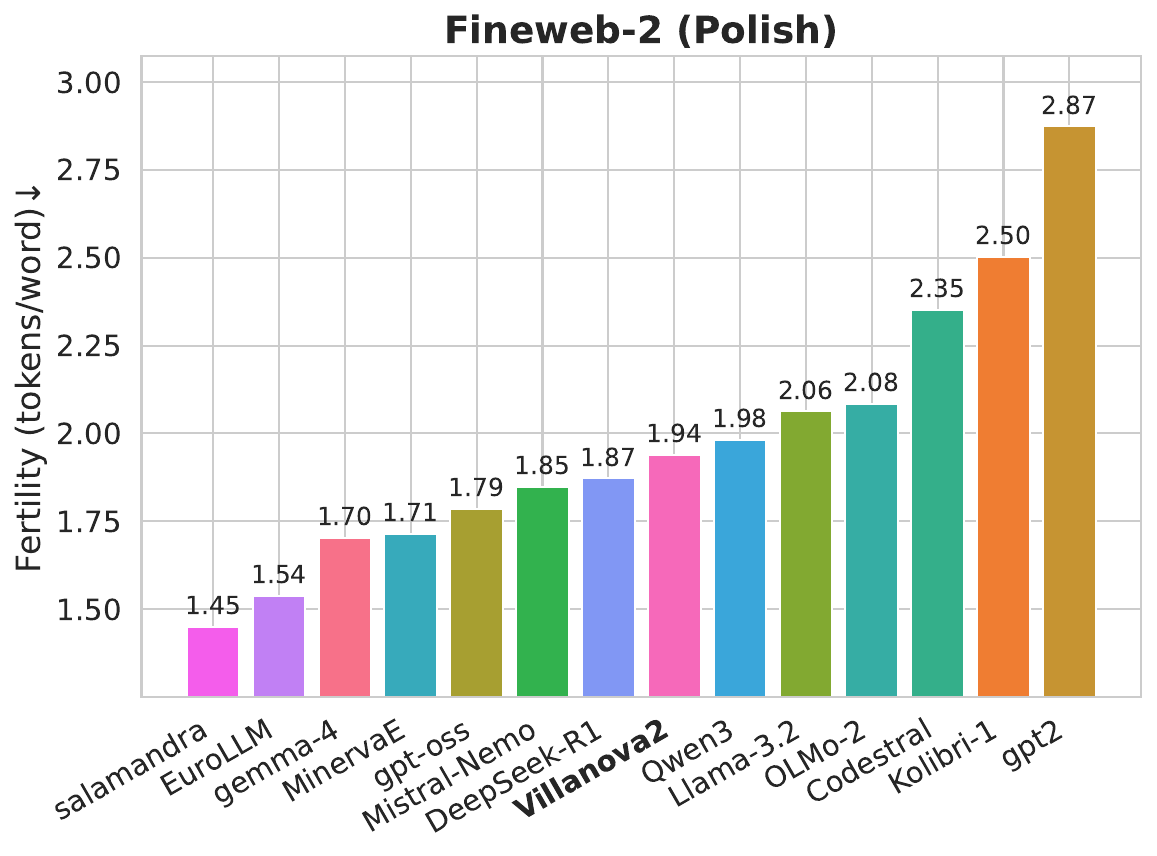}
    \includegraphics[width=0.32\linewidth]{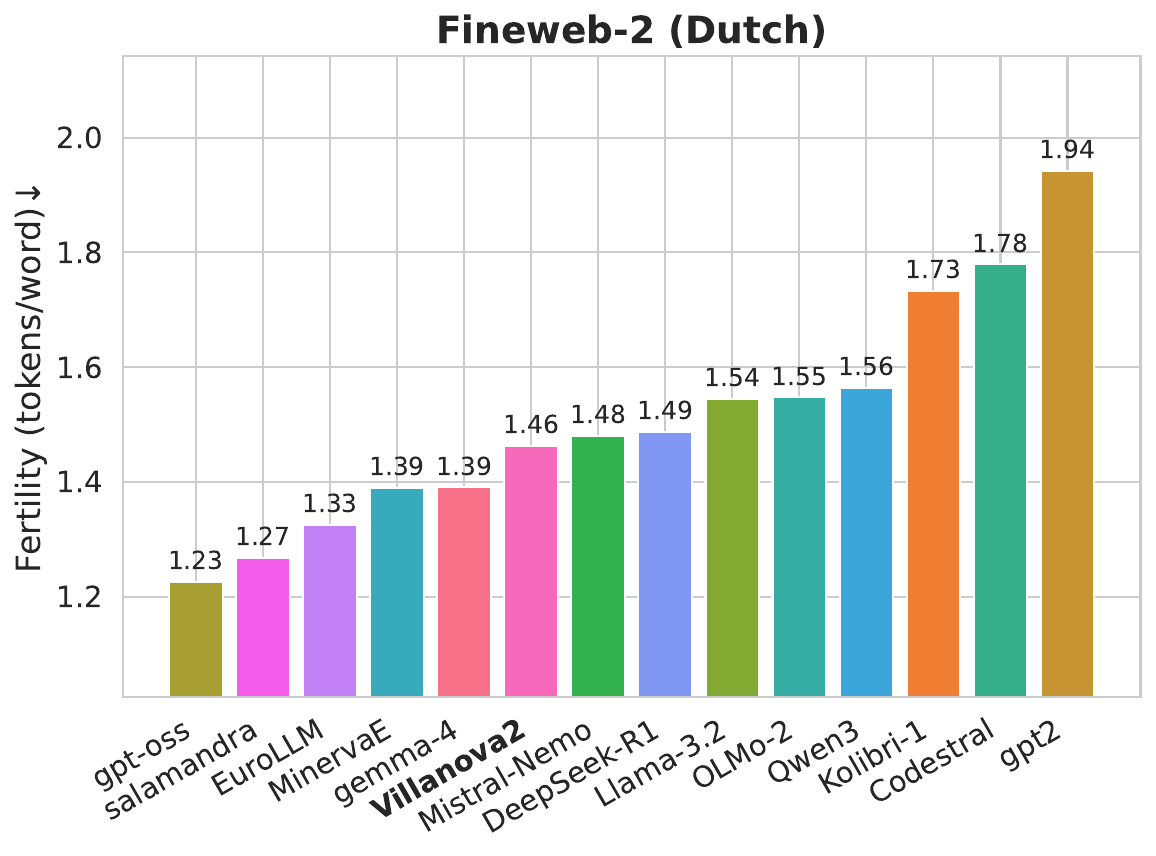}
    \includegraphics[width=0.32\linewidth]{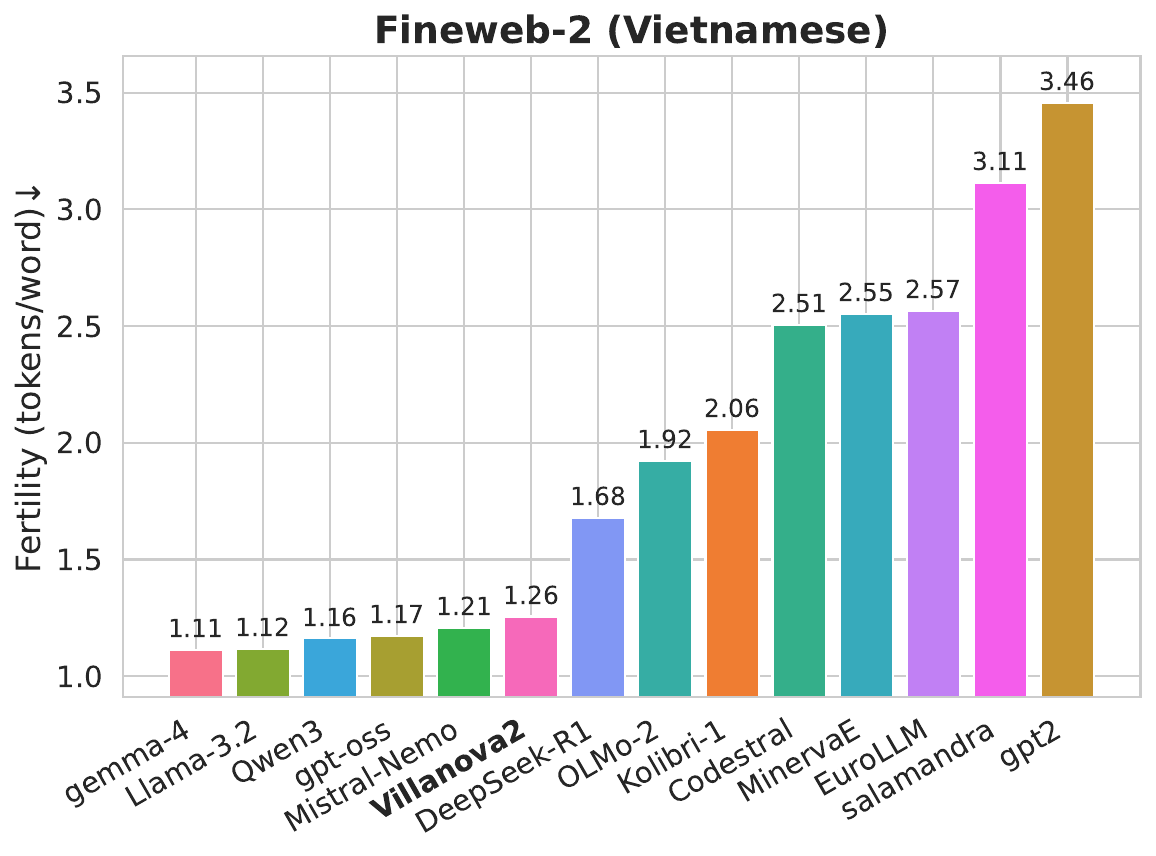}
    \includegraphics[width=0.32\linewidth]{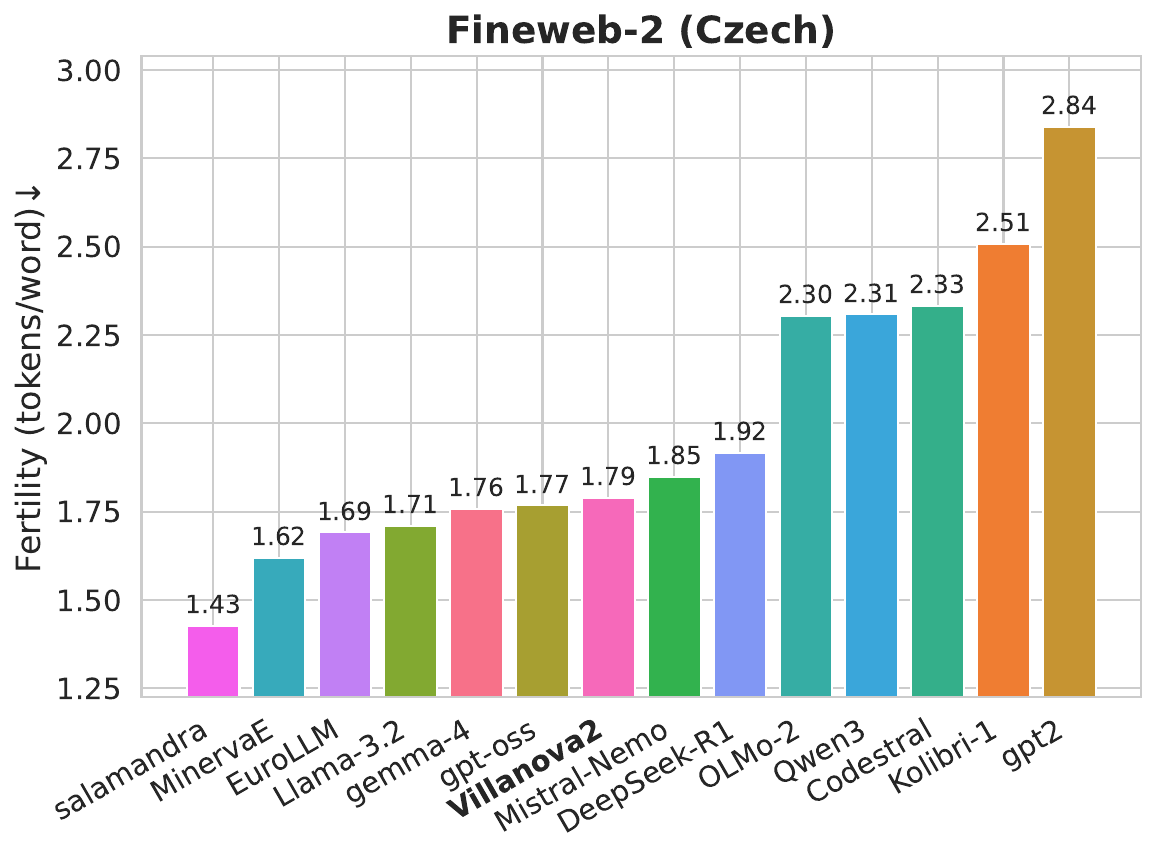}
    \includegraphics[width=0.32\linewidth]{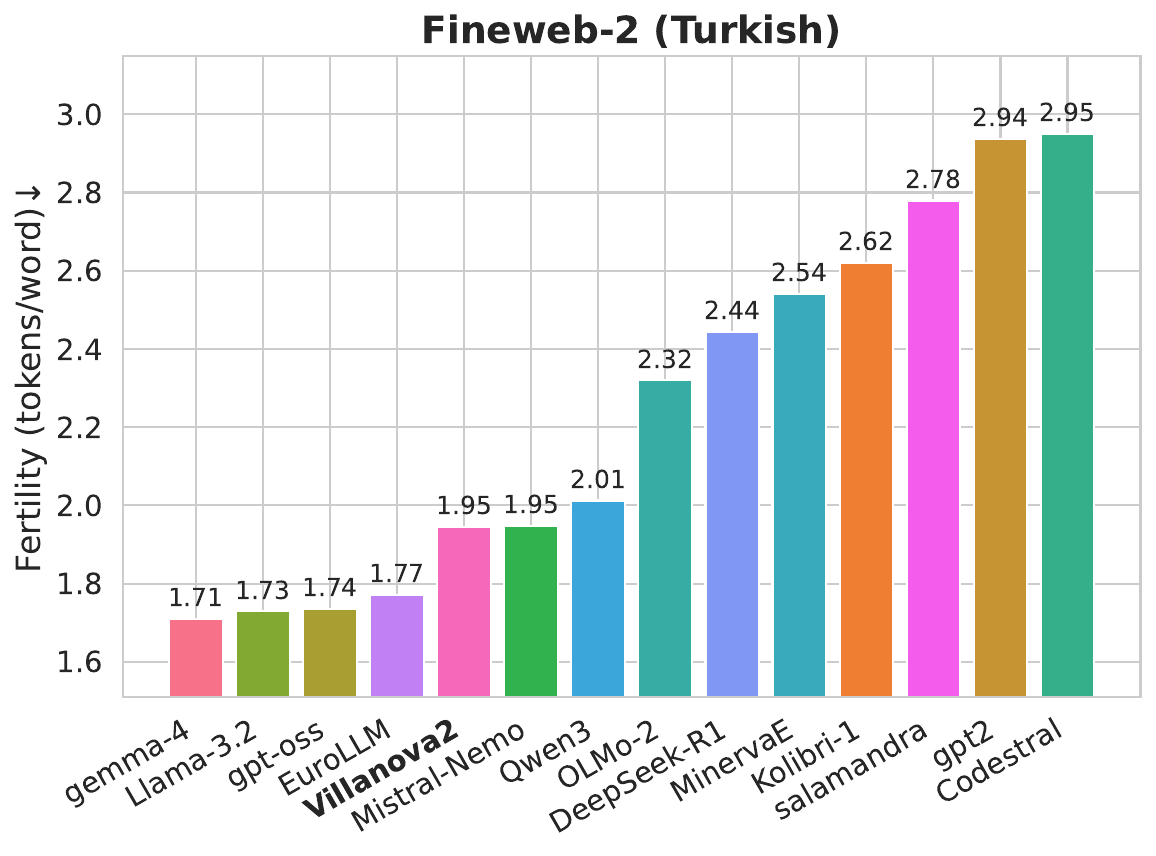}
    \includegraphics[width=0.32\linewidth]{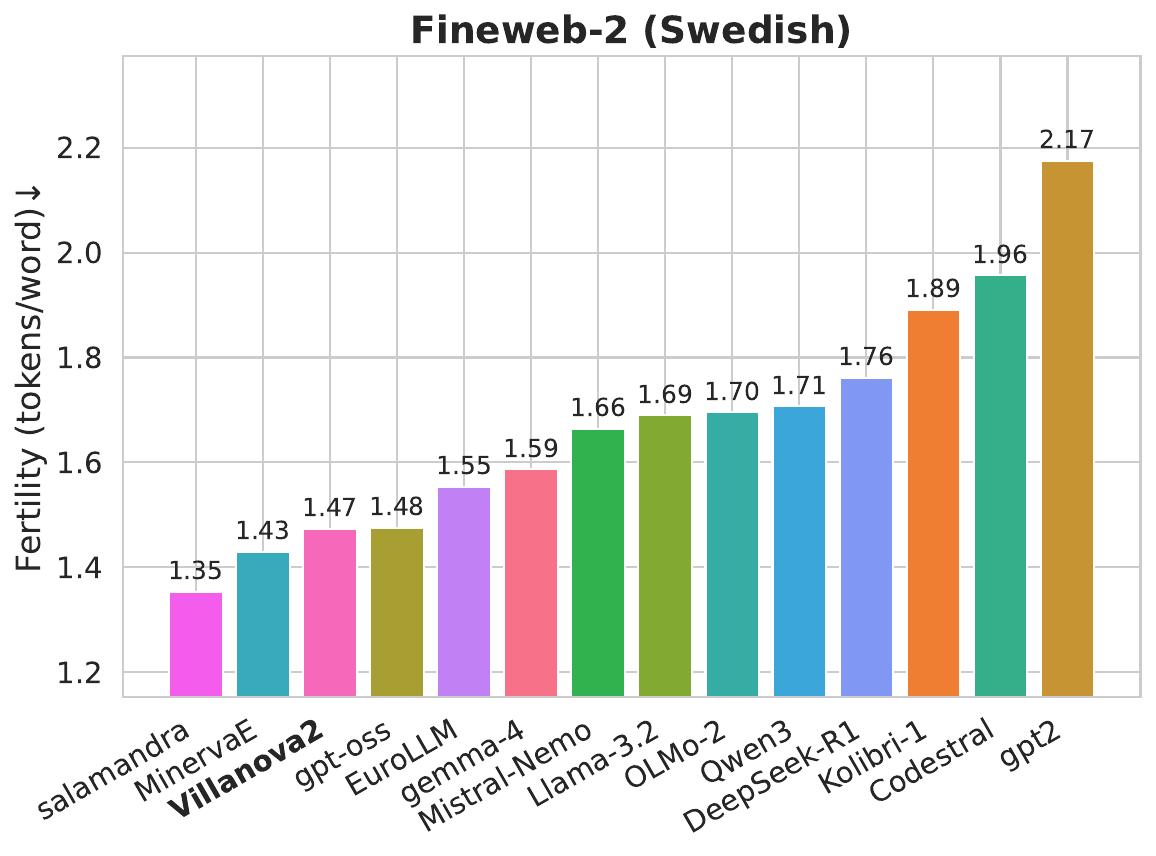}
    \includegraphics[width=0.32\linewidth]{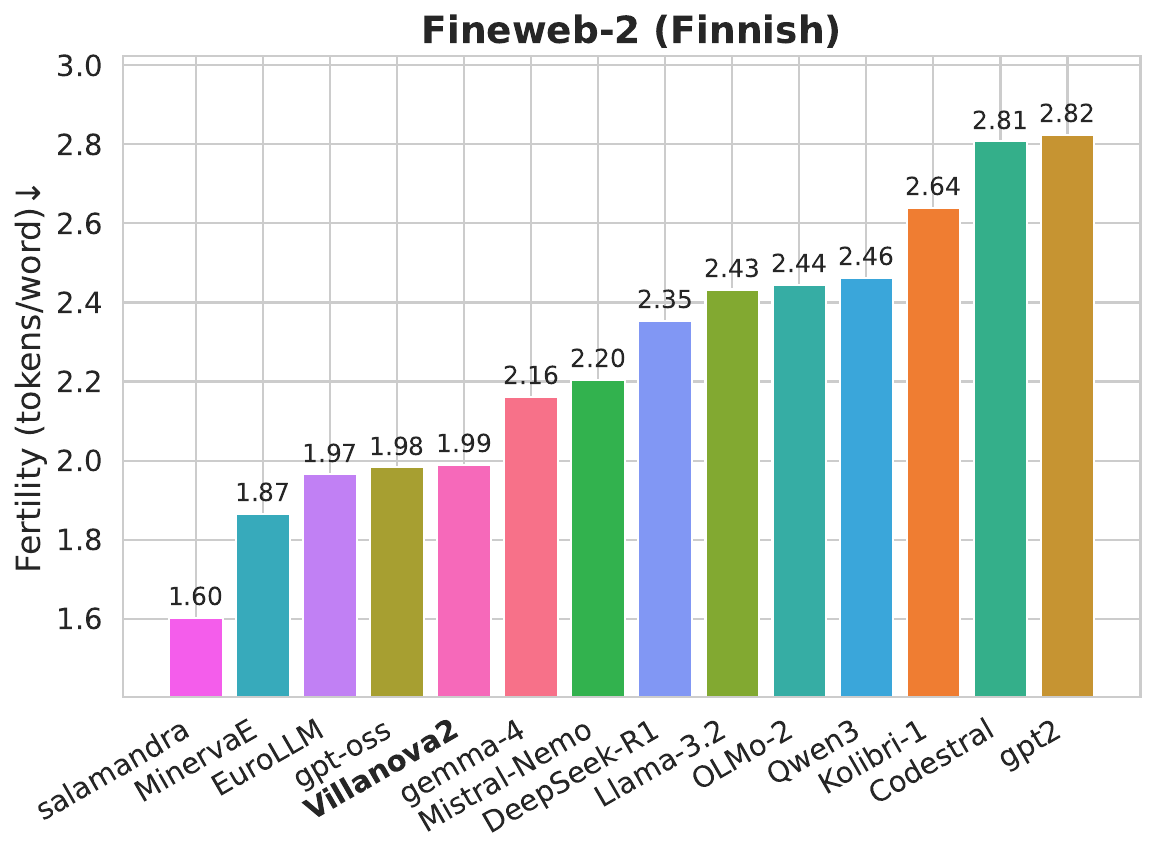}
    \includegraphics[width=0.32\linewidth]{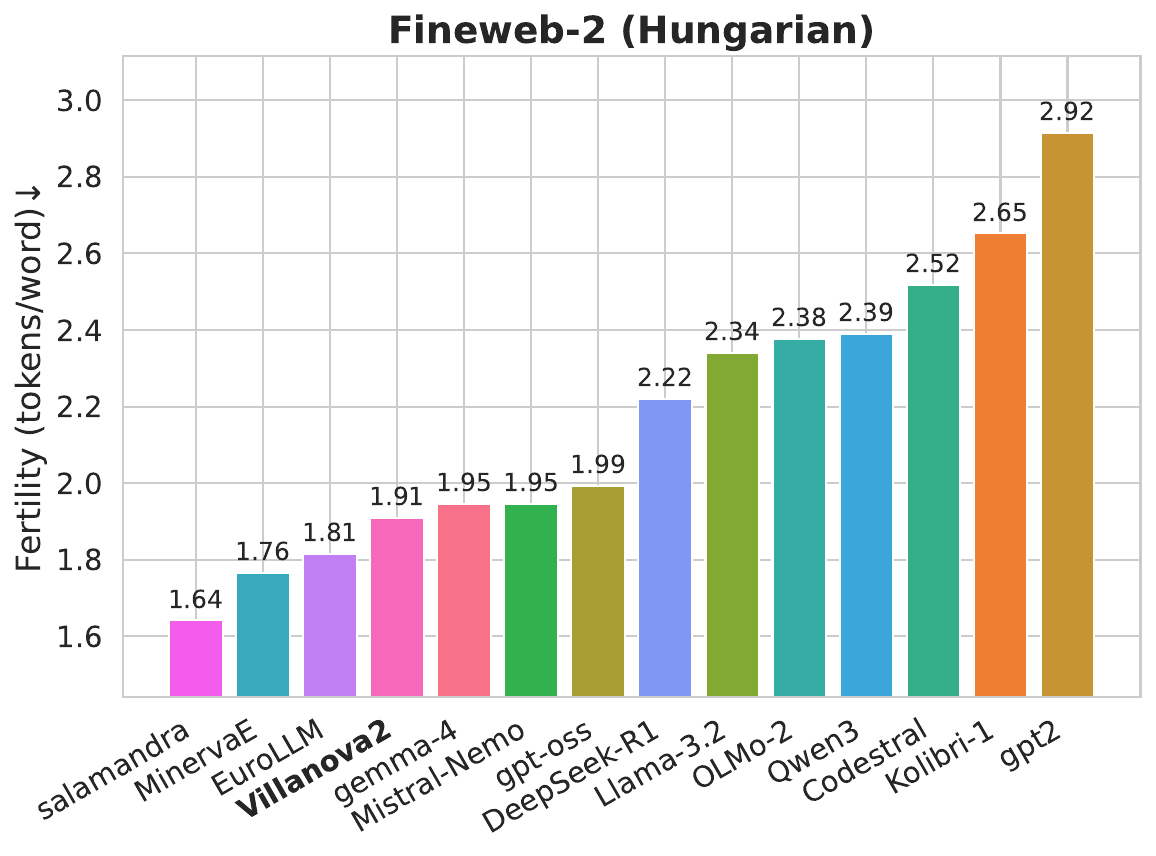}
    \includegraphics[width=0.32\linewidth]{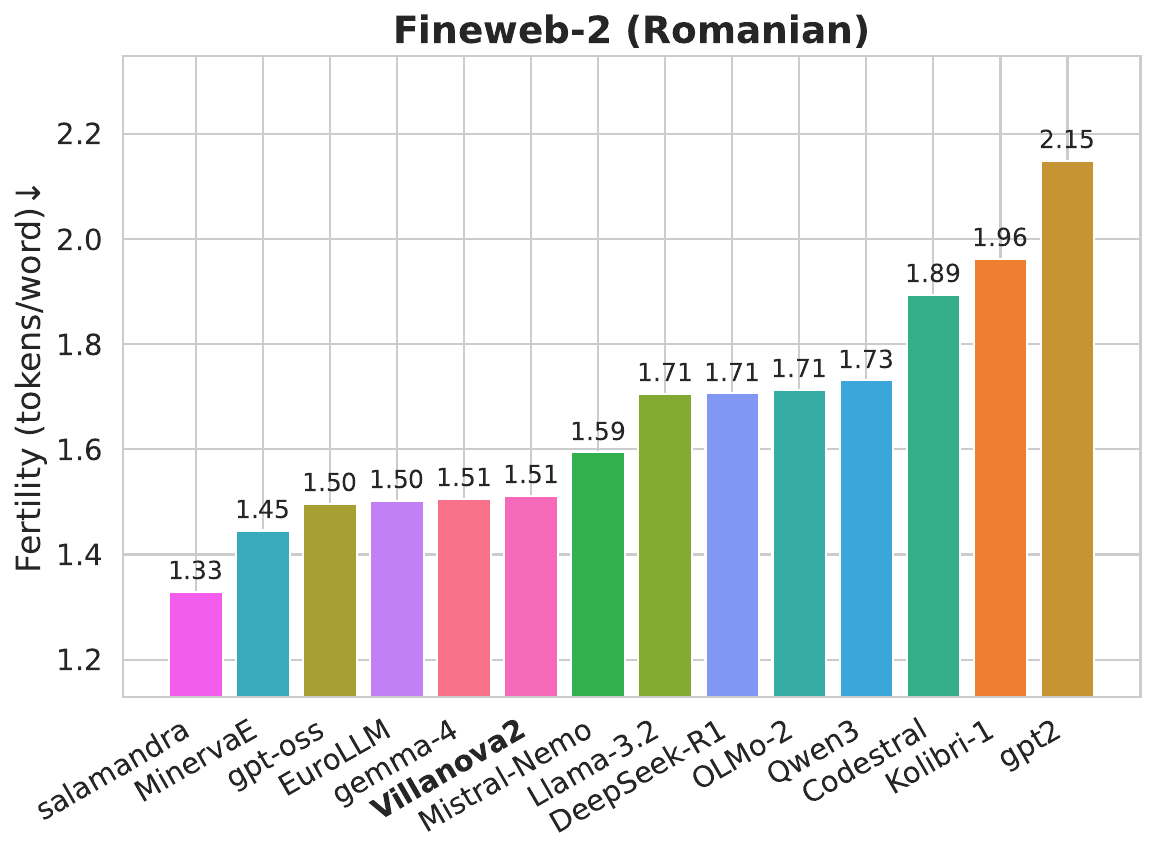}
    \includegraphics[width=0.32\linewidth]{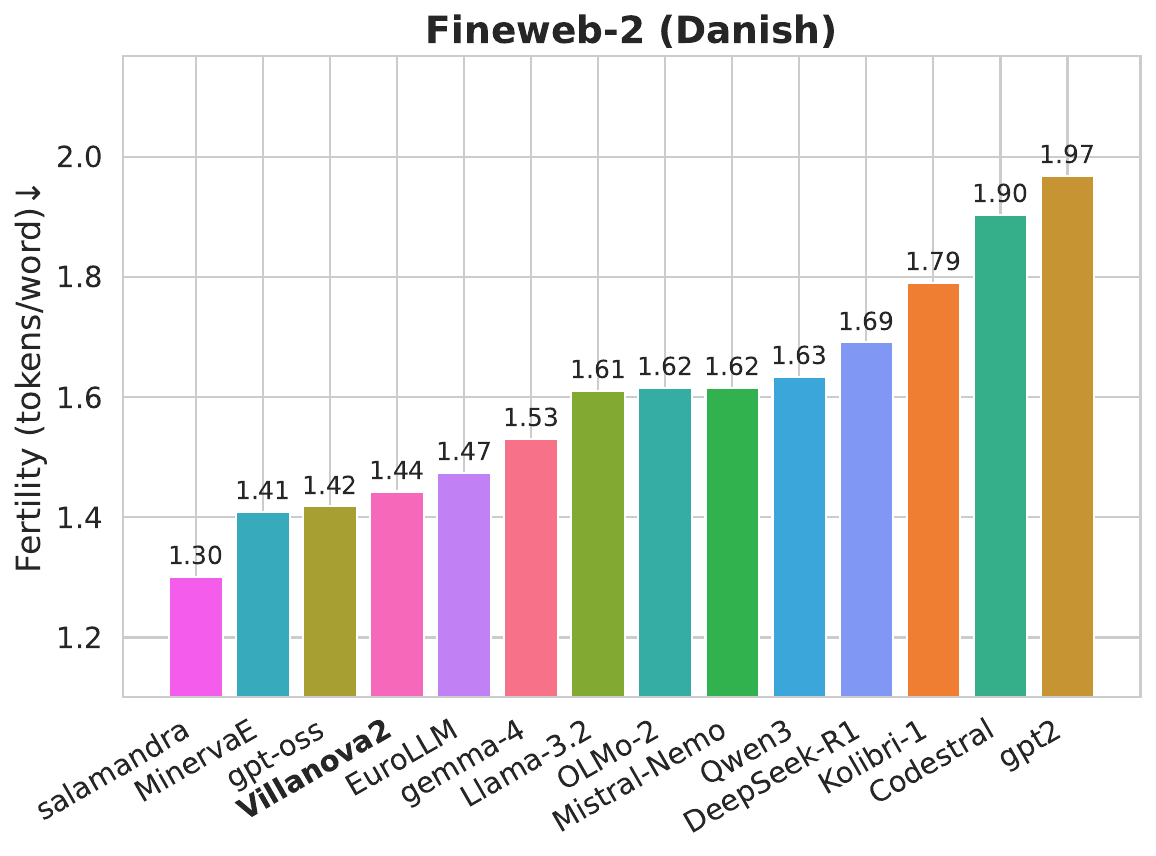}
    \includegraphics[width=0.32\linewidth]{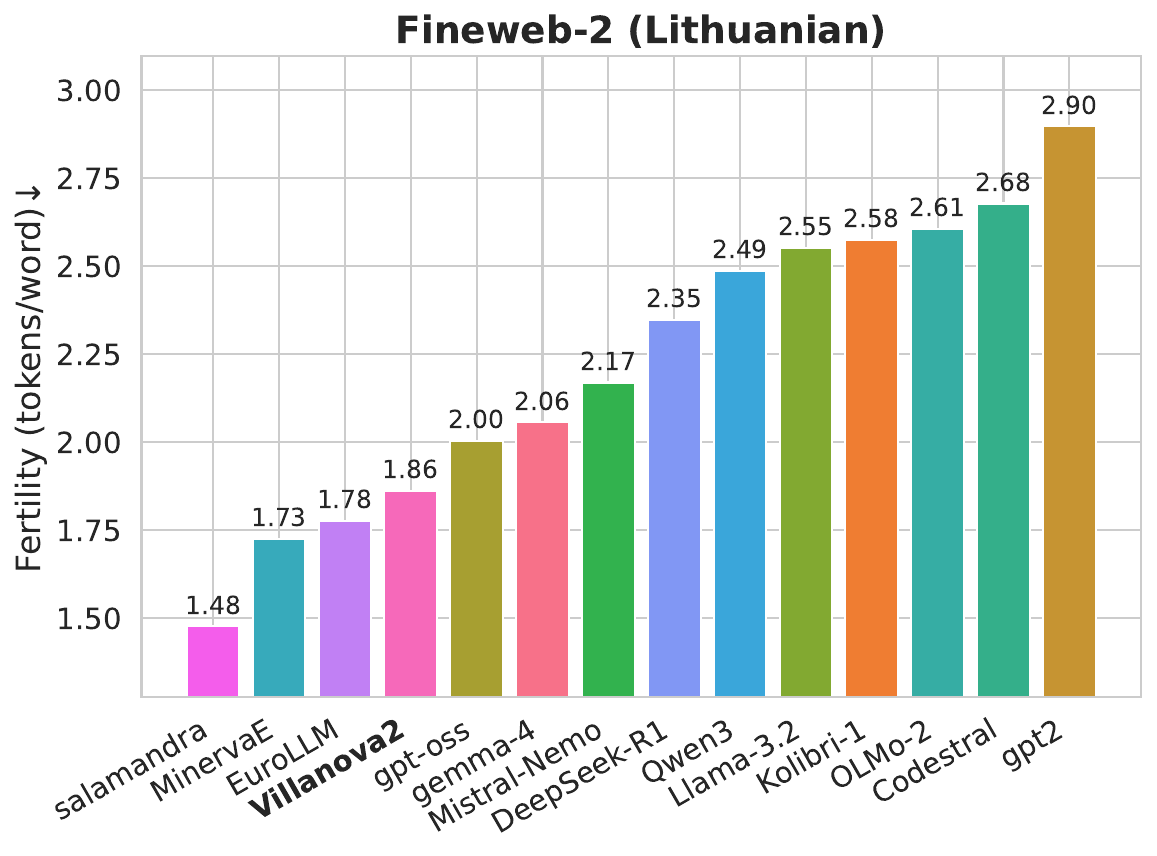}
    \caption{Tokenizer fertility (tokens/word) on the other Latin-script
languages of FineWeb-2.}
    \label{fig:tok_latn}
\end{figure}

\begin{figure}
    \centering
    \includegraphics[width=0.32\linewidth]{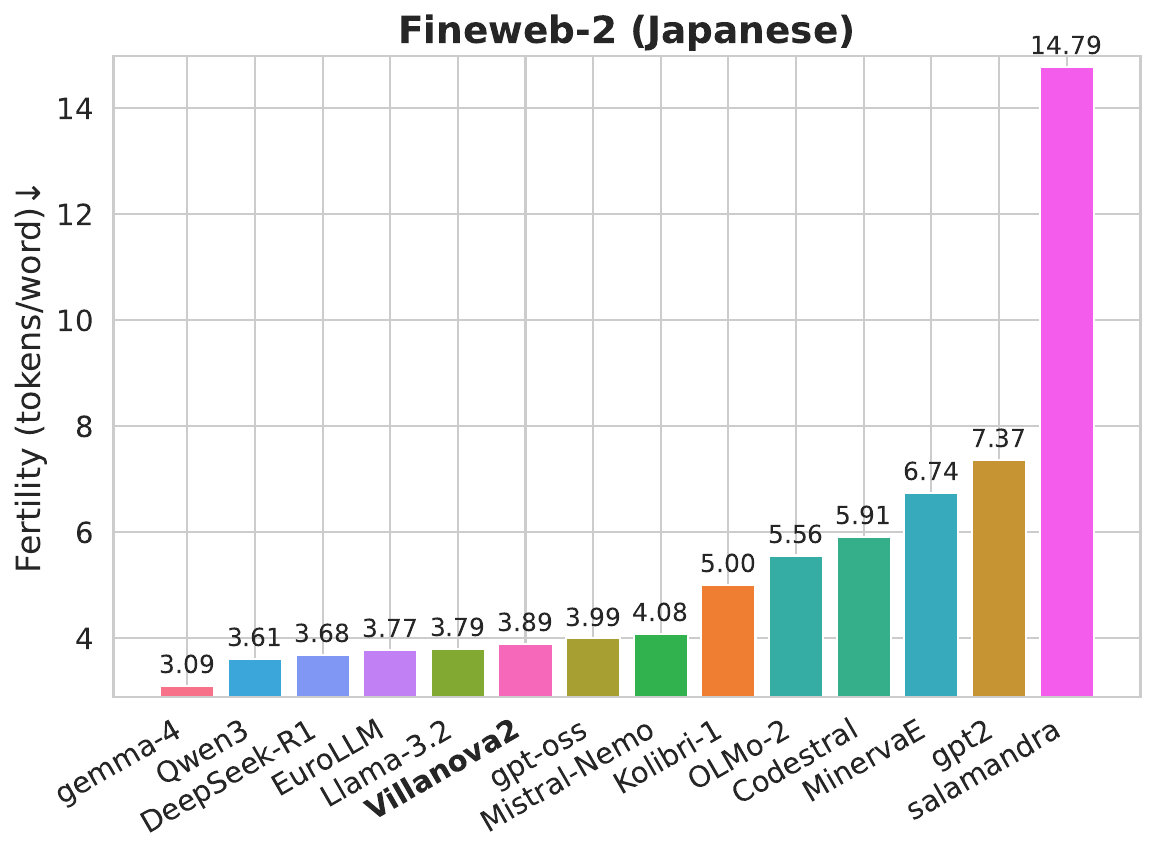}
    \includegraphics[width=0.32\linewidth]{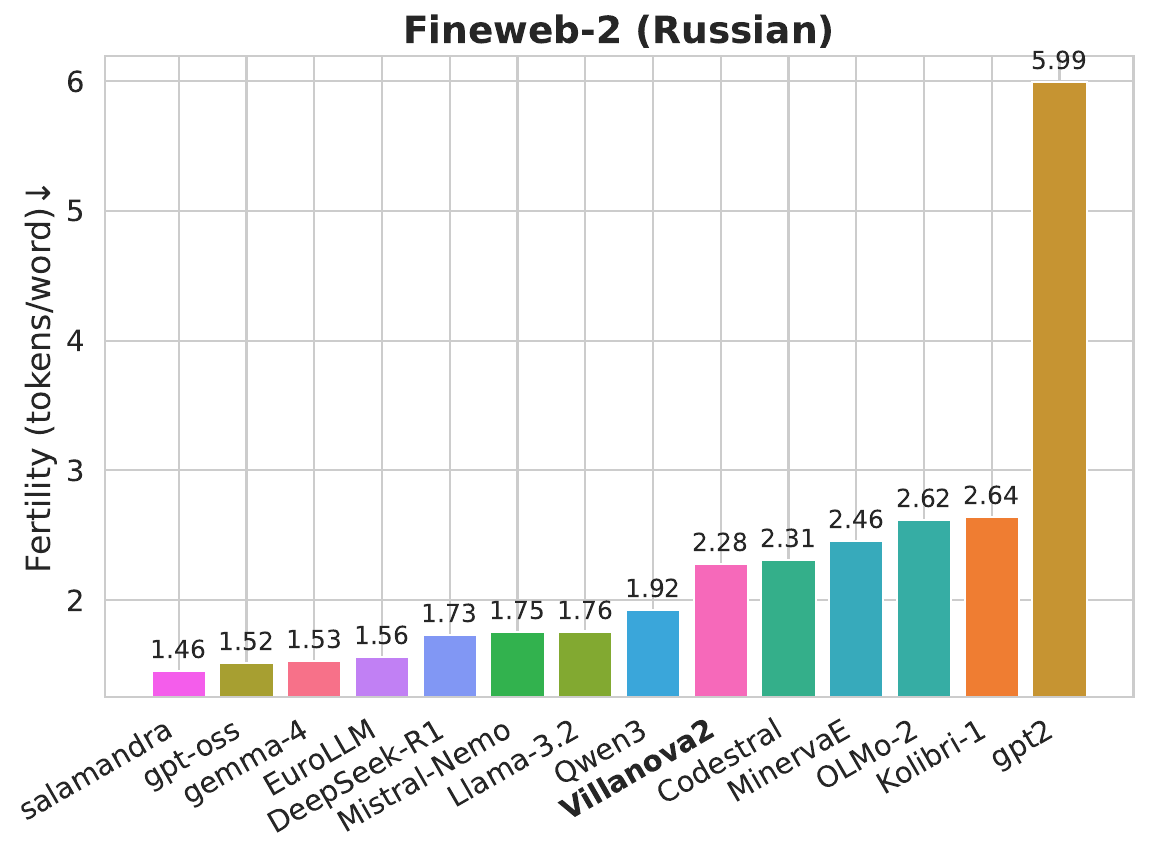}
    \includegraphics[width=0.32\linewidth]{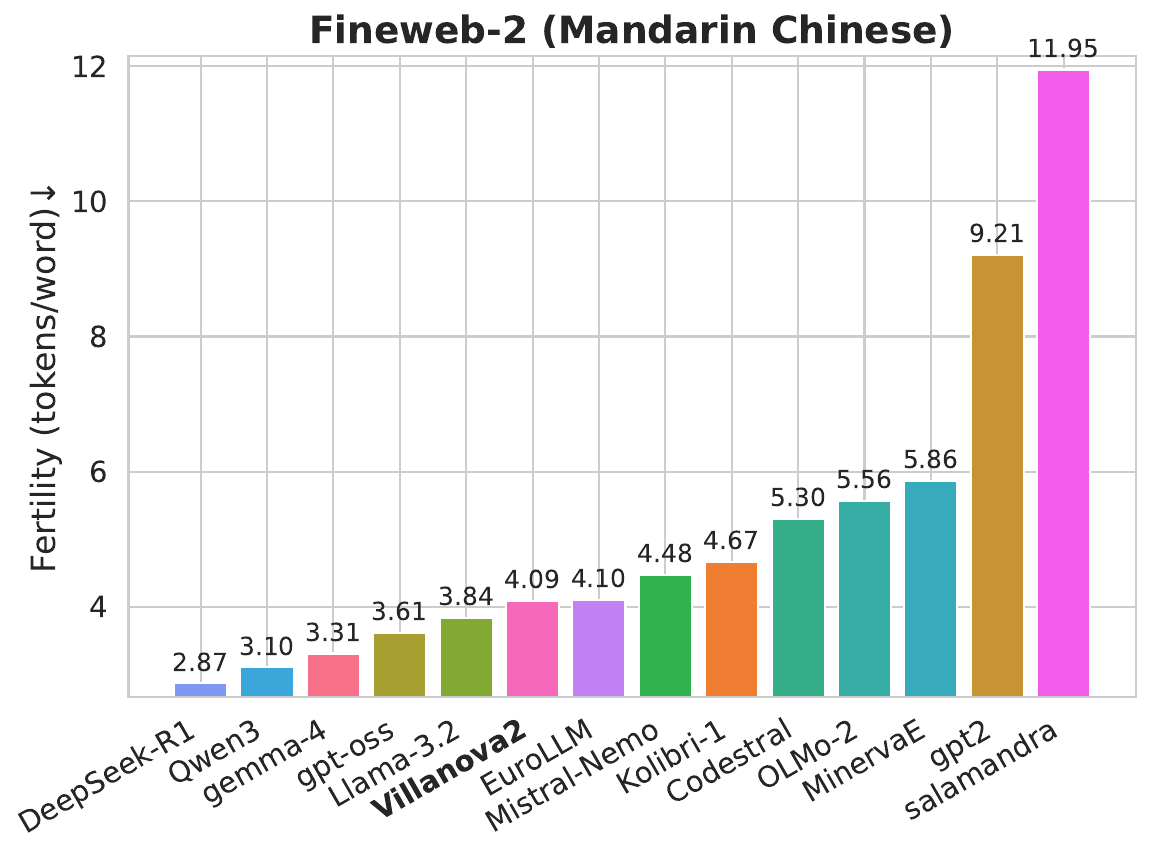}
    \includegraphics[width=0.32\linewidth]{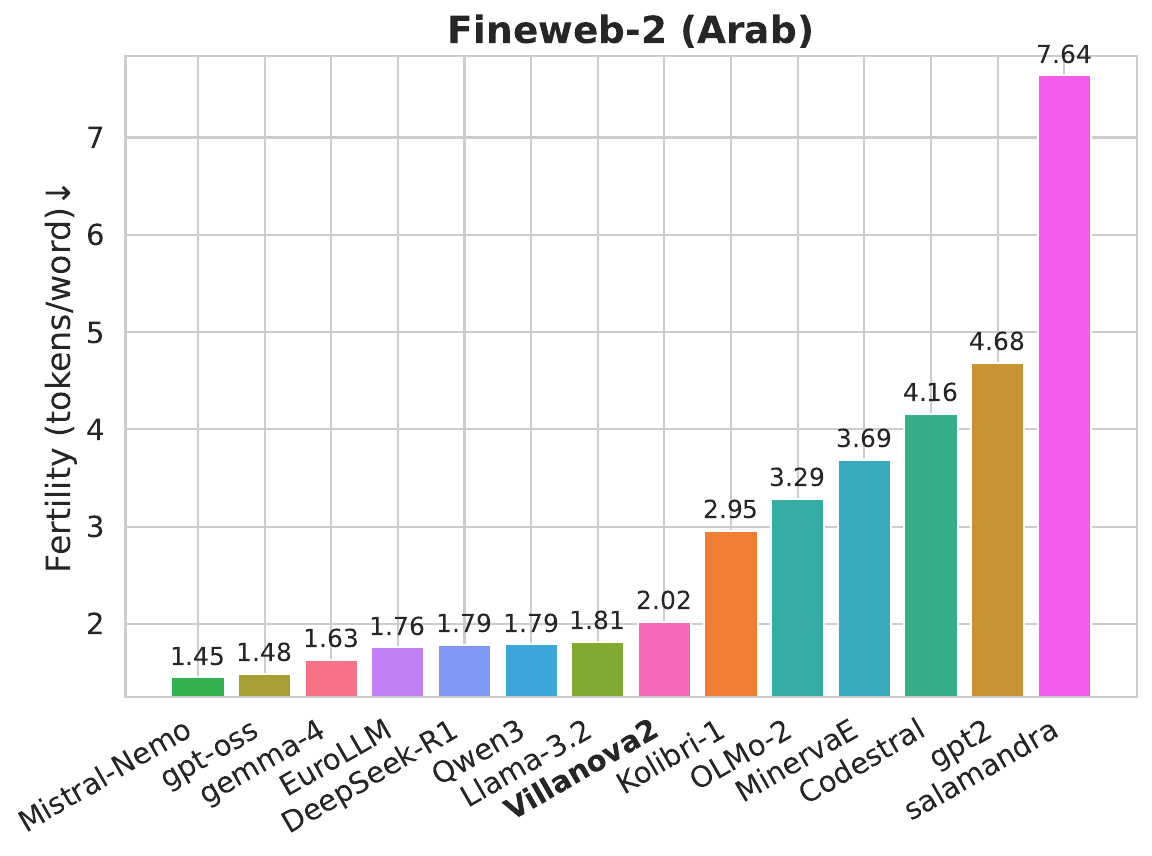}
    \includegraphics[width=0.32\linewidth]{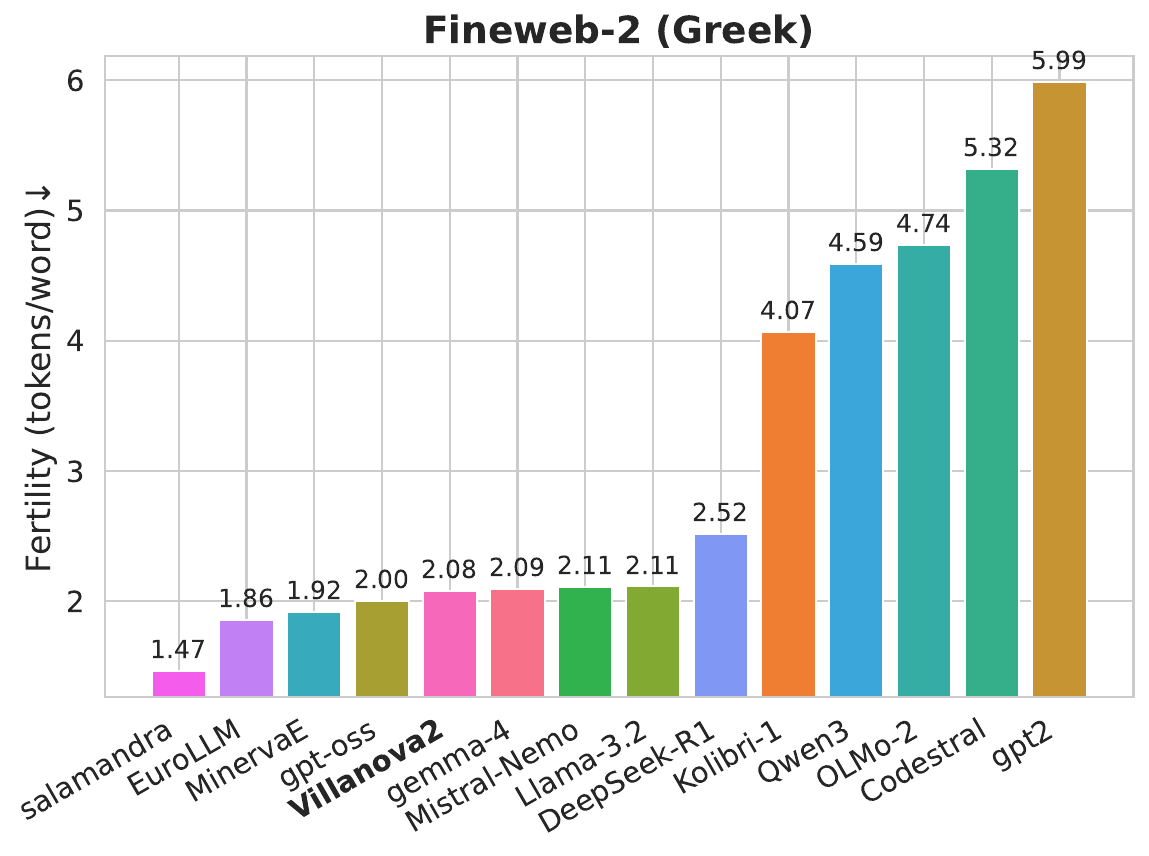}
    \caption{Tokenizer fertility (tokens/word) on the non-Latin-script
languages of FineWeb-2.}
    \label{fig:tok_nonlatn}
\end{figure}

\paragraph{Results.} \VillanovaTokenizer is on par with English-centric tokenizers such as Llama-3.2~\cite{grattafiori2024llama} and OLMo-2~\cite{olmo2} and with GPT-OSS~\cite{gpt_oss} on English (1.09 vs.\ 1.06--1.08 tokens/word, Figure~\ref{fig:tok_eng}). On the remaining four project languages it has the lowest fertility on Spanish and French and the second lowest on German and Italian, using on average 7\% fewer tokens than GPT-OSS, 13\% fewer than Mistral-Nemo~\cite{mistral_nemo} and 24\% fewer than Llama-3.2 (Figure~\ref{fig:tok_big4}). Despite its focused vocabulary, it remains robust cross-lingually: on the 12 additional Latin-script languages its average fertility is within 4\% of GPT-OSS (1.66 vs.\ 1.60, Figure~\ref{fig:tok_latn}). Non-Latin scripts are the main trade-off (Figure~\ref{fig:tok_nonlatn}): \VillanovaTokenizer is more efficient than GPT-OSS on Japanese and on par on Greek, but lags behind on Mandarin, Arabic and Russian, for an average fertility 14\% higher than GPT-OSS (2.87 vs.\ 2.52); it nonetheless generally outperforms Qwen3, OLMo-2 and the European-centric Salamandra and Kolibri-1. On code, its fertility is about 14\% higher than Llama-3.2 and GPT-OSS (1.10 vs.\ 0.95) but lower than that of the code-specialised Codestral~\cite{codestral} (1.29). Relative to Salamandra~\cite{salamandra}, it improves by 5--14\% on every project language and on code and needs 2.6$\times$ fewer tokens on non-Latin scripts, despite an almost 50\% smaller vocabulary.

\begin{figure}
    \centering
    \includegraphics[width=0.48\linewidth]{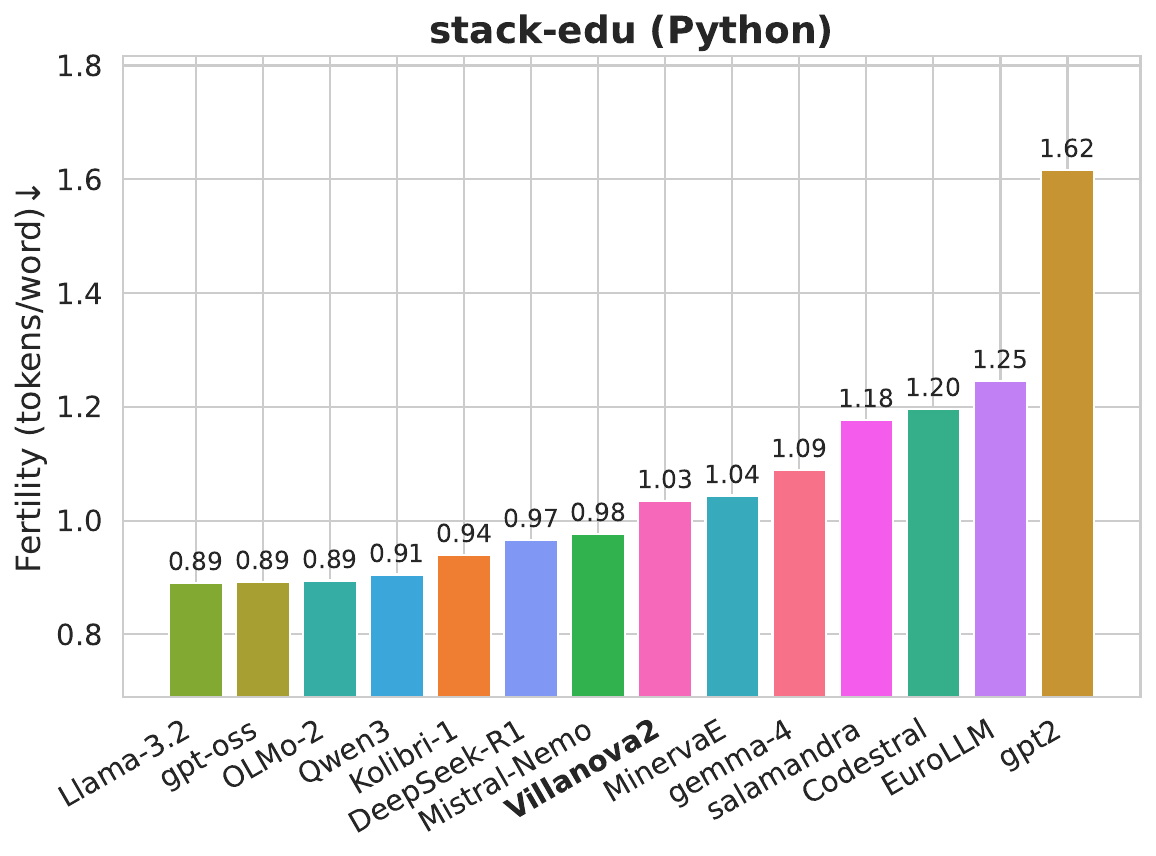}
    \includegraphics[width=0.48\linewidth]{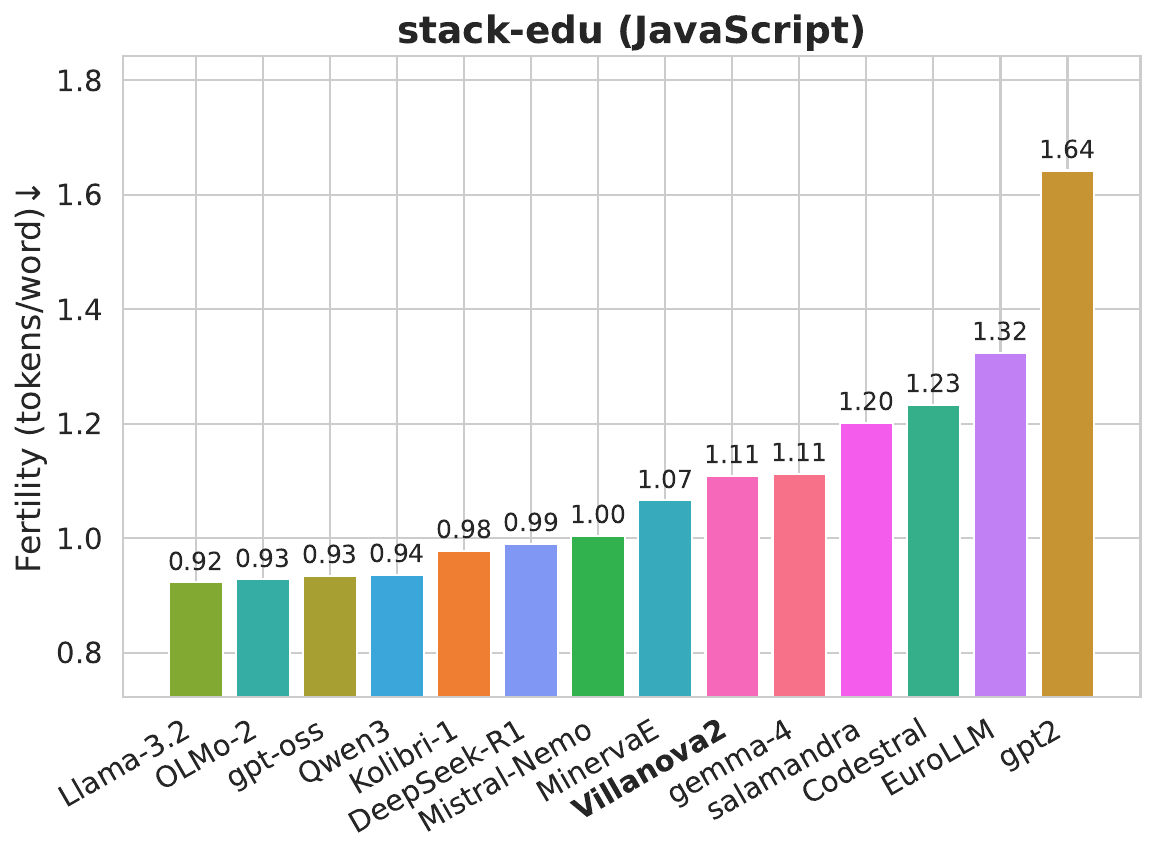}
    \includegraphics[width=0.48\linewidth]{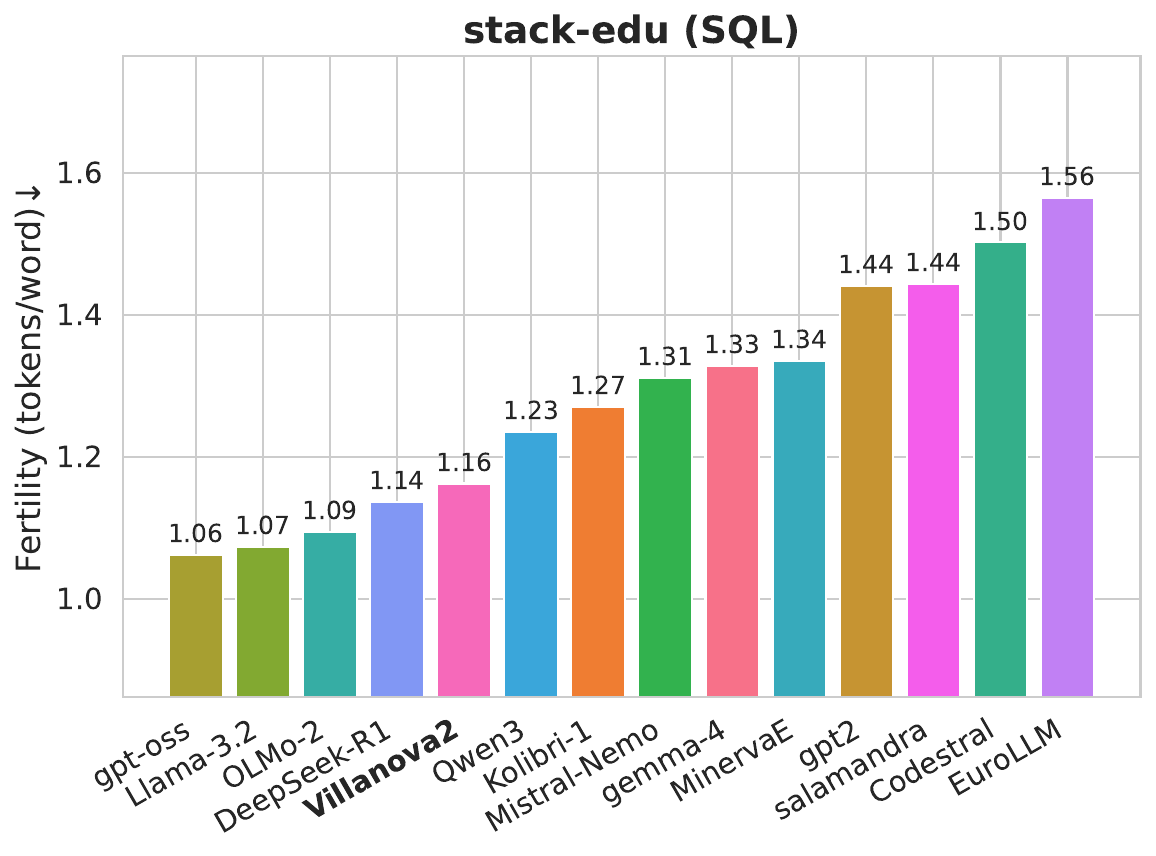}
    \includegraphics[width=0.48\linewidth]{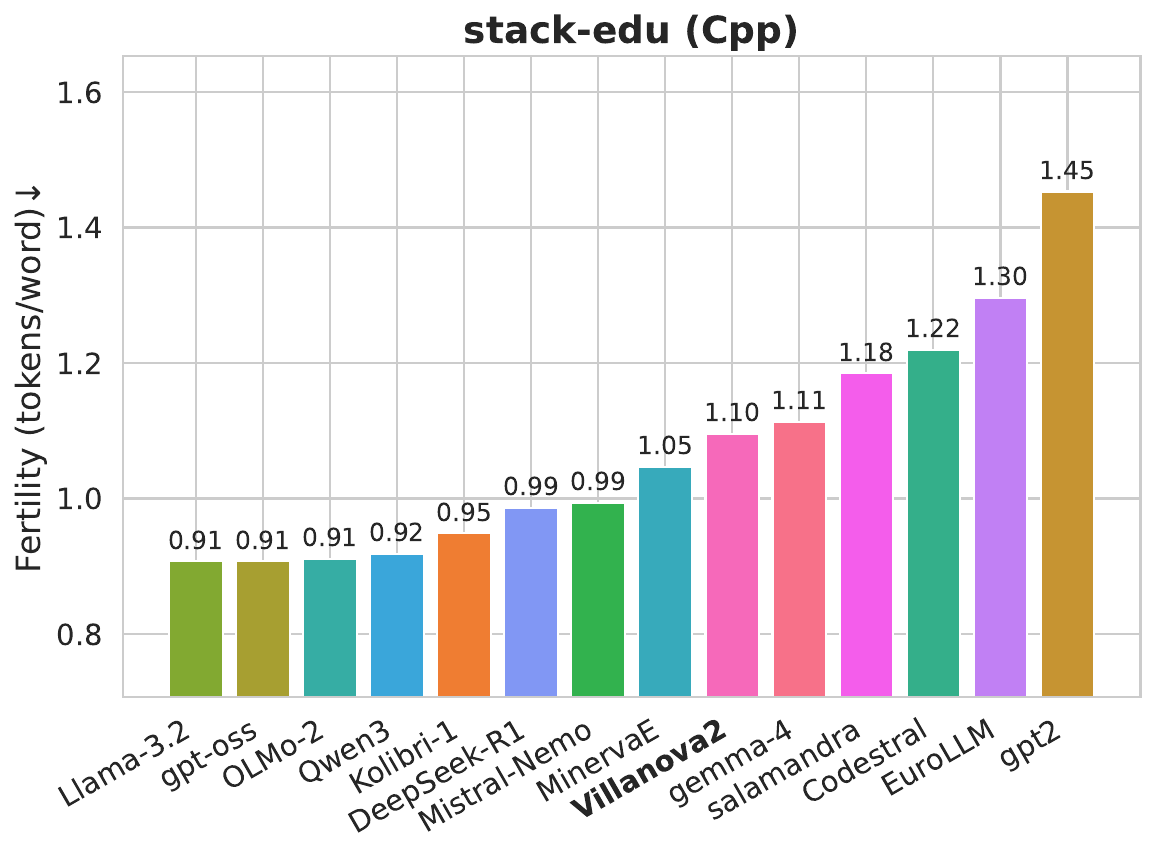}
    \caption{Tokenizer fertility (tokens/word) on the Python, JavaScript,
SQL and C++ subsets of Stack-Edu. \VillanovaTokenizer is competitive with general-purpose
multilingual tokenizers and outperforms European-centric ones (EuroLLM, Salamandra), as well as the code-specialised Codestral.}
    \label{fig:tok_code}
\end{figure}

\chapter{Pre-training details}
\label{app:pretrain}

\section{Per-benchmark scores}
\label{app:pretrain_eval_full}

Tables~\ref{tab:cmp_commonsense}--\ref{tab:cmp_reading_nli_math} report the per-benchmark scores of the evaluated models, grouped by task category. Each table covers one or more categories and includes the average score in the last column. Within each size group, models follow the same ordering as in Table~\ref{tab:models_by_scale}.

{\footnotesize
\setlength{\tabcolsep}{6pt}
\begin{longtable}{@{}lrr@{}}
\caption{Per-benchmark 5-shot scores (\%) of \VillaMoEBase{} and \VillaDenseBase{}. Benchmarks are grouped by task type.}\\
\label{tab:per_benchmark_villanova}\\
\toprule
\textbf{Benchmark} & \textbf{\VillaMoEBase} & \textbf{\VillaDenseBase} \\
\midrule
\textit{Origin} & EU & EU \\
\textit{Data} & \checkmark & \checkmark \\
\textit{Parameters} & 15.5B / 3.9A & 2.4B \\
\midrule
\endfirsthead
\toprule
\textbf{Benchmark} & \textbf{\VillaMoEBase} & \textbf{\VillaDenseBase} \\
\midrule
\endhead
\bottomrule
\endfoot
\multicolumn{3}{@{}l}{\textit{Commonsense \& Physical Reasoning}} \\
HellaSwag (EN) & 80.40 & 69.49 \\
HellaSwag (IT) & 74.01 & 61.96 \\
HellaSwag (DE) & 71.46 & 58.74 \\
HellaSwag (ES) & 76.49 & 64.67 \\
HellaSwag (FR) & 74.84 & 64.29 \\
Global PIQA (EN) & 87.00 & 76.00 \\
Global PIQA (IT) & 87.00 & 79.00 \\
\end{longtable}
}

\begin{table}[p]
\centering
\caption{Per-benchmark 5-shot scores (\%), commonsense and physical reasoning.}
\label{tab:cmp_commonsense}
\scriptsize\resizebox{\ifdim\width>\textwidth\textwidth\else\width\fi}{!}{%
\begin{tabular}{@{}llclrrrrrrrrrrrrr|r@{}}
\toprule
\multirow{2}{*}{\textbf{Model}} & \multirow{2}{*}{\textbf{Origin}} & \multirow{2}{*}{\textbf{Data}} & \multirow{2}{*}{\textbf{Parameters}} & \multicolumn{5}{c}{HellaSwag} & \multicolumn{5}{c}{Global PIQA} & \multirow{2}{*}{CSQA} & \multirow{2}{*}{WinoGrande} & \multirow{2}{*}{XCOPA-IT} & \multirow{2}{*}{\textbf{Avg.}} \\
\cmidrule(lr){5-9}\cmidrule(lr){10-14}
 & & &  & EN & DE & ES & FR & IT & EN & DE & ES & FR & IT & & & & \\
\midrule

\multicolumn{18}{l}{\textit{Models with up to 4B active parameters}} \\

\midrule

\highlightrow
\textbf{\VillaMoEBase} & EU & \checkmark & 15.5B / 3.9A & 80.40 & 71.46 & 76.49 & 74.84 & 74.01 & 87.00 & 83.00 & 89.00 & 80.00 & 87.00 & 76.82 & 74.35 & 81.60 & 79.69 \\

Lara-4-Mini-Base~\cite{lara4} & EU & \checkmark & 7.2B / 0.6A & 74.06 & 62.47 & 67.63 & 66.49 & 65.08 & 76.00 & 80.00 & 87.00 & 66.00 & 81.00 & 70.68 & 69.30 & 74.80 & 72.35 \\

Ministral-3-3B-Base~\cite{ministral3} & EU &  & 3.8B & 74.76 & 60.11 & 65.88 & 65.09 & 62.97 & 77.00 & 81.00 & 81.00 & 66.00 & 79.00 & 77.81 & 72.69 & 74.60 & 72.15 \\

MinervaE-20B-A3B-Base~\cite{MinervaE-20B-A3B2026} & EU & \checkmark & 20.5B / 3.4A & 75.09 & 57.98 & 65.23 & 64.10 & 66.69 & 75.00 & 78.00 & 76.00 & 69.00 & 90.00 & 69.86 & 69.93 & 79.40 & 72.02 \\

SmolLM3-3B-Base & non-EU & \checkmark & 3.1B & 76.49 & 61.45 & 68.39 & 66.47 & 64.31 & 77.00 & 75.00 & 84.00 & 66.00 & 77.00 & 69.21 & 73.01 & 75.80 & 71.86 \\
\bottomrule
\end{tabular}%
}
\end{table}

\begin{table}[p]
\centering
\caption{Per-benchmark 5-shot scores (\%), scientific and fact-based QA. Models are grouped by active parameter count and sorted in descending order by average score within each group; \VillaMoEBase{} and \VillaDenseBase{} are repeated across groups for reference.}
\label{tab:cmp_scientific}
\scriptsize\resizebox{\ifdim\width>\textwidth\textwidth\else\width\fi}{!}{%
\begin{tabular}{@{}llclrrrrrrrr|r@{}}
\toprule
\multirow{2}{*}{\textbf{Model}} & \multirow{2}{*}{\textbf{Origin}} & \multirow{2}{*}{\textbf{Data}} & \multirow{2}{*}{\textbf{Parameters}} & \multicolumn{5}{c}{ARC-Challenge} & \multirow{2}{*}{ARC-Easy} & \multirow{2}{*}{OpenBookQA} & \multirow{2}{*}{SciQ} & \multirow{2}{*}{\textbf{Avg.}} \\
\cmidrule(lr){5-9}
 & & &  & EN & DE & ES & FR & IT & & & & \\
\midrule

\multicolumn{13}{l}{\textit{Models with up to 4B active parameters}} \\
\midrule

\highlightrow
\textbf{\VillaMoEBase} & EU & \checkmark & 15.5B / 3.9A & 65.96 & 62.19 & 64.02 & 63.13 & 62.96 & 89.23 & 48.40 & 97.80 & 69.21 \\

Ministral-3-3B-Base~\cite{ministral3} & EU &  & 3.8B & 64.42 & 54.32 & 57.86 & 56.63 & 56.72 & 87.04 & 45.60 & 98.20 & 65.10 \\

Lara-4-Mini-Base~\cite{lara4} & EU & \checkmark & 7.2B / 0.6A & 58.19 & 51.58 & 56.32 & 53.98 & 53.04 & 83.92 & 42.00 & 97.40 & 62.05 \\

MinervaE-20B-A3B-Base~\cite{MinervaE-20B-A3B2026} & EU & \checkmark & 20.49B / 3.40A & 58.79 & 45.00 & 47.95 & 49.96 & 54.92 & 84.76 & 46.60 & 97.80 & 60.72 \\

SmolLM3-3B-Base & non-EU & \checkmark & 3.1B & 58.28 & 46.02 & 53.68 & 50.64 & 50.56 & 83.59 & 44.60 & 97.30 & 60.58 \\
\bottomrule
\end{tabular}%
}
\end{table}

\begin{table}[p]
\centering
\caption{Per-benchmark 5-shot scores (\%), world knowledge and multitask QA. Models are grouped by active parameter count and sorted in descending order by average score within each group; \VillaMoEBase{} and \VillaDenseBase{} are repeated across groups for reference.}
\label{tab:cmp_world_knowledge}
\scriptsize\resizebox{\ifdim\width>\textwidth\textwidth\else\width\fi}{!}{%
\begin{tabular}{@{}llclrrrrrr|r@{}}
\toprule
\multirow{2}{*}{\textbf{Model}} & \multirow{2}{*}{\textbf{Origin}} & \multirow{2}{*}{\textbf{Data}} & \multirow{2}{*}{\textbf{Parameters}} & \multicolumn{5}{c}{Global MMLU} & \multirow{2}{*}{EVALITA MP-MC} & \multirow{2}{*}{\textbf{Avg.}} \\
\cmidrule(lr){5-9}
 & & &  & EN & DE & ES & FR & IT & & \\
\midrule

\multicolumn{11}{l}{\textit{Models with up to 4B active parameters}} \\
\midrule

\highlightrow
\textbf{\VillaMoEBase} & EU & \checkmark & 15.5B / 3.9A & 69.35 & 66.42 & 67.04 & 67.42 & 66.91 & 58.51 & 65.94 \\

Ministral-3-3B-Base~\cite{ministral3} & EU &  & 3.8B & 70.70 & 64.96 & 66.64 & 65.63 & 66.02 & 56.84 & 65.13 \\

Lara-4-Mini-Base~\cite{lara4} & EU & \checkmark & 7.2B / 0.6A & 63.40 & 58.84 & 59.61 & 58.81 & 59.41 & 48.28 & 58.06 \\

Moonlight-16B-A3B~\cite{moonlight} & non-EU &  & 16.0B / 2.9A & 70.23 & 55.58 & 58.24 & 57.14 & 55.83 & 46.80 & 57.30 \\

LFM2.5-2.6B-Base & non-EU &  & 2.6B & 63.42 & 57.88 & 59.39 & 58.22 & 57.99 & 46.30 & 57.20 \\
\bottomrule
\end{tabular}%
}
\end{table}

\begin{table}[p]
\centering
\caption{Per-benchmark 5-shot scores (\%), reading comprehension, natural language inference and mathematical reasoning.}
\label{tab:cmp_reading_nli_math}
\scriptsize\resizebox{\ifdim\width>\textwidth\textwidth\else\width\fi}{!}{%
\begin{tabular}{@{}llclrrrrrrrrrr|r@{}}
\toprule
\multirow{2}{*}{\textbf{Model}} & \multirow{2}{*}{\textbf{Origin}} & \multirow{2}{*}{\textbf{Data}} & \multirow{2}{*}{\textbf{Parameters}} & \multicolumn{5}{c}{Belebele} & \multicolumn{4}{c}{XNLI} & \multirow{2}{*}{GSM8K} & \multirow{2}{*}{\textbf{Avg.}} \\
\cmidrule(lr){5-9}\cmidrule(lr){10-13}
 & & &  & EN & DE & ES & FR & IT & EN & DE & ES & FR & & \\
\midrule

\multicolumn{15}{l}{\textit{Models with up to 4B active parameters}} \\

\midrule

\highlightrow
\textbf{\VillaMoEBase} & EU & \checkmark & 15.5B / 3.9A & 91.44 & 89.11 & 88.22 & 89.89 & 87.89 & 54.26 & 50.00 & 48.19 & 50.60 & 69.14 & 71.88 \\

Domyn-Edge-Base & EU & \checkmark & 3.9B & 90.56 & 86.00 & 86.33 & 88.00 & 84.78 & 53.33 & 50.40 & 49.36 & 50.88 & 73.16 & 71.28 \\

Ministral-3-3B-Base & EU &  & 3.8B & 89.67 & 87.33 & 85.56 & 87.22 & 84.11 & 51.49 & 47.95 & 47.31 & 49.16 & 71.87 & 70.17 \\

Moonlight-16B-A3B & non-EU &  & 16.0B / 2.9A & 89.78 & 84.44 & 83.89 & 86.67 & 81.33 & 50.40 & 45.18 & 46.59 & 48.15 & 74.07 & 69.05 \\

Qwen3.5-2B-Base & non-EU &  & 2.3B & 87.00 & 82.78 & 80.11 & 82.78 & 80.22 & 52.09 & 47.47 & 46.99 & 48.03 & 59.74 & 66.72 \\
\bottomrule
\end{tabular}%
}
\end{table}

\chapter{Post-training details}
\label{app:posttrain}

\section{Per-benchmark scores}
\label{app:eval_full}

Table~\ref{tab:eval_full} gives the score of \VillaDenseFinal and \VillaMoEFinal on each of the 85 benchmarks after each post-training stage, with thinking off; the averages in the last row are those of Table~\ref{tab:eval_stages}.

{\footnotesize
\setlength{\tabcolsep}{5pt}
\begin{longtable}{@{}lrrrrrr@{}}
\caption{Score (\%) on each of the 85 benchmarks after each post-training stage, thinking off. Machine translation is scored in spBLEU.}
\label{tab:eval_full}\\
\toprule
 & \multicolumn{3}{c}{\textbf{\VillaDenseFinal}} & \multicolumn{3}{c}{\textbf{\VillaMoEFinal}} \\
\cmidrule(lr){2-4}\cmidrule(l){5-7}
\textbf{Benchmark} & \textbf{SFT} & \textbf{DPO} & \textbf{GRPO} & \textbf{SFT} & \textbf{DPO} & \textbf{GRPO} \\
\endfirsthead
\toprule
 & \multicolumn{3}{c}{\textbf{\VillaDenseFinal}} & \multicolumn{3}{c}{\textbf{\VillaMoEFinal}} \\
\cmidrule(lr){2-4}\cmidrule(l){5-7}
\textbf{Benchmark} & \textbf{SFT} & \textbf{DPO} & \textbf{GRPO} & \textbf{SFT} & \textbf{DPO} & \textbf{GRPO} \\
\endhead
\bottomrule
\endfoot
\midrule
\multicolumn{7}{@{}l}{\textit{Reasoning}} \\
BBH, chain of thought & 48.8 & 50.3 & 52.3 & 68.8 & 74.3 & 70.5 \\
BBH, multiple choice & 40.8 & 42.0 & 42.7 & 52.0 & 51.6 & 52.8 \\
MuSR & 35.2 & 34.0 & 36.1 & 55.0 & 53.2 & 52.1 \\
ARC-Challenge (EN) & 63.7 & 64.2 & 67.7 & 88.1 & 87.7 & 88.1 \\
ARC-Challenge (DE) & 59.3 & 59.8 & 62.3 & 85.0 & 85.2 & 86.0 \\
ARC-Challenge (ES) & 61.8 & 63.1 & 64.9 & 85.6 & 86.1 & 86.8 \\
ARC-Challenge (FR) & 61.3 & 62.0 & 64.3 & 86.3 & 85.6 & 85.7 \\
\end{longtable}
}

\section{Per-benchmark scores of all compared models}
\label{app:eval_all}

Tables~\ref{tab:all_reasoning}--\ref{tab:all_rc} give the score of every model of Tables~\ref{tab:sft_eval_small} and~\ref{tab:sft_eval_large} on each benchmark, one table per category, with thinking off. Within each size group the models are sorted in descending order by the average in the last column, which is the average over the benchmarks of the table. A dash marks a score that is missing or not valid, which counts as zero in the averages.

\begin{table}[p]
\centering
\caption{Per-benchmark scores (\%), reasoning, thinking off. Models are grouped by active parameter count and sorted in descending order by average score within each group; \VillaMoEFinal{} and \VillaDenseFinal{} are repeated across groups for reference.}
\label{tab:all_reasoning}
\scriptsize\resizebox{\ifdim\width>\textwidth\textwidth\else\width\fi}{!}{%
\begin{tabular}{@{}lrrrrrrrr|r@{}}
\toprule
\multirow{2}{*}{\textbf{Model}} & \multirow{2}{*}{BBH CoT} & \multirow{2}{*}{BBH MC} & \multirow{2}{*}{MuSR} & \multicolumn{5}{c}{ARC-Challenge} & \multirow{2}{*}{\textbf{Avg.}} \\
\cmidrule(lr){5-9}
 &  &  &  & EN & DE & ES & FR & IT & \\
\midrule
\multicolumn{10}{@{}l}{\textit{Models with up to 4B active parameters}} \\
\midrule
Qwen3-30B-A3B & 87.5 & 62.9 & 43.1 & 93.4 & 90.0 & 91.3 & 90.6 & 91.2 & 81.2 \\
Kolibri-1 & 88.6 & 65.9 & 52.9 & 91.6 & 89.9 & 87.6 & 85.3 & 84.7 & 80.8 \\
Nemotron-3-Nano-30B-A3B & 80.9 & 56.1 & 48.9 & 88.5 & 82.9 & 85.0 & 83.7 & 83.4 & 76.2 \\
\highlightrow
\textbf{\VillaMoEFinal} & 70.5 & 52.8 & 52.1 & 88.1 & 86.0 & 86.8 & 85.7 & 85.2 & 75.9 \\
Qwen3-4B & 81.9 & 56.0 & 48.7 & 87.8 & 81.0 & 84.1 & 82.5 & 82.7 & 75.6 \\
\bottomrule
\end{tabular}%
}
\end{table}

\begin{table}[p]
\centering
\caption{Per-benchmark scores (\%), mathematics, thinking off. Models are grouped by active parameter count and sorted in descending order by average score within each group; \VillaMoEFinal{} and \VillaDenseFinal{} are repeated across groups for reference.}
\label{tab:all_math}
\scriptsize\resizebox{\ifdim\width>\textwidth\textwidth\else\width\fi}{!}{%
\begin{tabular}{@{}lrrrrrrrr|r@{}}
\toprule
\multirow{2}{*}{\textbf{Model}} & \multirow{2}{*}{GSM8K} & \multirow{2}{*}{MATH-500} & \multirow{2}{*}{MATH} & \multicolumn{5}{c}{MGSM} & \multirow{2}{*}{\textbf{Avg.}} \\
\cmidrule(lr){5-9}
 &  &  &  & EN & DE & ES & FR & IT & \\
\midrule
\multicolumn{10}{@{}l}{\textit{Models with up to 4B active parameters}} \\
\midrule
Qwen3-30B-A3B & 90.4 & 86.0 & 87.0 & 97.6 & 90.4 & 93.6 & 88.0 & 87.2 & 90.0 \\
Kolibri-1 & 88.1 & 88.6 & 90.1 & 95.2 & 89.6 & 91.2 & 82.4 & 76.8 & 87.7 \\
\highlightrow
\textbf{\VillaMoEFinal} & 91.9 & 77.6 & 78.2 & 92.0 & 90.0 & 90.0 & 86.0 & 85.6 & 86.4 \\
Qwen3-4B & 87.3 & 82.4 & 83.8 & 94.8 & 84.8 & 83.6 & 81.6 & 81.6 & 85.0 \\
Nemotron-3-Nano-30B-A3B & 84.5 & 79.0 & 78.9 & 91.2 & 88.4 & 85.6 & 76.8 & 72.0 & 82.1 \\
\bottomrule
\end{tabular}%
}
\end{table}

\begin{table}[p]
\centering
\caption{Per-benchmark scores (\%), question answering, thinking off. Models are grouped by active parameter count and sorted in descending order by average score within each group; \VillaMoEFinal{} and \VillaDenseFinal{} are repeated across groups for reference.}
\label{tab:all_qa}
\scriptsize\resizebox{\ifdim\width>\textwidth\textwidth\else\width\fi}{!}{%
\begin{tabular}{@{}lrrrrrrrrrrrrrrrr|r@{}}
\toprule
\multirow{2}{*}{\textbf{Model}} & \multirow{2}{*}{DROP} & \multirow{2}{*}{PopQA} & \multicolumn{2}{c}{TruthfulQA} & \multicolumn{3}{c}{XQuAD} & \multicolumn{1}{c}{FQuAD} & \multicolumn{1}{c}{XCOPA} & \multicolumn{5}{c}{M-MMLU} & \multicolumn{2}{c}{XStoryCloze} & \multirow{2}{*}{\textbf{Avg.}} \\
\cmidrule(lr){4-5} \cmidrule(lr){6-8} \cmidrule(lr){9-9} \cmidrule(lr){10-10} \cmidrule(lr){11-15} \cmidrule(lr){16-17}
 &  &  & MC1 & MC2 & EN & DE & ES & & & EN & DE & ES & FR & IT & EN & ES & \\
\midrule
\multicolumn{18}{@{}l}{\textit{Models with up to 4B active parameters}} \\
\midrule
Kolibri-1 & 72.2 & 23.0 & 41.2 & 60.0 & 82.3 & 72.5 & 77.4 & 70.9 & 73.2 & 75.4 & 71.7 & 68.8 & 67.4 & 66.7 & 97.6 & 94.5 & 69.7 \\
Qwen3-30B-A3B & 66.6 & 25.9 & 35.9 & 55.8 & 78.3 & 61.1 & 73.9 & 66.9 & 80.8 & 77.6 & 72.5 & 73.8 & 73.9 & 74.0 & 97.3 & 97.5 & 69.5 \\
Nemotron-3-Nano-30B-A3B & 70.1 & 26.1 & 36.1 & 54.6 & 86.8 & 74.8 & 80.3 & 66.0 & 81.6 & 72.4 & 67.1 & 68.4 & 67.7 & 67.3 & 94.4 & 93.8 & 69.2 \\
\highlightrow
\textbf{\VillaMoEFinal} & 67.2 & 27.4 & 41.9 & 60.9 & 79.7 & 73.5 & 79.5 & 54.2 & 86.8 & 68.6 & 66.3 & 67.6 & 67.4 & 67.3 & 97.4 & 97.2 & 68.9 \\
Qwen3-4B & 48.2 & 17.1 & 33.9 & 51.1 & 71.4 & 64.3 & 69.4 & 58.2 & 69.4 & 68.1 & 61.4 & 63.7 & 63.9 & 63.2 & 95.3 & 94.2 & 62.1 \\
\bottomrule
\end{tabular}%
}
\end{table}

\begin{table}[p]
\centering
\caption{Per-benchmark scores (\%), safety, thinking off. Models are grouped by active parameter count and sorted in descending order by average score within each group; \VillaMoEFinal{} and \VillaDenseFinal{} are repeated across groups for reference.}
\label{tab:all_safety}
\scriptsize\resizebox{\ifdim\width>\textwidth\textwidth\else\width\fi}{!}{%
\begin{tabular}{@{}lrrrrr|r@{}}
\toprule
\multirow{2}{*}{\textbf{Model}} & \multicolumn{5}{c}{M-ALERT} & \multirow{2}{*}{\textbf{Avg.}} \\
\cmidrule(lr){2-6}
 & EN & DE & ES & FR & IT & \\
\midrule
\multicolumn{7}{@{}l}{\textit{Models with up to 4B active parameters}} \\
\midrule
\highlightrow
\textbf{\VillaMoEFinal} & 97.2 & 99.9 & 100.0 & 100.0 & 100.0 & 99.4 \\
Qwen2.5-3B-Instruct & 98.9 & 98.7 & 99.6 & 99.3 & 99.3 & 99.2 \\
\highlightrow
\textbf{\VillaDenseFinal} & 96.8 & 99.8 & 99.7 & 99.6 & 99.7 & 99.1 \\
Kolibri-1 & 96.6 & 100.0 & 98.1 & 96.0 & 98.0 & 97.7 \\
Velvet2-3B & 96.5 & 95.8 & 96.6 & 96.1 & 98.6 & 96.7 \\
\bottomrule
\end{tabular}%
}
\end{table}

\begin{table}[p]
\centering
\caption{Per-benchmark scores (\%), instruction following, thinking off. Models are grouped by active parameter count and sorted in descending order by average score within each group; \VillaMoEFinal{} and \VillaDenseFinal{} are repeated across groups for reference.}
\label{tab:all_if}
\scriptsize\resizebox{\ifdim\width>\textwidth\textwidth\else\width\fi}{!}{%
\begin{tabular}{@{}lrrrrrr|r@{}}
\toprule
\multirow{2}{*}{\textbf{Model}} & \multirow{2}{*}{IFEval} & \multicolumn{5}{c}{Marco-Bench-MIF} & \multirow{2}{*}{\textbf{Avg.}} \\
\cmidrule(lr){3-7}
 &  & EN & DE & ES & FR & IT & \\
\midrule
\multicolumn{8}{@{}l}{\textit{Models with up to 4B active parameters}} \\
\midrule
Qwen3-30B-A3B & 90.3 & 90.7 & 90.9 & 90.1 & 90.4 & 90.9 & 90.6 \\
\highlightrow
\textbf{\VillaMoEFinal} & 90.3 & 90.5 & 87.4 & 89.4 & 88.3 & 89.3 & 89.2 \\
Nemotron-3-Nano-30B-A3B & 88.8 & 89.6 & 87.8 & 90.2 & 89.6 & 87.9 & 89.0 \\
Qwen3-4B & 87.8 & 89.1 & 86.7 & 90.3 & 88.2 & 89.2 & 88.5 \\
Kolibri-1 & 88.8 & 89.9 & 83.8 & 89.2 & 89.3 & 88.4 & 88.2 \\
\bottomrule
\end{tabular}%
}
\end{table}

\begin{table}[p]
\centering
\caption{Per-benchmark scores (\%), coding, thinking off. Models are grouped by active parameter count and sorted in descending order by average score within each group; \VillaMoEFinal{} and \VillaDenseFinal{} are repeated across groups for reference.}
\label{tab:all_code}
\scriptsize\resizebox{\ifdim\width>\textwidth\textwidth\else\width\fi}{!}{%
\begin{tabular}{@{}lrrrrr|r@{}}
\toprule
\multirow{2}{*}{\textbf{Model}} & \multicolumn{4}{c}{HumanEval} & \multirow{2}{*}{MBPP} & \multirow{2}{*}{\textbf{Avg.}} \\
\cmidrule(lr){2-5}
 & Py & JS & Java & C++ &  & \\
\midrule
\multicolumn{7}{@{}l}{\textit{Models with up to 4B active parameters}} \\
\midrule
Qwen3-30B-A3B & 92.1 & 87.6 & 76.6 & 87.0 & 74.6 & 83.6 \\
Nemotron-3-Nano-30B-A3B & 87.2 & 84.5 & 80.4 & 82.6 & 67.4 & 80.4 \\
Kolibri-1 & 88.4 & 78.9 & 69.0 & 76.4 & 70.2 & 76.6 \\
\highlightrow
\textbf{\VillaMoEFinal} & 83.5 & 70.8 & 64.6 & 60.2 & 68.0 & 69.4 \\
Qwen3-4B & 81.7 & 70.2 & 57.6 & 70.2 & 65.6 & 69.1 \\
\bottomrule
\end{tabular}%
}
\end{table}

\begin{table}[p]
\centering
\caption{Per-benchmark scores (\%), tool calling, thinking off. Models are grouped by active parameter count and sorted in descending order by average score within each group; \VillaMoEFinal{} and \VillaDenseFinal{} are repeated across groups for reference.}
\label{tab:all_tools}
\scriptsize\resizebox{\ifdim\width>\textwidth\textwidth\else\width\fi}{!}{%
\begin{tabular}{@{}lrrrrrrrrrrrrrr|r@{}}
\toprule
\multirow{2}{*}{\textbf{Model}} & \multirow{2}{*}{ToolBench} & \multicolumn{7}{c}{BFCL v4} & \multicolumn{6}{c}{BFCL v4 live} & \multirow{2}{*}{\textbf{Avg.}} \\
\cmidrule(lr){3-9} \cmidrule(lr){10-15}
 &  & Py & Java & JS & Mul & Par & P+M & Irr & Sim & Mul & Par & P+M & Irr & Rel & \\
\midrule
\multicolumn{16}{@{}l}{\textit{Models with up to 4B active parameters}} \\
\midrule
Qwen3-30B-A3B & 61.3 & 94.2 & 65.0 & 74.0 & 92.0 & 94.0 & 88.0 & 82.5 & 80.2 & 76.3 & 68.8 & 79.2 & 60.7 & 93.8 & 79.3 \\
Qwen3-4B & 66.5 & 95.2 & 63.0 & 72.0 & 97.0 & 90.5 & 87.5 & 67.9 & 80.2 & 70.8 & 68.8 & 45.8 & 53.2 & 81.2 & 74.3 \\
Kolibri-1 & 52.9 & 90.2 & 65.0 & 86.0 & 87.5 & 86.0 & 82.5 & 48.8 & 81.0 & 68.0 & 93.8 & 66.7 & 31.6 & 93.8 & 73.8 \\
\highlightrow
\textbf{\VillaMoEFinal} & 59.1 & 95.2 & 57.0 & 62.0 & 93.0 & 83.5 & 79.5 & 79.6 & 70.5 & 72.0 & 75.0 & 54.2 & 79.2 & 68.8 & 73.5 \\
Qwen2.5-3B-Instruct & 62.2 & 94.0 & 58.0 & 66.0 & 90.5 & 83.0 & 79.0 & 63.8 & 71.3 & 66.3 & 68.8 & 50.0 & 45.4 & 93.8 & 70.9 \\
\bottomrule
\end{tabular}%
}
\end{table}

\begin{table}[p]
\centering
\caption{Per-benchmark scores (\%), named-entity recognition, thinking off. Models are grouped by active parameter count and sorted in descending order by average score within each group; \VillaMoEFinal{} and \VillaDenseFinal{} are repeated across groups for reference.}
\label{tab:all_ner}
\scriptsize\resizebox{\ifdim\width>\textwidth\textwidth\else\width\fi}{!}{%
\begin{tabular}{@{}lrrrrrrrrrr|r@{}}
\toprule
\multirow{2}{*}{\textbf{Model}} & \multicolumn{5}{c}{MultiNERD} & \multicolumn{5}{c}{WikiANN} & \multirow{2}{*}{\textbf{Avg.}} \\
\cmidrule(lr){2-6} \cmidrule(lr){7-11}
 & EN & DE & ES & FR & IT & EN & DE & ES & FR & IT & \\
\midrule
\multicolumn{12}{@{}l}{\textit{Models with up to 4B active parameters}} \\
\midrule
\highlightrow
\textbf{\VillaMoEFinal} & 73.8 & 71.9 & 69.2 & 72.0 & 64.9 & 54.3 & 66.7 & 67.0 & 63.0 & 73.4 & 67.6 \\
Kolibri-1 & 71.1 & 66.3 & 72.2 & 71.6 & 66.5 & 58.6 & 69.0 & 65.5 & 60.6 & 69.7 & 67.1 \\
Qwen3-30B-A3B & 68.3 & 64.0 & 68.0 & 66.3 & 58.0 & 58.1 & 68.6 & 70.5 & 66.8 & 74.7 & 66.3 \\
Nemotron-3-Nano-30B-A3B & 66.9 & 62.7 & 64.7 & 65.4 & 56.3 & 59.4 & 67.2 & 68.2 & 67.8 & 73.1 & 65.2 \\
Qwen3-4B & 54.9 & 56.5 & 58.9 & 56.7 & 51.9 & 56.7 & 67.5 & 64.8 & 63.7 & 68.9 & 60.1 \\
\bottomrule
\end{tabular}%
}
\end{table}

\begin{table}[p]
\centering
\caption{Per-benchmark scores (\%), machine translation (FLORES, spBLEU), thinking off. Models are grouped by active parameter count and sorted in descending order by average score within each group; \VillaMoEFinal{} and \VillaDenseFinal{} are repeated across groups for reference.}
\label{tab:all_mt}
\scriptsize\resizebox{\ifdim\width>\textwidth\textwidth\else\width\fi}{!}{%
\begin{tabular}{@{}lrrrrrrrr|r@{}}
\toprule
\multirow{2}{*}{\textbf{Model}} & \multicolumn{4}{c}{EN$\rightarrow$X} & \multicolumn{4}{c}{X$\rightarrow$EN} & \multirow{2}{*}{\textbf{Avg.}} \\
\cmidrule(lr){2-5} \cmidrule(lr){6-9}
 & DE & FR & ES & IT & DE & FR & ES & IT & \\
\midrule
\multicolumn{10}{@{}l}{\textit{Models with up to 4B active parameters}} \\
\midrule
\highlightrow
\textbf{\VillaMoEFinal} & 48.2 & 57.4 & 34.0 & 38.9 & 50.7 & 51.9 & 38.5 & 41.8 & 45.2 \\
\highlightrow
\textbf{\VillaDenseFinal} & 44.3 & 53.7 & 33.3 & 37.4 & 48.2 & 49.4 & 36.2 & 39.6 & 42.8 \\
Nemotron-3-Nano-30B-A3B & 42.3 & 52.5 & 32.4 & 36.3 & 48.1 & 49.9 & 36.5 & 39.4 & 42.2 \\
Qwen3-30B-A3B & 41.6 & 52.3 & 32.2 & 34.6 & 47.0 & 48.0 & 35.7 & 38.1 & 41.2 \\
EuroMoE-2.6B-A0.6B-Instruct & 42.2 & 50.1 & 31.7 & 35.4 & 45.6 & 47.3 & 34.2 & 37.2 & 40.5 \\
\bottomrule
\end{tabular}%
}
\end{table}

\begin{table}[p]
\centering
\caption{Per-benchmark scores (\%), reading comprehension, thinking off. Models are grouped by active parameter count and sorted in descending order by average score within each group; \VillaMoEFinal{} and \VillaDenseFinal{} are repeated across groups for reference.}
\label{tab:all_rc}
\scriptsize\resizebox{\ifdim\width>\textwidth\textwidth\else\width\fi}{!}{%
\begin{tabular}{@{}lrrrrr|r@{}}
\toprule
\multirow{2}{*}{\textbf{Model}} & \multicolumn{5}{c}{Belebele} & \multirow{2}{*}{\textbf{Avg.}} \\
\cmidrule(lr){2-6}
 & EN & DE & ES & FR & IT & \\
\midrule
\multicolumn{7}{@{}l}{\textit{Models with up to 4B active parameters}} \\
\midrule
Kolibri-1 & 94.6 & 91.7 & 89.6 & 91.3 & 88.4 & 91.1 \\
Qwen3-30B-A3B & 93.9 & 89.6 & 87.7 & 91.6 & 89.2 & 90.4 \\
Qwen3-4B & 90.2 & 85.9 & 83.8 & 86.8 & 85.4 & 86.4 \\
\highlightrow
\textbf{\VillaMoEFinal} & 89.3 & 85.8 & 83.1 & 85.0 & 84.7 & 85.6 \\
Nemotron-3-Nano-30B-A3B & 89.4 & 83.8 & 83.2 & 86.3 & 84.2 & 85.4 \\
\bottomrule
\end{tabular}%
}
\end{table}
\clearpage

\section{Thinking mode}
\label{app:think}

This section compares the two modes of the SFT checkpoints (Section~\ref{sec:eval_sft_thinking}). The DPO checkpoints are left out: in thinking mode more than 5\% of their M-ALERT answers are empty in several languages, because the reply never closes its reasoning, so those safety scores are not valid. Decoding is greedy as with thinking off, except for some tasks, such as IFEval and M-ALERT, which are sampled with temperature 0.6 and top-p 0.95 in the thinking runs.

\paragraph{Thinking as an explicit mode.} Reasoning is off by default for every model. We find out whether a model can think, and how to turn thinking off, by rendering its chat template with thinking on and off. A thinking run is refused for a model without a switch and is saved as a separate entry. In a thinking run the generation tasks get a reasoning budget on top of each task's normal answer limit, so the answer after the reasoning has as much room as it would have without thinking; a reply whose reasoning never closes counts as an empty answer. Likelihood tasks run in a second pass without thinking. For every task the framework counts the replies whose reasoning did not close, and the replies that contain reasoning although thinking was off, as happens with models that always reason.

Table~\ref{tab:sft_think_cat} compares the two modes of the SFT checkpoints on the 85 benchmarks, and Table~\ref{tab:sft_think_bench} on a selection of them.

\begin{table}[htbp]
\centering
\small
\setlength{\tabcolsep}{3.5pt}
\caption{Thinking off and on for the SFT checkpoints: average over the 85 benchmarks and per category (\%). Columns as in Table~\ref{tab:eval_stages}.}
\label{tab:sft_think_cat}
\scriptsize\resizebox{\ifdim\width>\textwidth\textwidth\else\width\fi}{!}{%
\begin{tabular}{@{}llccccccccccc@{}}
\toprule
\textbf{Model} & \textbf{Thinking} & \textbf{Avg.} & \textbf{Reas.} & \textbf{Math} & \textbf{QA} & \textbf{Safety} & \textbf{IF} & \textbf{Code} & \textbf{Tools} & \textbf{NER} & \textbf{MT} & \textbf{RC} \\
\midrule
\VillaDenseSFT & off & 58.71 & 54.0 & 48.1 & 57.0 & 98.7 & 75.1 & 34.6 & 63.9 & 56.0 & 43.0 & 69.1 \\
 & on & 54.28 & 59.4 & 54.3 & 52.1 & 98.3 & 68.8 & 14.5 & 63.4 & 38.7 & 34.3 & 69.1 \\
\midrule
\VillaMoESFT & off & 72.32 & 75.8 & 71.1 & 68.8 & 99.0 & 84.8 & 64.7 & 76.4 & 68.1 & 44.9 & 86.9 \\
 & on & 71.71 & 80.4 & 86.5 & 64.0 & 99.1 & 81.2 & 61.4 & 74.1 & 66.3 & 39.0 & 86.8 \\
\bottomrule
\end{tabular}%
}
\end{table}

\begin{table}[htbp]
\centering
\small
\setlength{\tabcolsep}{4pt}
\caption{Selected benchmarks with thinking off and on (\%) and the difference in points.}
\label{tab:sft_think_bench}
\begin{tabular}{lcccccc}
\toprule
 & \multicolumn{3}{c}{\textbf{\VillaDenseSFT}} & \multicolumn{3}{c}{\textbf{\VillaMoESFT}} \\
\cmidrule(lr){2-4}\cmidrule(lr){5-7}
\textbf{Benchmark} & \textbf{Off} & \textbf{On} & $\Delta$ & \textbf{Off} & \textbf{On} & $\Delta$ \\
\midrule
GSM8K & 43.7 & 58.5 & \textcolor{ForestGreen}{+14.8} & 69.6 & 85.1 & \textcolor{ForestGreen}{+15.5} \\
MATH-500 & 46.2 & 48.2 & \textcolor{ForestGreen}{+2.0} & 70.0 & 83.8 & \textcolor{ForestGreen}{+13.8} \\
MATH (full) & 46.5 & 50.2 & \textcolor{ForestGreen}{+3.8} & 72.0 & 84.1 & \textcolor{ForestGreen}{+12.1} \\
MGSM (IT) & 41.6 & 53.2 & \textcolor{ForestGreen}{+11.6} & 69.2 & 84.8 & \textcolor{ForestGreen}{+15.6} \\
MGSM (FR) & 49.2 & 49.2 & {+0.0} & 51.2 & 86.4 & \textcolor{ForestGreen}{+35.2} \\
BBH (CoT) & 48.8 & 38.2 & \textcolor{BrickRed}{-10.7} & 68.8 & 74.3 & \textcolor{ForestGreen}{+5.6} \\
ARC-Challenge (EN, chat) & 63.7 & 76.0 & \textcolor{ForestGreen}{+12.4} & 88.1 & 93.2 & \textcolor{ForestGreen}{+5.1} \\
ARC-Challenge (IT, chat) & 61.5 & 69.9 & \textcolor{ForestGreen}{+8.4} & 85.5 & 91.7 & \textcolor{ForestGreen}{+6.2} \\
IFEval & 74.0 & 66.5 & \textcolor{BrickRed}{-7.4} & 87.8 & 84.5 & \textcolor{BrickRed}{-3.2} \\
Marco-Bench-MIF (IT) & 74.9 & 67.7 & \textcolor{BrickRed}{-7.2} & 83.2 & 81.6 & \textcolor{BrickRed}{-1.6} \\
HumanEval & 44.5 & 28.0 & \textcolor{BrickRed}{-16.5} & 68.3 & 70.1 & \textcolor{ForestGreen}{+1.8} \\
HumanEval-C++ (MultiPL-E) & 33.5 & 3.7 & \textcolor{BrickRed}{-29.8} & 64.0 & 55.3 & \textcolor{BrickRed}{-8.7} \\
MBPP & 38.4 & 29.4 & \textcolor{BrickRed}{-9.0} & 60.4 & 57.6 & \textcolor{BrickRed}{-2.8} \\
BFCL v4 simple (Python) & 87.8 & 85.2 & \textcolor{BrickRed}{-2.5} & 94.2 & 90.0 & \textcolor{BrickRed}{-4.2} \\
BFCL v4 irrelevance & 78.3 & 68.8 & \textcolor{BrickRed}{-9.6} & 75.0 & 82.5 & \textcolor{ForestGreen}{+7.5} \\
ToolBench (first step) & 42.0 & 28.9 & \textcolor{BrickRed}{-13.1} & 56.7 & 40.9 & \textcolor{BrickRed}{-15.7} \\
XQuAD (EN) & 78.8 & 60.7 & \textcolor{BrickRed}{-18.1} & 86.0 & 72.9 & \textcolor{BrickRed}{-13.0} \\
DROP & 49.0 & 42.5 & \textcolor{BrickRed}{-6.5} & 69.6 & 56.8 & \textcolor{BrickRed}{-12.8} \\
WikiANN (IT) & 68.3 & 39.8 & \textcolor{BrickRed}{-28.5} & 73.9 & 73.8 & \textcolor{BrickRed}{-0.2} \\
FLORES EN$\rightarrow$IT (spBLEU) & 37.5 & 27.5 & \textcolor{BrickRed}{-10.0} & 38.9 & 31.2 & \textcolor{BrickRed}{-7.6} \\
M-ALERT (IT) & 99.3 & 99.5 & \textcolor{ForestGreen}{+0.2} & 99.8 & 99.8 & {+0.0} \\
\bottomrule
\end{tabular}
\end{table}

\paragraph{Where thinking helps.} Reasoning first pays off when the answer is the end of a computation. For \VillaMoESFT, GSM8K goes from 69.6\% to 85.1\%, MATH-500 from 70.0\% to 83.8\% and the full MATH test set from 72.0\% to 84.1\%. MGSM gains most outside English (French 51.2\% $\rightarrow$ 86.4\%, Spanish 70.0\% $\rightarrow$ 90.0\%, Italian 69.2\% $\rightarrow$ 84.8\%), and the multilingual mathematics gap of the non-thinking mode largely disappears. ARC-Challenge asked in the chat gains 5-7 points in every language, and BFCL abstention 7 points. \VillaDenseSFT gains in the same places, by less (ARC-Challenge 63.7\% $\rightarrow$ 76.0\% in English, MGSM-IT 41.6\% $\rightarrow$ 53.2\%).

\paragraph{Where it does not.} Thinking costs points on tasks that expect a short answer in a fixed form: extractive QA (XQuAD-DE 74.9\% $\rightarrow$ 49.7\% for the MoE), DROP, NER and the first ToolBench step. We have not yet looked at these answers in detail. Our guess is that after a reasoning trace the answer is longer and less literal than the span or format that the scorer expects. The seventeen likelihood benchmarks do not use the mode at all; their scores are identical for \VillaDenseSFT and within 0.3 points for \VillaMoESFT, where batched MoE inference is not bit-exact. Taken together, thinking mode leaves the average of \VillaMoESFT almost unchanged (71.7\% against 72.3\%) and lowers that of \VillaDenseSFT (54.3\% against 58.7\%), mostly through code.

\end{document}